\documentclass{article}

\usepackage{microtype}
\usepackage{graphicx}
\usepackage{subcaption}
\usepackage{longtable}
\usepackage{float}
\usepackage{booktabs} 

\usepackage{hyperref}

\usepackage[preprint]{icml2027}
\hypersetup{pdfsubject={Preprint}}

\usepackage{amsmath}
\usepackage{amssymb}
\usepackage{mathtools}
\usepackage{amsthm}
\usepackage{framed}
\usepackage{tikz}

\theoremstyle{plain}
\newtheorem{theorem}{Theorem}[section]

\newtheorem{lemma}[theorem]{Lemma}

\theoremstyle{definition}

\theoremstyle{remark}

\icmltitlerunning{Time Asymmetry, Clairvoyance, and the Fundamental Limits of Optimal LLM Scheduling}

\begin{document}

\twocolumn[
  \icmltitle{Time Asymmetry, Clairvoyance, and the\texorpdfstring{\\}{ }Fundamental Limits of Optimal LLM Scheduling}

  \begin{icmlauthorlist}
    \icmlauthor{Jerry Bao}{waterloo}
  \end{icmlauthorlist}

  \icmlaffiliation{waterloo}{University of Waterloo}
  \icmlcorrespondingauthor{Jerry Bao}{\mbox{jerry.bao@uwaterloo.ca}\textgreater{}, \textless{}\mbox{bao.jerry.can@gmail.com}}

  \vskip 0.3in
]

\printAffiliationsAndNotice{}

\begin{abstract}
Up to now, formulating an LLM scheduling algorithm that approaches the
performance of the hypothetical \emph{optimal scheduler} has remained an unsolved
challenge. Currently, the strongest-known theoretical performance guarantees are
achieved by \emph{clairvoyant} scheduling algorithms, which are schedulers that know the
output lengths of requests ahead of time. However, even the Smallest Volume
First (SVF) scheduling algorithm, a state-of-the-art clairvoyant scheduler, only
guarantees that its mean request latency is no more than approximately
\(3\times\) that of the optimal scheduler---a relatively loose bound. In this
paper, we answer two foundational open problems in LLM scheduling theory:
1)~Does there exist any \emph{non-clairvoyant} scheduler that can approach the
optimal scheduler's performance? 2)~Can one construct a concrete scheduling
algorithm that approaches the optimal scheduler's performance? We will start by characterizing several general families of LLM scheduling
algorithms that we prove fundamentally cannot approach the optimal scheduler's
performance, including the family of non-clairvoyant schedulers. This will subsequently
motivate our formulation of a
clairvoyant polynomial-time scheduling algorithm called \emph{Time-Asymmetry}---the very first LLM scheduling algorithm to provably approach the optimal
scheduler's performance on nontrivial request workloads. Finally, through
simulations, we will empirically demonstrate that Time-Asymmetry outperforms
contemporary LLM scheduling algorithms that had some of the strongest proven
performance guarantees prior to this paper, including other
state-of-the-art clairvoyant schedulers.
\end{abstract}

\section{Introduction}

Up to now, formulating an LLM scheduling algorithm that approaches
the performance of the hypothetical \emph{optimal scheduler} has remained an open problem.
Historically, LLM schedulers designed to improve performance metrics
such as request latency and throughput have been informed by intuition carried
over from classical scheduling theory despite being theoretically
suboptimal for LLM serving. For example,
the Shortest Job First (SJF) scheduler has seen many applications in LLM
scheduling~\citep{fu2024learningtorank,qiu2024proxy,zheng2026uncertainty}.
SJF has been proven to optimize latency or throughput in a plethora of classical single-machine and parallel-machine
settings~\citep{smith1956optimizers,pinedo2008scheduling,lenstra2020elements,meilijson1984minimizing,zhang2011single}.
On the other hand, its optimality guarantees can dramatically fail in the LLM
serving setting. For example, \citet{wang2025variable} demonstrated that SJF
can achieve arbitrarily worse mean request latency than the optimal scheduler for a burst of arriving requests.

Several complications arise when generalizing theoretical results from classical
scheduling to the LLM serving setting. For example, 1) requests run concurrently
and must compete for shared GPU memory, with the number of concurrently
processed requests dependent on how requests of varying sizes are packed
into the memory budget. 2) A request's burden on the GPU processor does not only depend on how
much work remains to be done on it. For instance, a request with a large prompt
but a short output can still place a disproportionate burden on the
memory capacity of the GPU.

Recently, in an ICML 2026 position paper, \citet{zhou2026foundations} argued that
LLM serving has become overly reliant on heuristics rather than mathematical
guarantees, especially compared to other fields. He called for stronger
mathematical and algorithmic foundations within LLM serving, emphasizing the
importance of establishing fundamental performance limits and quantifying how
closely algorithms approach optimal performance. Indeed, as of late, there has
been significant theoretical interest in developing LLM
schedulers with provable worst-case latency bounds relative to the optimal
scheduler~\citep{jaillet2025kvcache,wang2025variable,feng2026batching,kong2026,feng2026routing}.
In 2025, \citeauthor{jaillet2025kvcache} introduced the MC-SF scheduling
algorithm, proving that it achieves mean request latency no higher than
$9{,}216\times$ that of the optimal scheduler given a burst of arriving
requests, although this bound required assuming that all request prompt
lengths were identical. Significant iterative progress in formulating LLM
schedulers with stronger bounds continued from mid-2025 throughout 2026,
with a theoretical milestone being the Sorted-F scheduling
algorithm~\citep[v1, Theorem~3]{wang2025variable}, attaining an asymptotic upper bound of
$48\times$ for \emph{heterogeneous} request bursts that need not have
identical prompt lengths. Finally, the current-strongest theoretical guarantee was
proven in \citeauthor{kong2026}'s NeurIPS 2026 paper, where they introduced
the Smallest Volume First (SVF) scheduling algorithm, a surprisingly simple
method attaining an asymptotic upper bound of $3\times$ for
heterogeneous burst workloads.

Nevertheless, there remains a significant gap between SVF's relatively loose
$3\times$ upper bound and the $1\times$ bound of a hypothetically optimal scheduler. To complicate matters further, it is known that solving for the
exact optimal schedule is strongly NP-hard~\citep{wang2025variable,bradanini2026batching}. Thus, it is an open question whether there even exists a
computationally feasible LLM scheduler that can approach the optimal
scheduler's performance to begin with.

Interestingly,
the schedulers with the strongest theoretical guarantees in prior work
have all been \emph{clairvoyant}, meaning they utilize future information
about request output lengths. For instance, SVF uses a request
characteristic called \emph{volume}, which is a function of each request's
prompt length and output length. Similarly, Sorted-F, MC-SF, and other
related schedulers are clairvoyant as
well~\citep{wang2025variable,jaillet2025kvcache,feng2026batching,feng2026routing}.
It is then natural to ask if clairvoyance is merely a convenience and if
a \emph{non-clairvoyant} scheduling algorithm can possibly approach the
performance of the optimal scheduler.
\citet[Section~6]{feng2026batching} posed the open problem of establishing
a fundamental limit on how closely a non-clairvoyant LLM scheduler
can approximate the optimal scheduler's latency.

\begingroup
\bfseries
\boldmath
In this paper, we answer both questions. We will first characterize general families
of LLM scheduling algorithms that fundamentally cannot approach the
performance of the optimal scheduler on nontrivial request workloads, then
formulate the first-ever LLM scheduling algorithm, \emph{Time-Asymmetry},
that can. Our main contributions are as follows:
\begin{itemize}
\item To answer Feng et al.'s open problem, we prove that no
non-clairvoyant scheduler can approach the performance of the optimal
latency scheduler---even if it uses the best possible output-length
prediction model.
\item We prove that no \emph{simple scheduler} (see definition in
Section~\ref{sec:serving-model}) can approach the optimal scheduler's
performance. Many classical and contemporary LLM scheduling algorithms
are simple schedulers~\citep{jaillet2025kvcache,wang2025variable,kong2026}.
\item Along the way, we prove that \citeauthor{kong2026}'s SVF scheduling
algorithm is in fact the best simple scheduler for burst workloads in terms
of worst-case performance---and reduce their ${\sim}3\times$ bound to ${\sim}2\times$.
\item We adapt \citeauthor{wang2025variable}'s construction to show that
exactly optimizing mean request latency, percentile request latency, or
request throughput is strongly NP-hard.
\item We introduce the polynomial-time \emph{Time-Asymmetry} scheduling
algorithm, which exploits an asymmetry arising from time reversal, and
which approaches $1\times$ optimal performance in mean request latency,
percentile request latency, and request throughput. To our knowledge,
Time-Asymmetry is the first-ever LLM scheduling algorithm to provably
approach optimal scheduler performance on nontrivial heterogeneous
workloads.
\item We empirically benchmark Time-Asymmetry against classical LLM scheduling
algorithms and contemporary scheduling algorithms that have some of the
strongest known latency guarantees at the time of writing this paper.
Across our empirical tests, Time-Asymmetry outperforms every scheduler we
benchmarked against overall, remaining near-optimal even when given an
adversarial workload that forced all other schedulers to perform approximately
twice as poorly as the optimal scheduler. The contemporary
schedulers we compared against were also clairvoyant, so Time-Asymmetry did not
have a unique informational advantage over them.
\end{itemize}
\endgroup

\section{Theoretical Serving Model}
\label{sec:serving-model}

We adopt the \emph{Logical Serving Model} widely used in contemporary LLM scheduling theory~\citep{jaillet2025kvcache,wang2025variable,chen2025adaptively,feng2026batching,dong2026flow,ao2026congestion,kong2026,feng2026routing,dambrosio2026tight}. It will be described below, with any departures from prior formulations pointed out.

\paragraph{Time.}
Time is measured in \emph{logical timesteps} $t=0,1,2,\ldots$.

\paragraph{GPU Server.}
The GPU server uses a pooled \emph{VRAM capacity} $M$, where $M$ is the maximum
number of tokens whose KV cache can be stored after storing model weights and
other overheads. Furthermore, each \emph{request} $i$ joins the request waiting queue
at \emph{arrival timestep} $a_i\geq 0$ with $s_i\geq 1$ \emph{prompt tokens}
and $o_i\geq 1$ \emph{output tokens} to be generated.
At the start of each timestep, newly arrived requests join the request waiting queue, and the scheduler prefills newly selected requests from the waiting queue to begin decoding during that timestep.
During each timestep, all actively processing requests decode simultaneously, each generating one output token.
At the end of each timestep, completed requests release their occupied GPU memory.
Furthermore, a request $i$ with prompt length $s_i$ that has generated
$k<o_i$ output tokens occupies $s_i+k+1$ units of memory capacity $M$
while generating its next token.

\paragraph{Request Characteristics.}
Let $C_i$ be the timestep immediately after request $i$ generates its final token.
Define $T_i=C_i-a_i$ to be the request's \emph{end-to-end latency}. Observe
that generating output token $k$ requires occupying $s_i+k$ units of memory. Thus,
define request $i$'s \emph{peak memory usage} as $p_i=s_i+o_i$. Furthermore, define
request $i$'s \emph{volume} to be its token memory footprint summed over its entire
decoding process; specifically,
$v_i=\sum_{k=1}^{o_i}(s_i+k)=s_i o_i+\frac{o_i(o_i+1)}{2}$.

\paragraph{Workload Characteristics.}
Define $P=\max_i p_i$ to be the highest peak memory usage of any request in the
workload. In line with \citet{kong2026}, we define $\alpha=P/M$ to be the
largest request's peak fraction of the GPU memory capacity.
Given a set of requests $\mathcal R$, define the \emph{maximum~batch~size}~$B$
as the maximum number of requests in $\mathcal R$ that can simultaneously
generate their first output token without exceeding GPU memory capacity $M$.
Formally, \({B:=\max\left\{|S| : S\subseteq\mathcal R \;\land\;
\sum_{i\in S}(s_i+1)\leq M\right\}}\).

\paragraph{Schedules.}
We define a \emph{schedule} as a list of timesteps $t_{i,k}$, one for each
output token $k$ of each request $i$, that specifies the timestep at which
each token is generated. A schedule must satisfy
$a_i\leq t_{i,1}<\cdots<t_{i,o_i}$ for every request $i$ and never cause occupied GPU memory to exceed $M$ during any timestep.

\paragraph{Clairvoyant Schedulers.}
A scheduler is \emph{clairvoyant} if it knows the exact future output length $o_i$
of each request $i$ upon its arrival.

\paragraph{Simple Schedulers.}
A \emph{simple scheduler} follows the following algorithmic template:
\begin{enumerate}
\item Sort the request waiting queue according to a chosen ordering rule.
\item Greedily admit the request at the front of the queue whenever doing so
would allow it and all actively processing requests to run until completion
without overflowing GPU memory capacity $M$. Requests can be admitted at any timestep, subject to this constraint.
\item Each active request decodes until completion without preemption.
\end{enumerate}

Many schedulers in the contemporary LLM scheduling literature are simple schedulers,
including Smallest Volume First (SVF)~\citep{kong2026},
Memory-Constrained Shortest-First (MC-SF) with exact output lengths~\citep{jaillet2025kvcache},
Sorted-F, Sorted-LP, and LP-Swap~\citep{wang2025variable}.
Furthermore, we note that classical schedulers such as First Come First Served (FCFS)
and Shortest Job First (SJF) are simple schedulers as well under the greedy admission rule
above~\citep{jaillet2025kvcache,wang2025variable,kong2026}.
Simple schedulers differ by how they order requests in the request waiting queue.
We note that schedulers can be both clairvoyant and simple, such as SVF, SJF, MC-SF,
Sorted-F, Sorted-LP, and LP-Swap, which all use exact request output lengths to
make scheduling decisions.

\paragraph{The Optimal Scheduler (OPT).}
The \emph{optimal scheduler}, denoted OPT, is defined as the best possible scheduler
with respect to the chosen performance metric. For instance, if the performance metric is \emph{mean latency}
$\bar T=\frac{1}{n}\sum_{i=1}^{n}T_i$, then OPT selects a schedule that minimizes
$\bar T$.

Our definition of a schedule generalizes those of prior works such as
\citet{jaillet2025kvcache}, \citet{wang2025variable}, \citet{kong2026}, and \citet{dambrosio2026tight}
by allowing for request preemption.
Indeed, our definition of a schedule allows for delaying admissions,
preempting requests, and decoding a request's output tokens
non-contiguously. For instance, a request may decode during timesteps 4 and
5, get preempted, and continue decoding during timesteps 7, 8, and 9. We
further strengthen OPT by assuming that it may retain its KV cache of
prompt and generated output tokens for free, with no memory cost while the
request is not being actively decoded.

\paragraph{Request Arrival Settings.}
Our paper includes two request arrival settings:
\begin{itemize}
\item \textbf{Burst arrivals.} All $n$ requests arrive at timestep $a_i=0$
for $i=1,\ldots,n$. The set of requests arriving at $t=0$ is called a
\emph{burst}. Prior literature commonly treats this as the primary arrival
setting~\citep{jaillet2025kvcache,wang2025variable,chen2025adaptively,feng2026batching,kong2026,feng2026routing}.
Hereafter, in the burst arrival setting, $B$ denotes the maximum batch size
among requests in the burst.
\item \textbf{Continuous arrivals.} $N_t\sim\operatorname{Poisson}(\lambda)$
requests arrive in the request waiting queue independently across timesteps
$t=0,1,2,\ldots$, with the prompt and output lengths $(s_i,o_i)$ of each
request $i$ being IID across requests and independent of the arrival
counts $N_t$~\citep{wang2025variable,dong2026flow,ao2026congestion,kong2026}. Number requests in arrival order.
\end{itemize}

\section{Non-Clairvoyant Schedulers: Fundamental Limits}
\label{sec:non-clairvoyant-schedulers}

\citet[Section~6, p.~38]{feng2026batching} recently posed the open problem of
whether there is a fundamental limit to how closely a non-clairvoyant LLM
scheduler can approximate the optimal scheduler's mean request latency.
In this section, we will answer this question by proving that \emph{no
non-clairvoyant scheduler can approach the performance of the optimal scheduler}.
We note that \citet[Theorem~4]{chen2025adaptively}
claim a related result, although upon examining their proof, we identified
what we believe to be a nontrivial error, along with a counterexample that
invalidates their theorem for growing bursts, which we present in
Appendix~\ref{app:chen-counterexample}.

We formalize the concept of a \emph{non-clairvoyant burst scheduler} in
Appendix~\ref{app:nonclairvoyant-burst}. Consider a fixed LLM and decoding configuration.
The key intuition is that at each timestep, given the request prompts and output
tokens generated so far, the frequentist probability distribution of the
LLM's future output tokens should not be affected by the
scheduler's accumulated background knowledge. This formalizes the intuition
that the LLM's stochastic behavior remains the same regardless of what
a passive observer learns---for instance, there should not be a causal relationship between
the scheduler gaining knowledge and what tokens the LLM is biased towards generating
because the scheduler does not modify the LLM's random generation mechanism itself.

We now present two fundamental impossibility theorems about non-clairvoyant
schedulers, then discuss their interpretation and implications.
Given a burst workload of size $n$, let $\bar T^A$ and $T_p^A$ denote the mean
and $100p$th percentile request latencies under scheduler $A$, respectively
(rounding the rank $pn$ up). Let $\bar T^{\mathrm{OPT}}$ and $T_p^{\mathrm{OPT}}$
denote the minimum achievable values of these quantities over all feasible schedules.

\begin{theorem}[Irreducible Typical-Case Latency Barrier]\label{thm:nonclairvoyant-iid}
Fix an LLM and decoding configuration. Consider burst workloads
consisting of IID requests drawn from a fixed distribution with bounded prompt
and output lengths. Each IID draw consists of a request's prompt $X$ and complete
output $Y$. Let $O=|Y|$ denote its output length.
Suppose that $\Pr(\operatorname{Var}(O\mid X)>0)>0$.

Then there exists an irreducible constant gap $C>0$ such that, uniformly over all
non-clairvoyant burst schedulers $A$,
\[
 \Pr\!\left(\frac{\bar T^A}{\bar T^{\mathrm{OPT}}}\geq 1+C\right)
 \longrightarrow 1
 \quad\text{as }\alpha\to0\text{ and }n/B\to\infty.
\]
\end{theorem}
\begin{proof}
See Appendix~\ref{app:nonclairvoyant-iid}.
\end{proof}

\begin{theorem}[Irreducible Worst-Case Latency Barriers]\label{thm:nonclairvoyant}
\leavevmode

\noindent\textbf{(i) Mean latency.} For any $\varepsilon>0$, there exist an
autoregressive LLM, a decoding configuration, and a sequence of burst workloads
$(\mathcal W_m)_{m\geq1}$ such that, uniformly over all non-clairvoyant burst
schedulers $A$,
\[
 \Pr\!\left(\frac{\bar T_m^A}{\bar T_m^{\mathrm{OPT}}}\geq 2-\varepsilon\right)
 \longrightarrow 1
 \qquad\text{as }m\to\infty.
\]

\noindent\textbf{(ii) Percentile latency.} For any $R>1$ and $p\in(0,1)$,
there exist an autoregressive LLM, a decoding configuration, and a sequence of
burst workloads $(\mathcal W_m)_{m\geq1}$ such that, uniformly over all
non-clairvoyant burst schedulers $A$,
\[
 \Pr\!\left(\frac{T_{m,p}^A}{T_{m,p}^{\mathrm{OPT}}}\geq R\right)
 \longrightarrow 1
 \qquad\text{as }m\to\infty.
\]

Moreover, in both cases, these burst workloads can be constructed with bounded
output lengths, $\alpha_m\to0$, and $n_m/B_m\to\infty$ uniformly over all of
their possible output realizations.
\end{theorem}
\begin{proof}
See Appendix~\ref{app:nonclairvoyant}.
\end{proof}

\paragraph{Discussion and Implications.}
Theorem~\ref{thm:nonclairvoyant-iid} tells us that given an LLM and decoding
configuration, a non-clairvoyant LLM scheduler $A$ can never approach the optimal
scheduler's performance. In particular, the mean latency of $A$ will almost always stay
worse than $(1+C)\times$ the latency of OPT for a fixed, irreducible gap
constant $C>0$ when $\alpha\to0$ and $n/B\to\infty$.
Additionally, Theorem~\ref{thm:nonclairvoyant}~(i) tells us that in the worst case,
$A$'s mean latency can be forced to be at least approximately $2\times$ as poor
as OPT's, and even worse, Theorem~\ref{thm:nonclairvoyant}~(ii) tells us
$A$'s percentile latencies (e.g. P95, P99) can be forced to be arbitrarily worse.

Importantly, we note that using a perfectly trained output-length prediction model
(e.g. a Bayes-optimal predictor) does \emph{not} save a non-clairvoyant scheduler
from the consequences of Theorems~\ref{thm:nonclairvoyant-iid}--\ref{thm:nonclairvoyant}.
Training a perfect prediction model does not have any influence on the stochastic
output behavior of the LLM---hence, the scheduler would still remain non-clairvoyant.
A genuinely clairvoyant scheduler would require access to knowledge about realized
outcomes, not merely their best possible predictions.

Thus, if we are to formulate a scheduling algorithm that approaches the performance
of the optimal scheduler, our results imply that this is fundamentally impossible
to achieve with non-clairvoyant schedulers. Whatever scheduler approaches optimality
must therefore have privileged access to some ``future'' information pertaining to
the LLM's realized outputs. For the rest of this paper, our analysis will therefore
focus on \emph{clairvoyant schedulers}---schedulers with the ability to ``see the future''
and know exactly what output length each request will have. Much of contemporary
LLM scheduling theory focuses on clairvoyant schedulers~\citep{jaillet2025kvcache,wang2025variable,kong2026,dambrosio2026tight,li2026cmu}.

\section{Simple Schedulers: Fundamental Limits}
\label{sec:simple-schedulers}

We now ask what kinds of structural properties a \emph{clairvoyant} scheduler
must satisfy to approach the optimal scheduler's performance. At the time of
writing this paper, the strongest-known worst-case latency guarantee for
heterogeneous burst workloads was achieved by \citeauthor{kong2026}'s
Smallest Volume First (SVF) scheduler~\citeyearpar{kong2026}, with an upper
bound approaching $3\times$ the optimal scheduler's latency. SVF is a
\emph{simple scheduler} that merely sorts the request waiting queue by
volume and greedily admits requests given enough space on the GPU. Moreover,
volume incorporates information about a request's future output length,
making SVF a \emph{clairvoyant} scheduler as well. Given the structural
simplicity of clairvoyant simple schedulers such as SVF and given their
recent theoretical successes, it is natural to hope that a clairvoyant
simple scheduler exists that can serve as a general close approximator of
the optimal scheduler. Unfortunately, no such scheduler exists as shown below.

Given a burst workload with $n$ requests, define the \emph{request throughput} of
scheduler $A$ as $\Lambda^A:=n/T_1^A$. Let $\Lambda^{\mathrm{OPT}}$ denote the maximum
achievable request throughput over all feasible schedules.
The following theorem uses a construction similar to
\citeauthor{feng2026batching}'s \citeyearpar[Proposition~EC.1]{feng2026batching}.

\begin{theorem}[Irreducible Worst-Case Performance Barriers]\label{thm:simple-burst}
For every fixed integer $L\geq1$ and every fixed $p\in(0,1]$, we can
construct burst workloads with $o_i\leq L$ such that every simple scheduler
$A$ simultaneously satisfies the following:

\noindent\textbf{(i) Mean latency.}
\[
 \liminf_{\substack{\alpha\to0\\ n/B\to\infty}}
 \frac{\bar T^A}{\bar T^{\mathrm{OPT}}}
 \geq 2-\frac{4}{L+3}.
\]

\noindent\textbf{(ii) Percentile latency.}
\[
 \liminf_{\substack{\alpha\to0\\ n/B\to\infty}}
 \frac{T_p^A}{T_p^{\mathrm{OPT}}}
 \geq 2-\frac{4}{L+3}.
\]

\noindent\textbf{(iii) Request throughput.}
\[
 \limsup_{\substack{\alpha\to0\\ n/B\to\infty}}
 \frac{\Lambda^A}{\Lambda^{\mathrm{OPT}}}
 \leq \frac{1}{2-4/(L+3)}.
\]
\end{theorem}
\begin{proof}
See Appendix~\ref{app:simple-burst}.
\end{proof}

Thus, given any simple scheduler $A$, its mean and percentile request
latencies can be forced to be at least approximately double those of the
optimal scheduler in the worst case, with its throughput being at most
approximately half. Thus, a simple scheduler cannot serve as a general
close approximator of the optimal scheduler---even if it is clairvoyant
like SVF is.

Recall that simple schedulers are defined by 1)~\emph{greedy admission} and
2)~\emph{no request preemption}. Thus, if there is any hope of formulating
a scheduling algorithm that approaches the optimal scheduler's performance,
our results inform us that at least one of those two requirements must be
relaxed in the scheduling algorithm's design. Furthermore,
Section~\ref{sec:non-clairvoyant-schedulers} tells us that the scheduling
algorithm cannot be \emph{non-clairvoyant} either.
Interestingly, the \emph{Time-Asymmetry} algorithm we later introduce, which
approaches the optimal scheduler's performance, does not require preempting
requests at all, and decodes every request until completion.

Finally, another significant finding is that the bounds of Theorem~\ref{thm:simple-burst}
are in fact \emph{tight} and that the SVF scheduler itself is guaranteed
to be no worse than them. In this sense, we establish that SVF can
be seen as the ``best'' simple burst scheduler.

\begin{theorem}[Tightness of Theorem~\ref{thm:simple-burst}]\label{thm:svf-tightness}
For every fixed integer $L\geq1$ and every fixed $p\in(0,1]$, the Smallest
Volume First (SVF) scheduler of \citet{kong2026} guarantees asymptotic
performance no worse than all three bounds in Theorem~\ref{thm:simple-burst}
over all burst workloads with $o_i\leq L$ as $\alpha\to0$ and $n/B\to\infty$.
\end{theorem}
\begin{proof}
See Appendix~\ref{app:svf-tightness}.
\end{proof}

\paragraph{Remark.}
Recall that \citeauthor{kong2026} established that SVF's mean latency in
the worst case is no larger than approximately $3\times$ that of the optimal
scheduler. Theorem~\ref{thm:simple-burst} and Theorem~\ref{thm:svf-tightness}
together tell us that, in fact, \emph{SVF achieves a significantly tighter upper bound of approximately $2\times$}.

\section{Exact Optimal Schedulers: Fundamental Limits}

The next question is whether one can feasibly compute the exact optimal
schedule at all. The answer is no, unless $\mathrm{P}=\mathrm{NP}$. It is known
that computing the exact optimal schedule for mean request latency in burst
arrival workloads is strongly NP-hard~\citep{wang2025variable,feng2026batching,bradanini2026batching}.
In Appendix~\ref{app:burst-hardness}, we adapt \citeauthor{wang2025variable}'s construction to show that this strong
NP-hardness persists even for minimizing percentile request latency or maximizing
request throughput, and even when we restrict the family of burst workloads to having bounded output
lengths, $\alpha\to0$, and $n/B\to\infty$.

Thus, computing the optimal scheduler exactly is not computationally feasible
for any of the main performance metrics. This suggests that the best
scheduler we can theoretically hope for may be a \emph{computationally
feasible, asymptotically optimal} scheduler rather than an exact optimal
scheduler. In the next few sections, we will demonstrate the rather
surprising finding that we can approximate optimal scheduling arbitrarily
well via a polynomial-time scheduling algorithm---\emph{Time-Asymmetry}---even though in the very
same setting, computing the exact optimal scheduler is strongly NP-hard.

\begin{figure*}[!t]
  \centering
  \includegraphics[width=.90\textwidth]{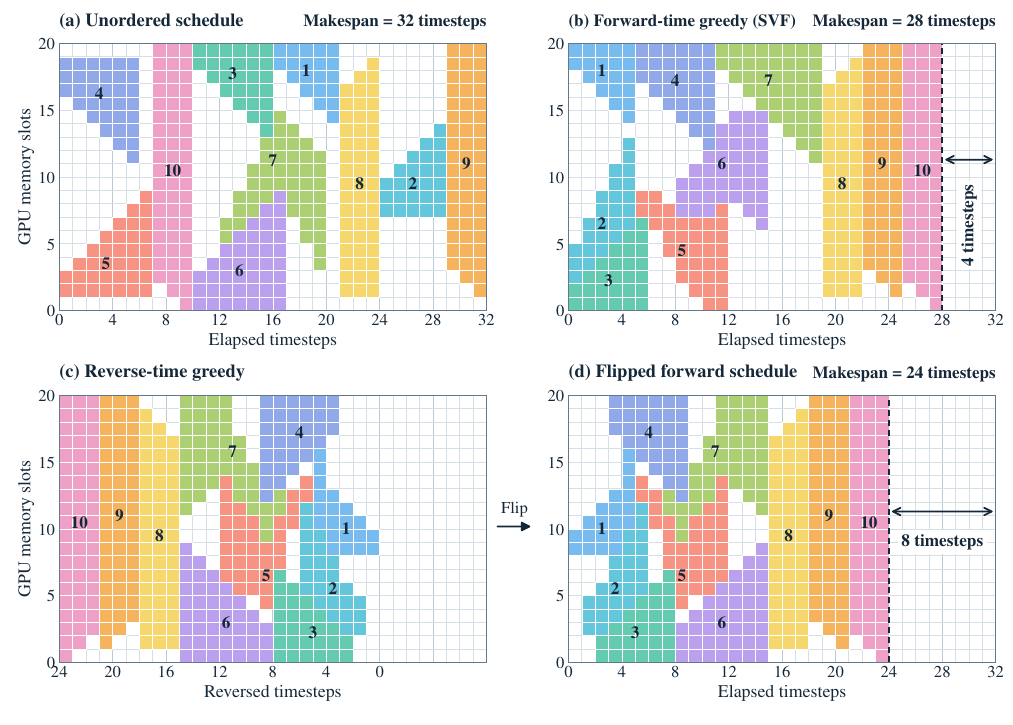}
  \caption{\textbf{Visualizing different request packing strategies.}
  Requests are numbered 1--10 in increasing order of volume and all arrive at timestep 0. $M=20$. Each request is
  represented by a bar chart for the number of memory slots occupied by
  the request over time. When requests decode until completion, each
  request occupies a single additional memory slot on each subsequent
  timestep. The volume of a request is simply the area of its bar chart.
  (a) Unordered schedule. (b) \citeauthor{kong2026}'s SVF scheduler
  greedily packs requests so that each request starts as early as
  possible while obeying smallest volume first (SVF) \emph{request
  admission order}. (c) Reverse time. Then, greedily pack requests
  so that each request starts as early as possible in \emph{reversed time}
  while obeying reverse-SVF
  \emph{request admission order}. (d) Flip (c)'s reversed schedule to obtain a
  request schedule in \emph{forward time} with the minimum possible makespan subject to SVF
  \emph{request completion order}~\citep{erzin2020packing}.}
  \label{fig:packing}
\end{figure*}

\section{The Time-Asymmetry Scheduling Algorithm}

The results of Sections~3, 4, and~5 constrain the properties of the best
scheduler we can theoretically hope for---if a computationally
feasible scheduling algorithm is to approach the performance of the
optimal scheduler, then it cannot be non-clairvoyant, nor be a simple
scheduler, nor compute the optimal schedule exactly. Thus, we introduce
the \emph{Time-Asymmetry} scheduling algorithm, a clairvoyant polynomial-time
scheduler that asymptotically approaches the optimal scheduler's
performance. We note that Time-Asymmetry is not a simple scheduler since it
does not do greedy request admission in forward time. Interestingly,
Time-Asymmetry does not require request preemption even though it
approaches the performance of an optimal scheduler that is freely
allowed to preempt requests.

For the rest of this section, we highlight the central intuitions and insights used while designing the
Time-Asymmetry scheduling algorithm. See Appendix~\ref{app:time-asymmetry-algorithm}
for the exact algorithm and a running example, Appendix~\ref{app:time-asymmetry}
for Time-Asymmetry's pseudocode,
\mbox{\small\href{https://github.com/bao-jerry/Time-Asymmetry}{\nolinkurl{github.com/bao-jerry/Time-Asymmetry}}}
for Time-Asymmetry's implemented code, and Appendix~\ref{app:time-asymmetry-runtime}
for a proof that Time-Asymmetry runs in polynomial time.

First, observe that each request of a non-preemptive scheduler can be
represented by a bar chart for the number of GPU memory slots occupied
by the request over time (Figure~\ref{fig:packing}a). The volume of each
request is therefore the geometric area of each request's spatiotemporal
representation. Thus, request scheduling is fundamentally a mathematical
packing problem~\citep{kong2026}; we aim to pack requests to optimize a
specified objective (i.e. a performance metric such as mean latency)
under the constraint that their combined geometric height at any timestep
must never exceed $M$.

\subsection{Key Idea I}

\citet{kong2026} found that packing smaller-volume requests early allows
more requests to finish earlier, thereby reducing mean request latency.
Time-Asymmetry likewise makes use of this heuristic whenever the algorithm needs
to order requests by priority.

\subsection{Key Idea II}

While studying oil project planning, \citet[Proposition~1]{erzin2020investment}
modeled the scheduling of oil production projects by packing a horizontal
strip of fixed height with bar charts. Each bar chart represented an oil
production project, with each bar's height representing the project's oil
production in a particular year. The strip height corresponded to the
pipeline capacity. They showed that when the bars of each chart decrease
in height from left to right, greedy packing achieves the minimum possible
horizontal packing length (the makespan) for any fixed ordering of the
charts.

We observe that this geometric intuition has a surprising application
to LLM scheduling. Each request can be represented by a bar chart whose
bars increase in height from left to right $(s_i+1,\ldots,s_i+o_i)$,
corresponding to its GPU memory occupancy throughout decoding, with GPU
memory capacity $M$ corresponding to the strip height. Reversing time
transforms these into precisely the decreasing bar charts for which
\citet[Lemma~1]{erzin2020packing} established their result.

This motivates a novel LLM scheduling technique we call \emph{reverse-time greedy packing}
(Figure~\ref{fig:packing}c--d). Given a desired request completion order,
reverse time and greedily admit requests in the reverse of that order,
admitting each request as early as possible without exceeding GPU memory
capacity $M$. Then, reverse time again to obtain the resulting forward
schedule. Thus, analogous to \citeauthor{erzin2020investment}'s result about
decreasing oil production bar charts, we have the following theorem:

\begin{theorem}[Optimality of Reverse-Time Greedy Packing]\label{thm:reverse-greedy}
Given a burst workload and a fixed request completion order, reverse-time
greedy packing minimizes the requests' scheduled makespan among all non-preemptive schedules
respecting that completion order.
\end{theorem}

In other words, reverse-time greedy packing is highly efficient at compressing
the request schedule. Thus, Key Idea I gives us a request completion
ordering heuristic while Key Idea II gives us a technique for efficiently
planning request start times obeying that completion order.

\subsection{Key Idea III}

Each request is given a ``planned'' start time for GPU processing.
Particularly for continuous arrival scheduling, we allocate a portion of
GPU processing capacity to handle ``behind-schedule'' requests. This
portion is controlled such that the processing demands of behind-schedule
requests do not typically interfere with the processing of on-schedule
requests, preventing delays in processing older requests from cascading
to current and future requests.

\section{Time-Asymmetry: Optimality}
\label{sec:optimality}

We now prove that Time-Asymmetry approaches the optimal scheduler's
performance in both the \emph{burst request arrival} and \emph{continuous
request arrival} settings. In particular, Time-Asymmetry approaches the
optimal scheduler's performance in terms of \emph{mean request latency},
\emph{percentile request latency}, and \emph{request throughput}.

\begin{theorem}[Burst Arrival Optimality]\label{thm:burst-optimality}
In the burst arrival setting, suppose $o_i\leq L$ for some fixed $L$.
Then, as $\alpha\to0$ and $n/B\to\infty$,

\noindent\textbf{(i) Mean latency optimality.}
\[
 \frac{\bar T^{\mathrm{Time\text{-}Asymmetry}}}{\bar T^{\mathrm{OPT}}}\to1.
\]

\noindent\textbf{(ii) Percentile latency optimality.} For any fixed $p_0\in(0,1]$,
\[
 \sup_{p\in[p_0,1]}
 \frac{T_p^{\mathrm{Time\text{-}Asymmetry}}}{T_p^{\mathrm{OPT}}}\to1.
\]

\noindent\textbf{(iii) Throughput optimality.}
\[
 \frac{\Lambda^{\mathrm{Time\text{-}Asymmetry}}}{\Lambda^{\mathrm{OPT}}}\to1.
\]
\end{theorem}
\begin{proof}
See Appendix~\ref{app:burst-optimality}.
\end{proof}

In the continuous arrival setting, we define the \emph{memory load} as
$\rho:=\lambda\mathbb E[v_i]/M$. Equivalently, $\rho$ is the hypothetical
expected fraction of GPU memory capacity occupied in steady state if every
request starts decoding immediately upon arrival, allowing memory overflow.
In this same setting, for a scheduler $A$, we define its \emph{long-run mean
request latency} as $\bar T^A:=\limsup_{n\to\infty}\mathbb E[\frac1n\sum_{i=1}^n T_i^A]$.
Similarly, its \emph{long-run $100p$th percentile request latency} $T_p^A$
is the smallest positive integer $d$ for which the long-run expected fraction
of requests with latency at most $d$ is at least $p$, i.e.\
$\liminf_{n\to\infty}\mathbb E[\frac1n\sum_{i=1}^n\mathbf 1_{\{T_i^A\le d\}}]\ge p$.
Finally, we define the \emph{maximum sustainable throughput} of $A$ as the
supremum of request arrival rates $\lambda$ for which its long-run mean
request latency remains finite, i.e.\
$\Lambda^A:=\sup\{\lambda>0:\bar T^A<\infty\}$, holding GPU memory
capacity $M$ and the request length distribution fixed.

\begin{theorem}[Continuous Arrival Optimality]\label{thm:continuous-optimality}
In the continuous arrival setting, suppose $p_i\leq P$ for some fixed $P$.
Then, as $M\to\infty$,

\noindent\textbf{(i) Mean latency optimality.} If the memory load satisfies
$\rho\leq r$ for some fixed $r\in(0,1)$,
\[
 \frac{\bar T^{\mathrm{Time\text{-}Asymmetry}}}{\bar T^{\mathrm{OPT}}}\to1.
\]

\noindent\textbf{(ii) Percentile latency optimality.} Under the same memory
load condition, for almost every $p\in(0,1)$,
\[
 T_p^{\mathrm{Time\text{-}Asymmetry}}=T_p^{\mathrm{OPT}}
\]
for all sufficiently large $M$.

\noindent\textbf{(iii) Throughput optimality.}
\[
 \frac{\Lambda^{\mathrm{Time\text{-}Asymmetry}}}
      {\Lambda^{\mathrm{OPT}}}\to1.
\]
\end{theorem}
\begin{proof}
See Appendix~\ref{app:continuous-optimality}.
\end{proof}

\paragraph{Remark 1.}
Theorem~\ref{thm:continuous-optimality}~(i)--(ii) hold even when the request
arrival rate $\lambda$ grows proportionally to GPU memory capacity $M$,
while keeping the memory load $\rho$ bounded away~from~$1$.

\paragraph{Remark 2.}
We note that when $\rho\geq1$, the expected request backlog for \emph{any} scheduler $A$
will grow boundlessly, with $A$'s mean request latency diverging to
infinity (Appendix~\ref{app:continuous-capacity}).

\section{Proof-of-Concept Simulations}

We simulated the Logical Serving Model via CPU simulations in order to
empirically assess whether Time-Asymmetry's asymptotic guarantees converge
quickly at finite, realistic scales, as well as compare it against contemporary and classical
scheduler baselines. Due to space constraints, we defer the full description
of the baseline schedulers, experimental parameters, and detailed numerical
results to Appendix~\ref{app:simulations}. We note that the contemporary baselines
included several state-of-the-art \emph{clairvoyant} schedulers, so
Time-Asymmetry had no unique informational advantage during the comparisons.

Against each baseline, Time-Asymmetry achieved superior mean, P95,
and P99 request latency on average, as well as competitive or better
request throughput. Moreover, via a mathematical bounding technique, we demonstrated
that Time-Asymmetry consistently stayed close to $1\times$ the
theoretically optimal scheduler's performance across the evaluated
performance metrics. Additionally, Time-Asymmetry's computational overhead was minor,
with computing a schedule for a burst of 100,000 requests taking only 127.96~ms of
median compute time. Finally, using a similar adversarial construction
as in the proof of Theorem~\ref{thm:simple-burst}, we demonstrated that
the other baselines can be forced to incur roughly $2\times$ the
mean latency and deliver roughly half the throughput of the optimal scheduler while
Time-Asymmetry stays close to the optimal scheduler's performance on both metrics.

\section{Conclusion}

To summarize, we showed that scheduling algorithms that are
\emph{non-clairvoyant} or \emph{simple} cannot approach the
performance of the optimal scheduler. Furthermore, computing the exact optimal
schedule is strongly NP-hard, implying that an
\emph{asymptotically optimal} scheduling algorithm may be the best one can
theoretically hope for. To work around these fundamental limits,
Time-Asymmetry is formulated to be clairvoyant, use reverse-time greedy
packing of requests rather than forward-time greedy packing (and is therefore
non-simple), and approach optimality asymptotically rather than
exactly. We then proved that Time-Asymmetry approaches optimal
performance in mean request latency, percentile request latency, and
request throughput, then empirically validated its performance
against contemporary scheduling baselines, including state-of-the-art
clairvoyant schedulers.
Other significant findings included demonstrating that SVF is in fact
the ``best'' simple scheduler for burst workloads in terms of worst-case
performance and showing that SVF's ${\sim}3\times$ upper bound for
$\frac{\bar T^{\mathrm{SVF}}}{\bar T^{\mathrm{OPT}}}$ can be reduced to
${\sim}2\times$ for these workloads.
Other insights and takeaways include:
1)~Predicting the future well is not equivalent to knowing the future.
A scheduling algorithm that uses a perfectly trained output length
prediction model cannot escape the information-theoretic consequences
of Theorems~\ref{thm:nonclairvoyant-iid}--\ref{thm:nonclairvoyant}
and thus cannot approach the performance of the optimal scheduler,
whereas a genuinely clairvoyant scheduling algorithm such as
Time-Asymmetry can. 2)~Greedy request admission can be highly
suboptimal when applied forward in time, yet reversing time can make
greedy admission highly effective. 3)~The optimal scheduler may be
computationally infeasible in a given setting, yet its performance can
be approximated arbitrarily closely in that exact same setting.
4)~Request preemption is unnecessary for approaching the optimal
scheduler's performance. Indeed, Time-Asymmetry decodes each request
until completion without interruption.
Appendix~\ref{app:related-work} contains further discussion of related work.

\section*{AI Disclosure Statement}

GPT 6.3 Astra assisted with proof development, code implementation, literature search, and manuscript preparation. The correctness of AI-assisted outputs was subject to multiple rounds of human review and adversarial verification by skeptic agents. The authors take full responsibility for the contents of this paper.

\section*{Impact Statement}

This paper aims to advance the theoretical foundations of LLM scheduling. Given the theoretical nature of this work, we do not foresee any immediate societal consequences or ethical concerns that warrant specific discussion.

\begingroup
\expandafter\def\expandafter\UrlBreaks\expandafter{\UrlBreaks\do\0\do\1\do\2\do\3\do\4\do\5\do\6\do\7\do\8\do\9}
\bibliography{time_asymmetry}
\endgroup
\bibliographystyle{icml2027}

\newpage
\appendix
\onecolumn
\section{Related Work}
\label{app:related-work}

In classical single-machine scheduling, \citet{motwani1994nonclairvoyant}
showed that when all jobs arrive at once, any scheduler that does not know
job lengths in advance can be forced to achieve nearly twice the average
latency of the optimal scheduler. Their result holds in expectation for
randomized schedulers in the classical single-machine setting, whereas
Theorem~\ref{thm:nonclairvoyant}~(i) establishes an analogous result that holds
with probability approaching $1$ for non-clairvoyant LLM schedulers.
Additionally, \citet{merlis2023preemption} and \citet{cosson2026online}
established analogous results to Theorem~\ref{thm:nonclairvoyant-iid} in
classical single-machine scheduling, although their results were established
in expectation and required assuming specific job length distributions
(exponential and Gamma, respectively).

\citet{bradanini2026batching} proved strong NP-hardness for minimizing
mean request latency and makespan given requests with identical prompt
lengths---although their results do not trivially extend to our serving
setting where schedulers are allowed to preempt and resume requests.

\citet[Theorem~1]{feng2026batching} proved that Staggered Pipeline Schedule
(SPS) approaches optimal latency performance for bursts with identical
requests. However, their result requires the restrictive homogeneity
assumption that all requests have identical prompt and output lengths, and their formulation of SPS does not
accommodate arbitrary heterogeneous request lengths by design.

\citet{li2026cmu} establish asymptotic optimality for LLM scheduling under
a different theoretical serving model. Specifically, they prove that the
absolute difference between the normalized expected cumulative holding cost
of their smoothed $c\mu$-inspired scheduler and the optimal fluid cost
approaches zero as processing speed and arrival rates increase proportionally,
while memory capacity remains fixed. However, they do not establish that the
ratio of their scheduler's latency to the optimal scheduler's latency
approaches one. In particular, when both normalized costs approach zero,
convergence in absolute difference does not imply convergence of their ratio
to one.

\definecolor{stepblue}{HTML}{356EA4}
\definecolor{examplegreen}{HTML}{368161}
\newenvironment{schedulebox}[1]{%
  \setlength{\OuterFrameSep}{4pt}%
  \setlength{\fboxsep}{7pt}%
  \setlength{\fboxrule}{0.7pt}%
  \def\FrameCommand{\fcolorbox{#1}{#1!5}}%
  \MakeFramed{\advance\hsize-\width\FrameRestore}%
  \setlength{\leftmargini}{1.6em}%
  \setlength{\parindent}{0pt}%
  \noindent\ignorespaces
}{\endMakeFramed}
\newenvironment{algorithmstep}{\begin{schedulebox}{stepblue}}{\end{schedulebox}}
\newenvironment{runningexample}{\begin{schedulebox}{examplegreen}}{\end{schedulebox}}

\definecolor{req1}{HTML}{A9D5F4}
\definecolor{req2}{HTML}{97DDCC}
\definecolor{req3}{HTML}{F8CE88}
\definecolor{req4}{HTML}{CCBDF1}
\definecolor{req5}{HTML}{F7B7AC}
\definecolor{req6}{HTML}{CBDD94}
\definecolor{trink}{HTML}{18334A}
\definecolor{trfail}{HTML}{A32E24}
\definecolor{trpass}{HTML}{146049}
\newenvironment{trdiagram}{%
  \par\smallskip\centering
  \begin{tikzpicture}[x=1pt,y=-1pt,inner sep=0pt,outer sep=0pt,
    font=\sffamily\small,text=trink,>=stealth]
}{\end{tikzpicture}\par\smallskip}
\newcommand{\trtile}[6]{%
  \filldraw[fill=req#1,draw=req#1!75!trink,rounded corners=2pt]
    ({#2-#4/2},{#3-#5/2}) rectangle ({#2+#4/2},{#3+#5/2});
  \node at ({#2},{#3}) {#6};}
\newcommand{\trrow}[2]{%
  \trtile{#1}{13}{#2}{19}{14}{\textbf{#1}}}
\newcommand{\trgrid}[3][Total slots]{%
  \node[anchor=west] at (3,0) {\textbf{Request}};
  \node at (94,0) {\textbf{#3}};
  \foreach \u in {0,...,#2}{
    \node at ({153+43*\u},0) {$\tau=\u$};
    \draw[trink!18] ({153+43*\u},9) -- ({153+43*\u},81);}
  \draw[trink!40] (2,83) -- ({173+43*#2},83);
  \node[anchor=west] at (3,94) {\textbf{#1}};}
\newcommand{\trslots}[4]{%
  \foreach \val [count=\j from 0] in {#4}{
    \trtile{#1}{153+43*(#3+\j)}{#2}{40}{15}{\val}}}
\newcommand{\trpair}[3]{%
  \node at (43,-15) {\textbf{#2}};
  \node at (280,-15) {\textbf{#3}};
  \draw[trink!35] (90,-20) -- (90,62);
  \node at (19,0) {Req.};
  \node at (60,0) {$\tau=0$};
  \trtile{3}{19}{17}{19}{14}{\textbf{3}}
  \trtile{3}{60}{17}{40}{15}{8}
  \node at (112,0) {Req.};
  \foreach \u [count=\j from 0] in {#1}{
    \node at ({160+60*\j},0) {$\tau=\u$};
    \draw[trink!18] ({160+60*\j},8) -- ({160+60*\j},62);}
  \foreach \i/\y in {4/17,1/35,2/53}{
    \trtile{\i}{112}{\y}{19}{14}{\textbf{\i}}}}
\newcommand{\trpairslots}[4]{%
  \foreach \val [count=\j from 0] in {#4}{
    \trtile{#1}{160+60*(#3+\j)}{#2}{56}{15}{\val}}}
\newcommand{\trtotals}[1]{%
  \foreach \val [count=\j from 0] in {#1}{
    \node at ({153+43*\j},94) {\textbf{\val}};}}
\newcommand{\trfourrows}[4]{%
  \foreach \i/\y/\start in {3/18/#1,2/36/#2,1/54/#3,4/72/#4}{
    \trrow{\i}{\y}
    \node at (94,\y) {$\start$};}}
\newcommand{\trscan}[4]{%
  \trtile{#1}{#2}{#3}{#4}{17}{\textbf{#1}}}

\clearpage
\begingroup
\section{The Time-Asymmetry Scheduling Algorithm}\label{app:time-asymmetry-algorithm}

We now present the \emph{Time-Asymmetry} scheduling algorithm, a clairvoyant polynomial-time
scheduler that approaches optimal latency performance for large-scale LLM
serving. At each timestep, Time-Asymmetry decides which requests in the
request waiting queue should begin decoding. Once a request's decoding
starts, it will generate its output tokens until completion.

For each newly arrived request in the waiting queue, Time-Asymmetry will
assign it a \emph{planned start time} $e_i$, also known as its eligibility
timestamp, the earliest timestep at which the scheduler will consider
starting its decoding, in a sense made precise below.

Our explanation of the scheduling algorithm will use the running example
setup below.

\begin{runningexample}
\begin{minipage}{\hsize}
\textit{Running example.}
Let $M=15$. The last column gives the memory occupied while decoding each
successive output token.
\par\smallskip
{\centering
\setlength{\tabcolsep}{3pt}
\begin{tabular}{@{}cccccl@{}}
\hline
Request $i$ & Arrival $a_i$ & Prompt $s_i$ & Output $o_i$ & Volume $v_i$ & Occupied memory per decoding step \\
\hline
1 & 0 & 7 & 2 & 17 & $8,9$ \\
2 & 0 & 2 & 3 & 12 & $3,4,5$ \\
3 & 0 & 7 & 1 &  8 & $8$ \\
4 & 0 & 8 & 2 & 19 & $9,10$ \\
5 & 1 & 3 & 2 &  9 & $4,5$ \\
6 & 1 & 4 & 2 & 11 & $5,6$ \\
\hline
\end{tabular}\par}
\end{minipage}
\end{runningexample}

At each timestep $t$, the Time-Asymmetry scheduler executes the following procedure.

\subsection*{Stage 1. Check Newly Arrived Requests to Decide How to Process Them}

\begin{algorithmstep}
\textbf{Step 1. Check whether the newly arrived requests can all start together.}
At timestep $t$, consider only the newly arrived requests and assume, for
the purpose of this step, that the GPU memory is empty. If they can all start together and run to
completion without exceeding $M$ at any timestep, set $e_i=t$ for each
and go to Step~7. If no requests arrive, go directly to Step~7.
Otherwise, use Steps~2--6 to determine the planned start time $e_i$ of
each newly arrived request $i$.
\end{algorithmstep}

\begin{runningexample}
\begin{minipage}{\hsize}
\textit{Running example.} Check each group of arrivals separately against $M=15$.
\begin{trdiagram}
  \node[anchor=west] at (0,0) {\textbf{Arrivals at $t=0$}};
  \node[anchor=west] at (252,0) {\textbf{Arrivals at $t=1$}};
  \node[anchor=west] at (0,17) {Request};
  \node[anchor=west] at (0,35) {First step};
  \node[anchor=west] at (252,17) {Request};
  \node[anchor=west] at (252,35) {Both steps};
  \foreach \i/\x/\slots in {1/67/8,2/108/3,3/149/8,4/190/9,5/327/{4, 5},6/377/{5, 6}}{
    \trscan{\i}{\x}{17}{37}
    \node at (\x,35) {\slots};}
  \draw[trink!35] (0,44) -- (210,44) (252,44) -- (423,44);
  \node[anchor=west,text=trfail] at (0,56) {$8+3+8+9=28>15$};
  \node[anchor=west] at (0,72) {First tokens exceed $M$. Go to Step 2.};
  \node[anchor=west,text=trpass] at (252,56) {$4+5=9$, then $5+6=11$};
  \node[anchor=west] at (252,72) {Both steps fit. Set $e_5=e_6=1$.};
  \draw[trink!20] (232,-4) -- (232,77);
\end{trdiagram}
\end{minipage}
\end{runningexample}

\subsection*{Stage 2. Processing Large Arrivals}

\begin{algorithmstep}
\textbf{Step 2. Sort the newly arrived requests into a list and divide it into sublists.}
Sort by increasing volume $v_i$, breaking ties by shorter output length
$o_i$, then by smaller request index $i$. Let $q$ be the smallest power
of two at least as large as the output length of the first request in the
list. The first sublist runs from the beginning of the list up to, but
excluding, the first request with output length greater than $q$.
If no such request exists, take the entire list. Sequentially repeat this
procedure on the remaining requests in the list, creating more sublists
until all requests are exhausted.
\end{algorithmstep}

\begin{runningexample}
\begin{minipage}{\hsize}
\textit{Running example.} Sorting by volume gives $[3,2,1,4]$.
\begin{trdiagram}
  \node[anchor=west] at (0,0) {\textbf{Request}};
  \node[anchor=west] at (0,21) {Volume $v_i$};
  \node[anchor=west] at (0,37) {Output length $o_i$};
  \foreach \i/\x/\v/\o in {3/145/8/1,2/237/12/3,1/310/17/2,4/383/19/2}{
    \trscan{\i}{\x}{0}{65}
    \node at (\x,21) {\v};
    \node at (\x,37) {\o};}
  \draw[trink!50,dashed] (191,-9) -- (191,52);
  \draw[trink,thick] (112,46) -- (112,51) -- (178,51) -- (178,46)
    (204,46) -- (204,51) -- (416,51) -- (416,46);
  \node at (145,64) {$[3]\quad q=1$};
  \node at (310,64) {$[2,1,4]\quad q=4$};
\end{trdiagram}
Since $3>1$, request 2 begins the second sublist with $q=4$.
\end{minipage}
\end{runningexample}

\begin{algorithmstep}
\textbf{Step 3. Independently create a ``reverse schedule'' for each sublist as follows:}

Imagine running the GPU backwards in time. The GPU starts off with zero
memory usage. When request $i$ starts processing, it starts with $s_i+o_i$
slots of occupied memory, uses one fewer slot each decoding step, then
releases all remaining memory slots after $o_i$ timesteps. In this scenario,
apply the following scheduler rules:
\begin{enumerate}
\setlength{\itemsep}{3pt}\setlength{\parsep}{0pt}
\item The waiting queue is the sublist in reverse order. Hence, the request
with the largest volume in the sublist is queued first.
\item The next request $i$ in the waiting queue is admitted the moment its
$s_i+o_i$ slots fit within GPU memory capacity $M$ alongside all actively
processing requests.
\item Requests run until completion.
\end{enumerate}
\end{algorithmstep}

\begin{runningexample}
\begin{minipage}{\hsize}
\textit{Running example.} Coloured cells show slots used. Timesteps $\tau$ within each sublist are reversed.
\begin{trdiagram}
  \trpair{4,3,...,0}{$[3]\to[3]$}{$[2,1,4]\to[4,1,2]$}
  \trpairslots{4}{17}{0}{10,9}
  \trpairslots{1}{35}{2}{9,8}
  \trpairslots{2}{53}{2}{5,4,3}
  \foreach \x/\v in {160/10,220/9}{
    \draw[trfail,dashed,rounded corners=2pt] ({\x-28},27.5) rectangle ({\x+28},42.5);
    \node[text=trfail] at (\x,35) {$\v+9>15$};}
  \draw[trpass,fill=trpass!8,rounded corners=2pt] (252,63.5) rectangle (308,78.5);
  \node[text=trpass] at (280,71) {$9+5<15$};
\end{trdiagram}
\end{minipage}
\end{runningexample}

\begin{algorithmstep}
\textbf{Step 4. Reverse each ``reverse schedule'' to obtain a ``forward schedule.''}
Read the columns from right to left.
\end{algorithmstep}

\begin{runningexample}
\begin{minipage}{\hsize}
\textit{Running example.} Keep the single column for $[3]$ and reverse the five columns for $[2,1,4]$.
\begin{trdiagram}
  \trpair{0,...,4}{Sublist $[3]$}{Sublist $[2,1,4]$}
  \trpairslots{4}{17}{3}{9,10}
  \trpairslots{1}{35}{1}{8,9}
  \trpairslots{2}{53}{0}{3,4,5}
\end{trdiagram}
\end{minipage}
\end{runningexample}

\ifdim\dimexpr\pagegoal-\pagetotal\relax<15\baselineskip\newpage\fi
\begin{algorithmstep}
\textbf{Step 5. Concatenate the sublists' forward schedules in the sublist order given in Step~2.}
The next sublist's schedule begins on the timestep immediately following
the previous sublist's schedule's final timestep.
\end{algorithmstep}

\begin{runningexample}
\begin{minipage}{\hsize}
\textit{Running example.} Place the five timesteps for $[2,1,4]$ after the single timestep for $[3]$.
\begin{trdiagram}
  \node at (153,-18) {$[3]$};
  \node at (282,-18) {$[2,1,4]$};
  \draw[trink!60] (133,-7) -- (133,-11) -- (173,-11) -- (173,-7)
    (176,-7) -- (176,-11) -- (388,-11) -- (388,-7);
  \trgrid[Total memory occupancy]{5}{Start}
  \trfourrows{0}{1}{2}{4}
  \trslots{3}{18}{0}{8}
  \trslots{2}{36}{1}{3,4,5}
  \trslots{1}{54}{2}{8,9}
  \trslots{4}{72}{4}{9,10}
  \trtotals{8,3,12,14,9,10}
  \draw[dashed,trink!65] (174.5,8) -- (174.5,81);
\end{trdiagram}
\end{minipage}
\end{runningexample}

\begin{algorithmstep}
\textbf{Step 6. Move each request as early as possible.}
Take the schedule created in Step~5 and iterate over the requests in the
increasing-volume order given in Step~2. On each iteration, modify the
start time of the corresponding request to the earliest possible start
time where the schedule produced as a result of the modification will
not run out of memory at any timestep. Iterate through the request list
only once.

Let $\tau_i$ be request $i$'s start timestep in the resulting schedule,
measured \emph{relative} to its arrival timestep $a_i$. Its planned start
time is then $e_i=a_i+\tau_i$.
\end{algorithmstep}

\begin{runningexample}
\begin{minipage}{\hsize}
\textit{Running example.} In order $[3,2,1,4]$, move requests earlier wherever possible.
\begin{trdiagram}
  \node at (94,-12) {\textbf{Start timestep}};
  \trgrid[Total memory occupancy]{5}{(before $\to$ after)}
  \trfourrows{0\to0}{1\to0}{2\to1}{4\to3}
  \trslots{3}{18}{0}{8}
  \trslots{2}{36}{0}{3,4,5}
  \trslots{1}{54}{1}{8,9}
  \trslots{4}{72}{3}{9,10}
  \tikzset{visit/.style={circle,draw=trink,fill=white,minimum size=13pt,
    font=\sffamily\small\bfseries}}
  \node[visit] at (187,18) {1};
  \node[anchor=west,fill=examplegreen!5,inner sep=1pt] at (197,18) {No adjustment};
  \foreach \x/\y/\order in {282/36/2,282/54/3,368/72/4}{
    \node[visit] at ({\x+10},\y) {\order};
    \draw[->,thick,trink] ({\x+2},\y) -- ({\x-17},\y);}
  \trtotals{11,12,14,9,10,0}
\end{trdiagram}
Let $\tau_i$ denote request $i$'s adjusted start timestep in the diagram.
\[
\begin{aligned}
e_3 &= a_3+\tau_3=0+0=0, & e_2 &= a_2+\tau_2=0+0=0,\\
e_1 &= a_1+\tau_1=0+1=1, & e_4 &= a_4+\tau_4=0+3=3.
\end{aligned}
\]
\end{minipage}
\end{runningexample}

\subsection*{Stage 3. Scheduling Decision}

\begin{algorithmstep}
\textbf{Step 7. Decide which waiting requests to consider for admission this timestep.}
At timestep $t$, consider all waiting requests with $e_i\leq t$ in
increasing volume order, breaking ties by earlier arrival $a_i$, then
by smaller request index $i$. Use Step~8 to decide which requests to admit on this timestep.
\end{algorithmstep}

\begin{runningexample}
\begin{minipage}{\hsize}
\begin{trdiagram}
  \node[anchor=west] at (0,0) {\normalfont\itshape Example at $t=0$};
  \node[anchor=west] at (0,20) {Request};
  \node[anchor=west] at (0,37) {Planned start $e_i$};
  \foreach \i/\x/\e in {3/137/0,2/213/0,1/307/1,4/383/3}{
    \trscan{\i}{\x}{20}{67}
    \node at (\x,37) {\e};}
  \draw[trink!40] (260,-5) -- (260,43);
  \node[text=trpass] at (175,0) {\textbf{Consider $[3,2]$ now}};
  \node at (345,0) {Leave $[1,4]$ waiting};
\end{trdiagram}
\end{minipage}
\end{runningexample}

\begin{algorithmstep}
\textbf{Step 8. Decide which requests to admit.}
Consider the candidate requests identified in Step~7 for admission this timestep, in the order specified there.
Apply the admission rules below for each candidate request visited.

\medskip\noindent\textbf{Definitions}
\begin{itemize}
\setlength{\itemsep}{3pt}
\item If admitted now, request $i$ would occupy $s_i+k$ memory slots at
timestep $u=t+k-1$ for each output token $k=1,\ldots,o_i$.
\item $A(u)$ is the memory occupied at $u$ by requests already admitted,
including those admitted earlier this timestep.
\item $F(u)$ is the memory that would be occupied at timestep $u$ if the
following requests had started at their planned start times.
\begin{itemize}
\item All requests whose planned start times have passed ($e_j<t$).
\item All requests whose planned start time is now ($e_j=t$) that we have
considered so far in Step~8.
\end{itemize}
\item $P_t := \max_{j:e_j\le t}p_j,\qquad g_t := \lfloor\sqrt{MP_t}\rfloor.$
\end{itemize}

\noindent\textbf{Admission rules}
\begin{enumerate}
\item \textbf{Skip request $i$ and consider the next request} if $e_i<t$
and, for some output token $k$,
\[
  A(u)+s_i+k>F(u)+g_t.
\]
\item Otherwise, \textbf{stop admitting requests for this timestep}
if, for some output token $k$,
\[
  A(u)+s_i+k>M.
\]
\item Otherwise, \textbf{admit request $i$} and consider the next request.
\end{enumerate}
\end{algorithmstep}

\begin{runningexample}
\begin{minipage}{\hsize}
\textit{Running example.}
\begin{trdiagram}
  \node[anchor=west] at (0,0) {\textbf{Timestep}};
  \node[anchor=west] at (67,0) {\textbf{Candidate requests from Step~7 and their admission decisions from Step~8}};
  \foreach \t in {0,...,5}{
    \node at (23,{19+20*\t}) {$t=\t$};
    \draw[trink!15] (0,{9+20*\t}) -- (452,{9+20*\t});}
  \foreach \i/\x/\y/\decision/\ink in {
    3/78/19/Start/trpass,2/217/19/Start/trpass,
    5/78/39/Start/trpass,6/217/39/Stop admissions/trfail,1/356/39/Not reached/trink!70,
    6/78/59/Start/trpass,1/217/59/Skip/orange!65!black,
    1/78/79/Skip/orange!65!black,4/217/79/Start/trpass,
    1/78/99/Stop admissions/trfail,1/78/119/Start/trpass}{
    \trtile{\i}{\x}{\y}{22}{15}{\textbf{\i}}
    \node[anchor=west,text=\ink] at ({\x+30},\y) {\textbf{\decision}};}
  \foreach \y in {19,39,59,79}{
    \draw[->,trink!65] (145,\y) -- (193,\y);}
\end{trdiagram}
\end{minipage}
\end{runningexample}

In Appendix~\ref{app:time-asymmetry-runtime} (Theorem~\ref{thm:time-asymmetry-runtime}),
we prove that Time-Asymmetry runs in polynomial time.

\clearpage
\endgroup
\section{Time-Asymmetry Pseudocode}\label{app:time-asymmetry}
\begingroup
\setlength{\parskip}{1.5pt}
\newcounter{trline}
\newcommand{\trline}[2]{\par\noindent
  \makebox[1.6em][r]{\stepcounter{trline}\textcolor{stepblue}{\arabic{trline}}}%
  \hspace{1em}\hspace*{#1em}#2\par}
\newcommand{\trheading}[1]{\par\medskip\noindent\textbf{#1}\par\smallskip}
\newcommand{\trmem}{\mathbf{m}}

Number requests in arrival order, preserving their input order when they arrive together.
At each timestep $t$, Time-Asymmetry calls \textsc{Plan} once for the requests
arriving together at $t$. It then decides which waiting requests start.
The planned start $e_i$ can precede the actual start $b_i$.

For a request $i$ starting at $b$, let $\trmem_i(b)$ be its memory usage
over time. Its entry at timestep $u$ is
\[
  \trmem_i(b)[u]=
  \begin{cases}
    s_i+k & \text{if }u=b+k-1\text{ for some }k\in\{1,\ldots,o_i\},\\
    0 & \text{otherwise}.
  \end{cases}
\]
Write $\max(X)$ for the maximum of a memory profile $X$ over time.
Store each profile by the intervals on which it is linear.
Appendix~\ref{app:time-asymmetry-runtime} explains how to find the earliest feasible
start in line~15 and skip timesteps in line~28 for finite workloads.
For feasible workloads, $p_i=s_i+o_i\le M$ and
$v_i=s_i o_i+o_i(o_i+1)/2$.

Write $\textsc{Blocked}(X,i,C)$ for the set of nonnegative integer starts
$b$ at which adding request $i$ to $X$ exceeds the limit $C$ during its
decoding. Equivalently, $b$ is blocked if and only if
\[
 X[u]+s_i+u-b+1>C
 \quad\text{for some integer }u\in[b,b+o_i-1].
\]

\trheading{Plan$(G,t)$ \quad Steps 1--6 of Appendix~\ref{app:time-asymmetry-algorithm}}
\noindent $G$ contains only the requests arriving at $t$. Plan these requests
on an empty GPU with capacity $M$. Let $r_i$ count the timesteps from the
start of the reverse simulation of request $i$'s sublist until $i$ starts.
The forward start $\tau_i$ is measured from arrival.
\par\smallskip\hrule\smallskip
\trline{0}{\textbf{if} $G=\varnothing$ \textbf{then return}}
\trline{0}{\textbf{if} $\max\bigl(\sum_{i\in G}\trmem_i(0)\bigr)\le M$ \textbf{then}}
\trline{1.5}{Set $e_i\gets t$ for every $i\in G$ and \textbf{return}.}
\trline{0}{$L\gets$ requests in $G$ sorted by increasing $(v_i,o_i,i)$}
\trline{0}{$R\gets$ a copy of $L$}
\trline{0}{$c\gets 0$ \quad (start of the next sublist)}
\trline{0}{\textbf{while} $R$ is nonempty \textbf{do}}
\trline{1.5}{$j\gets$ first request in $R$}
\trline{1.5}{$q\gets$ smallest power of two with $q\ge o_j$}
\trline{1.5}{$S\gets$ longest prefix of $R$ in which every request $i$ has $o_i\le q$}
\trline{1.5}{Remove this prefix from $R$.}
\trline{1.5}{Reverse the order of requests in $S$.}
\trline{1.5}{$r\gets 0$, \quad $X\gets\mathbf{0}$ \quad (memory used in the reverse simulation)}
\trline{1.5}{\textbf{for} $i$ in $S$ in this reversed order \textbf{do}}
\trline{3}{$r\gets$ earliest $u\ge r$ with $X[u]+p_i\le M$}
\trline{3}{$r_i\gets r$}
\trline{3}{Add $p_i-(u-r)$ to $X[u]$ on the interval $[r,r+o_i-1]$.}
\trline{1.5}{$h\gets\max_{i\in S}(r_i+o_i)$ \quad (duration of this sublist)}
\trline{1.5}{\textbf{for} $i$ in $S$ \textbf{do} $\tau_i\gets c+h-(r_i+o_i)$}
\trline{1.5}{$c\gets c+h$}
\trline{0}{$X\gets\sum_{i\in G}\trmem_i(\tau_i)$}
\trline{0}{\textbf{for} $i$ in $L$ in forward order \textbf{do}}
\trline{1.5}{$X\gets X-\trmem_i(\tau_i)$}
\trline{1.5}{$\tau_i\gets$ smallest integer $b\ge0$ outside $\textsc{Blocked}(X,i,M)$}
\trline{1.5}{$X\gets X+\trmem_i(\tau_i)$}
\trline{1.5}{$e_i\gets a_i+\tau_i$}
\smallskip\hrule

\clearpage
\trheading{Time-Asymmetry \quad Steps 7--8 of Appendix~\ref{app:time-asymmetry-algorithm}, with a call to Plan at each timestep}
\noindent $W$ contains the requests that have arrived but have not started.
For each timestep $u$, $A[u]$ counts the memory required at $u$ by requests
already started. $F[u]$ counts the memory required at $u$ if every request
recorded in $F$ so far had started at its planned time. Both profiles persist
across timesteps.

\noindent In each scan, \textbf{continue} advances to the next request in
$Q$. Once $\mathit{stopped}$ becomes true, the scan continues only to
record the remaining planned starts in $F$.
\par\medskip\hrule\smallskip
\trline{0}{$W\gets\varnothing$, \quad $A\gets\mathbf{0}$, \quad $F\gets\mathbf{0}$, \quad $P_{-1}\gets 0$}
\trline{0}{\textbf{for} $t=0,1,2,\ldots$ \textbf{do}}
\trline{1.5}{$G\gets$ requests arriving at $t$}
\trline{1.5}{\textsc{Plan}$(G,t)$}
\trline{1.5}{$W\gets W\cup G$}
\trline{1.5}{$Q\gets$ requests $i\in W$ with $e_i\le t$, sorted by increasing $(v_i,a_i,i)$}
\trline{1.5}{$P_t\gets\max\bigl(\{P_{t-1}\}\cup\{p_i:i\in Q,\ e_i=t\}\bigr)$}
\trline{1.5}{$g_t\gets\lfloor\sqrt{MP_t}\rfloor$}
\trline{1.5}{$\mathit{stopped}\gets\mathrm{false}$}
\trline{1.5}{\textbf{for} $i$ in $Q$ in order \textbf{do}}
\trline{3}{\textbf{if} $e_i=t$ \textbf{then} $F\gets F+\trmem_i(t)$}
\trline{3}{\textbf{if} $\mathit{stopped}$ \textbf{then continue}}
\trline{3}{\textbf{if} $e_i<t$ \textbf{then}}
\trline{4.5}{\textbf{if} $t\in\textsc{Blocked}(A-F,i,g_t)$ \textbf{then}}
\trline{6}{\textbf{continue}}
\trline{3}{\textbf{if} $t\in\textsc{Blocked}(A,i,M)$ \textbf{then}}
\trline{4.5}{$\mathit{stopped}\gets\mathrm{true}$}
\trline{4.5}{\textbf{continue}}
\trline{3}{$b_i\gets t$}
\trline{3}{$A\gets A+\trmem_i(t)$}
\trline{3}{$W\gets W\setminus\{i\}$}
\trline{1.5}{Generate one token for each started, unfinished request.}
\trline{1.5}{Release the memory of requests that just completed.}
\smallskip\hrule\medskip

\noindent Before the scan, $P_t$ is the largest peak among \emph{all} requests
with $e_i\le t$, even completed requests, or zero if there are none.
During the scan, $F$ includes a request
with $e_i=t$ only once the scan reaches it. A request left in $W$ keeps its
original $e_i$.

\endgroup

\paragraph{Computing blocked starts.}
All calls have $C\ge p_i$, since $M\ge p_i$ and, when $e_i<t$,
$g_t=\lfloor\sqrt{MP_t}\rfloor\ge P_t\ge p_i$. Ignore intervals where
$X$ is zero. On each remaining interval $[\ell,r]$, write $X[u]=au+c$.
The request overlaps it precisely when $\max(0,\ell-o_i+1)\le b\le r$.
Fix such a start $b$. On the overlap, the quantity we test against $C$ is
$(a+1)u+c+s_i-b+1$. Since $a$ is an integer, this quantity is increasing
in $u$ for $a\ge0$ and non-increasing for $a<0$. It therefore peaks at
\[
 u_*=\begin{cases}
 \min(r,b+o_i-1),&a\ge0,\\
 \max(\ell,b),&a<0.
 \end{cases}
\]
The second case matters because $A-F$ can decrease. Since all quantities
are integers, the peak exceeds $C$ exactly when $(a+1)u_*+c+s_i-b\ge C$.
To solve for $b$, split the range of starts at $b=r-o_i+1$ in the first
case and $b=\ell$ in the second. On each side, $u_*$ is either constant
or linear in $b$, so the inequality gives at most one
interval. Take the union over all pieces of $X$. In Step~6, sort and merge
these intervals and take the first nonnegative integer outside the union.

\clearpage
\section{Polynomial-Time Complexity of Time-Asymmetry}\label{app:time-asymmetry-runtime}

\begin{theorem}\label{thm:time-asymmetry-runtime}
For feasible workloads, Time-Asymmetry computes the entire burst schedule,
represented by the request start times, in polynomial time and makes each
scheduling decision in polynomial time for continuous arrivals.
\end{theorem}

\begin{proof}
We measure input size by the number of bits needed to encode $M$ and
$(s_i,o_i)_{i=1}^n$ for a burst, or $M$, $t$, and
$(a_i,s_i,o_i)_{i:\,a_i\le t}$ for a decision at timestep $t$ under
continuous arrivals. In the latter case, $n$ counts all requests that
have arrived by timestep $t$, including those arriving at $t$.
Since each request runs until completion, its start time $b_i=t_{i,1}$
determines every token time $t_{i,k}=b_i+k-1$.
We count the work of computing the schedule, excluding token generation.

Step numbers refer to Appendix~\ref{app:time-asymmetry-algorithm} and
line numbers to the pseudocode in Appendix~\ref{app:time-asymmetry}.

\paragraph{Planning and admission.}
Each request changes the slope and intercept of a memory profile only at
its start and completion. For $A-F$, we count both the actual start and
completion in $A$ and the planned start and completion in $F$, giving at
most four such changes per request.
Sorting and accumulating these changes gives $O(n)$ linear pieces.
On each piece the maximum occurs at an endpoint. In the reverse simulation
(line~15), solve $X[u]+p_i\le M$ on successive pieces to find the first fit.
This single capacity check suffices because each running request's memory
usage decreases in reverse time until it finishes.

By Appendix~\ref{app:time-asymmetry}, each linear piece contributes at most
two intervals to \textsc{Blocked}, giving $O(n)$ intervals per call. Step~6 makes one
call per request, and a scan in Step~8 makes at most two per candidate.
Together with sorting and splitting the lists, this gives polynomial work
for planning and for each scan.

\paragraph{Burst arrivals.}
All requests share one feasible plan. Indeed, reversing a schedule preserves
the memory used in each column, the sublists do not overlap, and Step~6
keeps the plan feasible. Consider requests in order of planned start,
breaking ties by the scan order in Step~7. If all earlier requests started
as planned, no earlier candidate stopped admissions at $e_i$, so the scan
reaches request $i$. At $t=e_i$ the test in line~40 does not apply, and
adding $i$ uses at most the planned memory at every timestep. Thus by
induction $b_i=e_i$ for every request, and \textsc{Plan} gives the entire schedule.

\paragraph{Continuous arrivals.}
To recover the decision at $t$ without saved state, simulate only the
requests arriving through $t$, since later arrivals cannot affect it.
Call \textsc{Plan} independently for each arrival group and compute all
starts on this finite input. The requests admitted at $t$ are those with $b_i=t$.

A request enters $Q$ and can affect $F$ and $g_u$ only at its planned
start $u=e_i$. An admission updates $A$ and removes the request from
future scans. After either event, scan again at the next timestep.

In a scan at time $u$ with neither event, every candidate satisfies $e_i<u$.
Until the next planned start or admission, the ordered list $Q$, the
threshold $g_u$, and the profiles $A$ and $F$ stay fixed. The profiles
already encode future completions at their absolute times.
For every $i\in Q$, including untested candidates, consider both sets
$\textsc{Blocked}(A-F,i,g_u)$ and $\textsc{Blocked}(A,i,M)$.
For an interval $[\ell,r]$ in either set, membership can change only at
$\ell$ or $r+1$. Until the next such change or planned start, the same
candidates face the same tests in the same order, so each scan again
admits nobody. We can therefore jump to the earliest of these times
strictly after $u$. If $Q$ is empty, jump to the next planned start.
Otherwise some test blocked a request at $u$, and its interval has a
finite right endpoint because both profiles eventually vanish.

There are at most $2n$ timesteps with a planned start or admission.
In each gap between them, the two fixed sets per candidate have
$O(n^2)$ boundaries in total across all candidates.
After the first scan in the gap, each further scan
visits a distinct boundary. This gives $O(n^3)$ scans overall.

\paragraph{Size of the integers.}
Let $S=\sum_i o_i$ and take $t=0$ for a burst. Each reverse sublist
runs without idle timesteps, so each group's concatenated plan spans at
most $S$ timesteps. Step~6 can only move requests earlier, since their
previous starts remain feasible. Thus all requests are eligible by $t+S$.
From then on, if requests are waiting and none is running, the first
candidate $i$ passes both tests because future actual occupancy is zero,
$F$ is nonnegative, and $g_u\ge p_i$ at that timestep $u$.
Hence each unfinished timestep generates at least one of the at most $S$
remaining tokens. All requests finish by $H=t+2S$.

Each profile sums at most $2n$ signed linear terms, each with slope of
magnitude one and intercept of magnitude at most $M+H+1$. Volumes and
$MP_t$ are at most $M^2$. Thus all integers have polynomial bit length,
and arithmetic, including the integer square root, takes polynomial time.
\end{proof}

\clearpage
\section{Proof-of-Concept Simulations (Expanded)}\label{app:simulations}

\noindent\textbf{Reproducibility code:} \url{https://github.com/bao-jerry/Time-Asymmetry}

We simulate the Logical Serving Model exactly via CPU simulations in order
to empirically verify that Time-Asymmetry's asymptotic guarantees converge
quickly, as well as compare it against contemporary and classical scheduler
baselines. They are listed below. \emph{Clairvoyant ordering} means the
scheduler uses output length information from requests to make scheduling
decisions other than admission.

\begingroup\small\setlength{\tabcolsep}{3pt}
\setlength{\LTleft}{0pt}\setlength{\LTright}{0pt}
\renewcommand{\LTcaptype}{}
\begin{longtable}{@{\extracolsep{\fill}}p{0.29\linewidth}ccp{0.46\linewidth}@{}}
\hline
\noalign{\vskip 2pt}
\textbf{Baseline scheduler} & \begin{tabular}[c]{@{}c@{}}\textbf{Clairvoyant}\\\textbf{Ordering}\end{tabular} & \textbf{Simple} & \textbf{Reason for inclusion}\\[2pt]
\hline
\endhead
\hline
\endfoot
\raggedright First Come First Served (FCFS) & $\times$ & $\checkmark$ &
\raggedright The default queue ordering in vLLM, SGLang, and Hugging Face Transformers' continuous batching~\citep{vllmScheduler,sglangServerArguments,hfContinuousBatching}.\tabularnewline[4pt]
\raggedright Shortest Job First (SJF) & $\checkmark$ & $\checkmark$ &
\raggedright A classical latency-minimizing heuristic, proven optimal in various non-LLM scheduling settings~\citep{smith1956optimizers,pinedo2016scheduling}.\tabularnewline[4pt]
\raggedright Sorted-F with Local Swap Search\newline\citep{wang2025variable} & $\checkmark$ & $\checkmark$ &
\raggedright Wang et al.\ established the strongest known theoretical guarantee for heterogeneous burst workload scheduling prior to Kong et al.'s Smallest Volume First (SVF) method. Sorted-F with Local Swap Search was the best-performing scheduling method in Wang et al.'s main burst experiment, outperforming all five competing methods in mean end-to-end request latency.\tabularnewline[4pt]
\raggedright Smallest Volume First (SVF)\newline\citep{kong2026} & $\checkmark$ & $\checkmark$ &
\raggedright At the time of writing this paper, SVF had one of the strongest known worst-case latency guarantees for heterogeneous burst arrivals, with an upper bound approaching $3\times$ OPT.\tabularnewline[4pt]
\raggedright Clairvoyant Area-Order Greedy (AOG)\newline\citep{feng2026routing} & $\checkmark$ & $\times$ &
\raggedright At the time of writing this paper, AOG matched SVF's asymptotic guarantee for heterogeneous burst arrivals, with a latency upper bound approaching $3\times$ OPT under a different request admission rule than SVF.\tabularnewline
\end{longtable}
\endgroup

\subsection{Non-Adversarial Tests}\label{sec:non-adversarial-tests}
We use prompt and output lengths from the following four production LLM
trace datasets: Azure 2024 Conversation~\citep{azure2024inference},
Azure 2024 Code~\citep{azure2024inference}, Mooncake ToolAgent~\citep{mooncakeFAST25},
and Qwen-Bailian Thinking~\citep{qwenBailianTraces}.

We use the GPU memory capacities $M$ listed in Table~\ref{tab:memory-capacities}.

\begin{table}[H]
\centering
\caption{GPU memory capacities $M$ used in the non-adversarial tests, measured
in cacheable tokens and obtained from publicly available vLLM startup logs.}
\label{tab:memory-capacities}
\begin{tabular}{@{}rlll@{}}
\hline
$M$ (tokens) & Model & GPUs & Startup log\\
\hline
420,832 & Llama-3.1-8B-Instruct & $1\times$ H100 PCIe & \citet{vllmlog24230}\\
1,189,728 & Qwen3-1.7B-Base & $2\times$ H100 & \citet{vllmlog34005}\\
4,299,600 & Llama-3.1-8B-Instruct-FP8 & $8\times$ H100 & \citet{vllmlog20783}\\
\hline
\end{tabular}
\end{table}

For the eight-GPU configuration, we used the smallest capacity reported
across workers, as vLLM v0.9.2 assigns that capacity to every
worker~\citep{vllm092cache}.

For each trace and memory capacity $M$, we simulate both the burst arrival
setting and the continuous arrival setting using requests randomly sampled
with replacement from the trace dataset. For the burst simulations, we
sweep across the burst size $n$ from 1,000 to 100,000, and for the continuous arrival simulations,
we sweep across the workload's memory load $\rho$ from 0.25 to 0.98.

Finally, for each scheduler $A$ that we simulate, we compute an upper bound
for $\frac{\widehat T^{A}}{\widehat T^{\mathrm{OPT}}}$ by computing $A$'s
exact average end-to-end request latency (measured in timesteps), then
dividing it by a proven lower bound for the optimal scheduler's average
end-to-end request latency, which we present in
Appendix~\ref{app:opt-latency-bounds} (Theorems~\ref{thm:burst-opt-latency-bound}
and~\ref{thm:continuous-opt-latency-bound}).

\begin{figure}[p]
\centering
\setlength{\abovecaptionskip}{3pt}
\includegraphics[width=\linewidth]{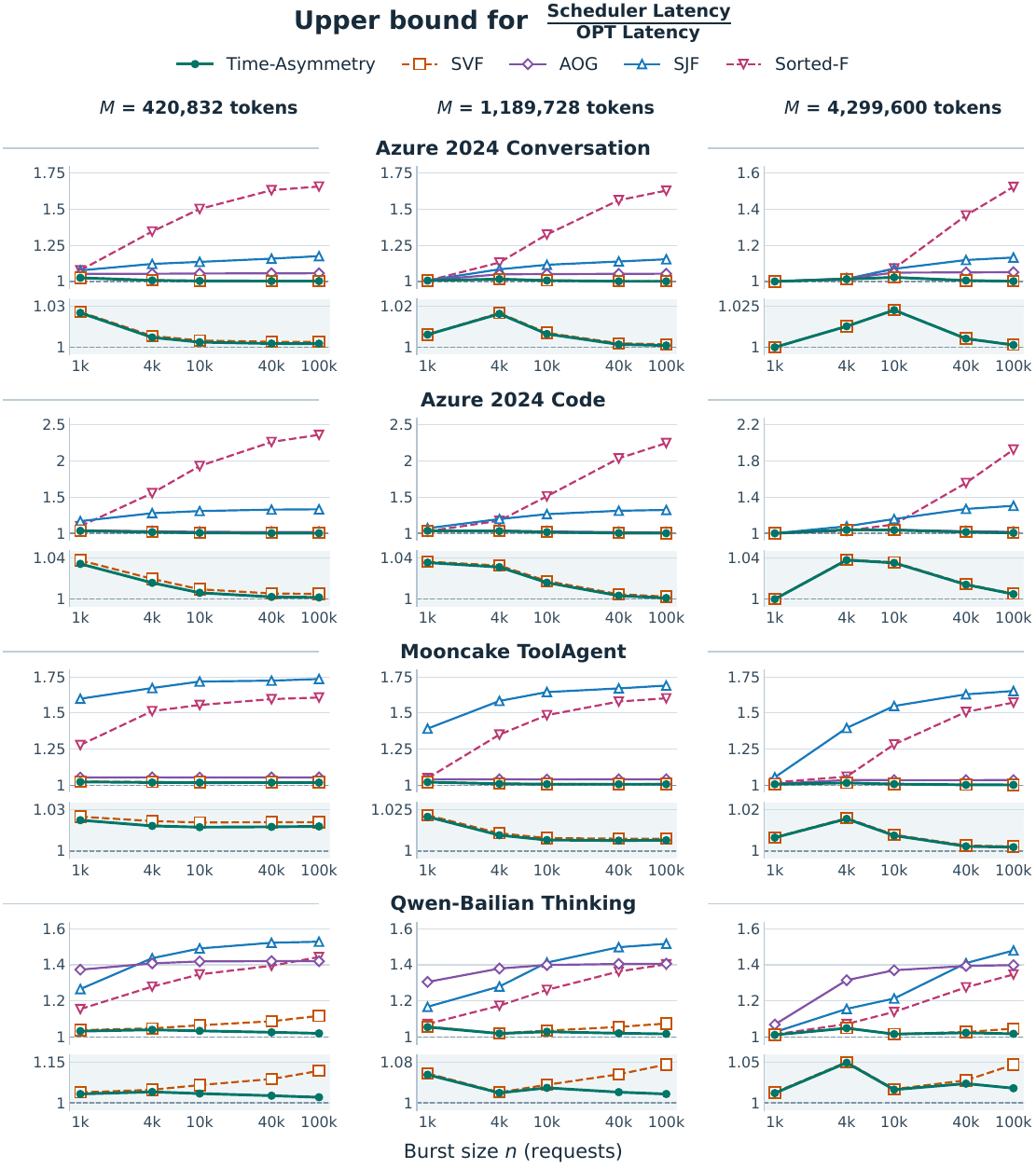}
\caption{\textbf{Burst arrivals.} Each point averages the upper bound over three random seeds. The shaded panels show Time-Asymmetry and SVF over a narrower range of latency ratios. Burst size $n$ is on a logarithmic scale.}
\label{fig:trace-burst}
\end{figure}

\begin{figure}[p]
\centering
\includegraphics[width=\linewidth]{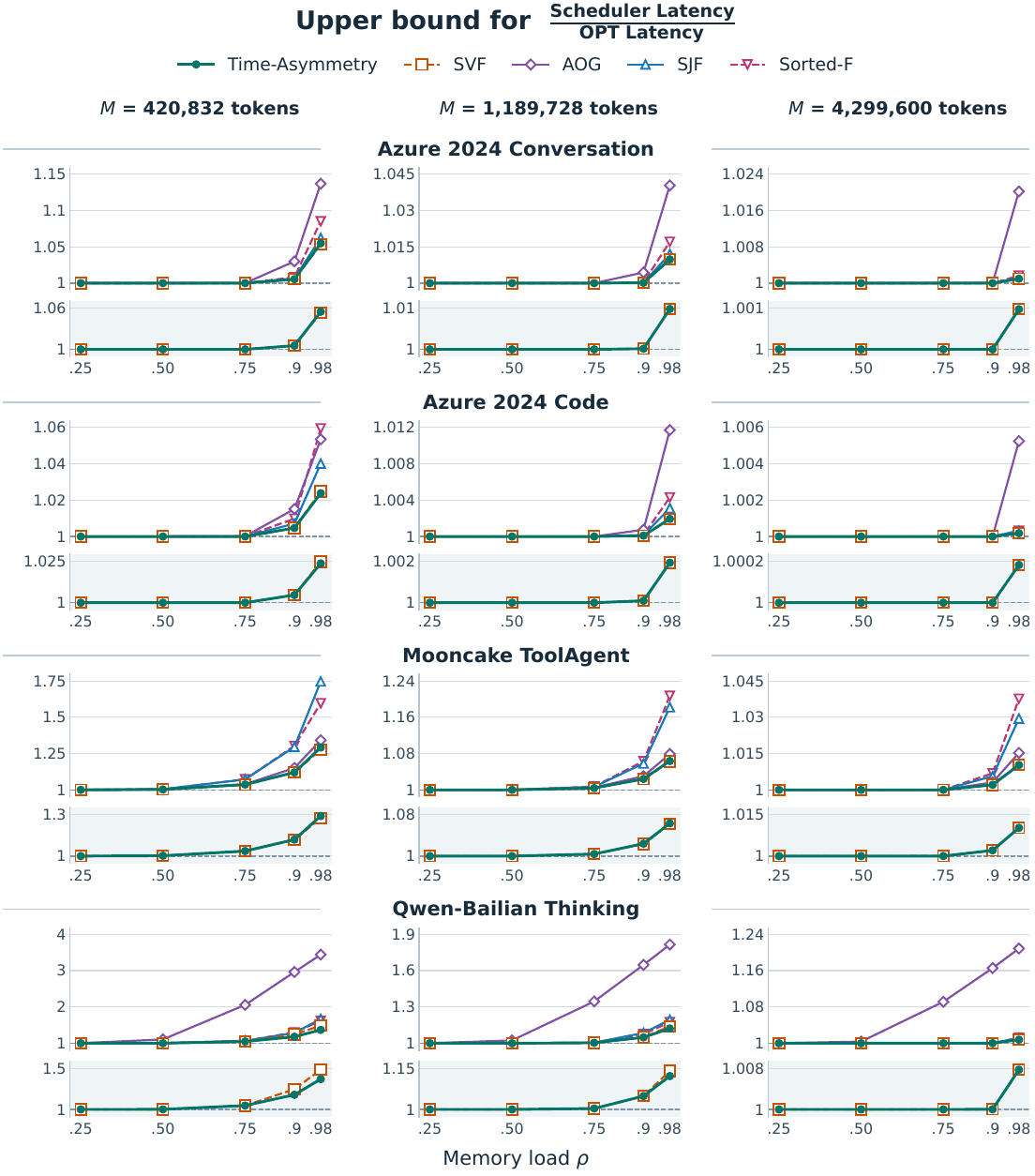}
\caption{\textbf{Continuous arrivals.} Each point averages the upper bound over three random seeds. The shaded panels show Time-Asymmetry and SVF over a narrower range of latency ratios.}
\label{fig:trace-continuous}
\end{figure}

The results for these experiments are summarized in
Figures~\ref{fig:trace-burst} and~\ref{fig:trace-continuous}.
We omit FCFS from both figures because its substantially poorer latency performance in
several configurations was stretching the scale of the graphs and making it
difficult to visually distinguish the other schedulers.

\clearpage

As can be seen in Figures~\ref{fig:trace-burst} and~\ref{fig:trace-continuous},
Time-Asymmetry was near-optimal in both the burst arrival setting and
the continuous arrival setting. In the burst setting, the upper bound
on $\frac{\widehat T^{\mathrm{Time\text{-}Asymmetry}}}{\widehat T^{\mathrm{OPT}}}$
remained within $1.05\times$ across 98.3\% of the configurations,
while in the continuous setting, it remained within $1.05\times$ across
88.3\% of the configurations. Whenever the upper bound
exceeded $1.05\times$, either the burst size $n$ was small or the memory
load $\rho$ approached 1, bringing the workload closer to the edge cases
of Time-Asymmetry's optimality guarantees.

\begingroup
\definecolor{gain}{HTML}{00683F}
\definecolor{loss}{HTML}{A12525}
\newcommand{\change}[1]{{\ifdim#1pt>0pt\color{gain}\else\ifdim#1pt<0pt\color{loss}\fi\fi$#1\%$}}
\captionsetup[table]{position=top,singlelinecheck=false,strut=off,skip=7pt}
\setlength{\intextsep}{0pt}
\newcommand{\best}[1]{{\boldmath\textbf{#1}}}
\renewcommand{\arraystretch}{1.00}
\noindent The head-to-head comparisons between Time-Asymmetry and the baseline schedulers are given in Tables~\ref{tab:mean}--\ref{tab:rate} below, for mean request latency, P95 request latency, P99 request latency, and request throughput. Each percentage represents the average percentage improvement of Time-Asymmetry over the corresponding baseline for the given metric. The latency figures were averaged over the same serving configurations as in the above mean latency experiments. The throughput figures were averaged over the same serving configurations, except across different values of $\rho$, since continuous serving throughput corresponds to the \emph{single} estimated maximum sustainable $\rho$ that does not result in an ever-growing request queue.

\par\medskip

\begin{table}[H]
\centering
\caption{Average percentage reduction in \textbf{mean request latency} with Time-Asymmetry.}
\label{tab:mean}
\begin{tabular*}{\linewidth}{@{\extracolsep{\fill}}lrrrr@{}}
\toprule
 & \multicolumn{2}{c}{\textbf{Burst arrivals}} & \multicolumn{2}{c}{\textbf{Continuous arrivals}}\\
\cmidrule(lr){2-3}\cmidrule(l){4-5}
\textbf{Baseline scheduler} & Overall & $n=100{,}000$ & Overall & $M=4{,}299{,}600$\\
\midrule
FCFS & \change{62.351} & \change{79.316} & \change{8.264} & \change{0.823} \\
SJF & \change{20.723} & \change{27.512} & \change{1.670} & \change{0.133} \\
Sorted-F & \change{23.267} & \change{38.719} & \change{1.634} & \change{0.179} \\
SVF & \change{0.619} & \change{1.494} & \change{0.224} & \change{0.000} \\
AOG & \change{7.876} & \change{9.314} & \change{5.850} & \change{2.134} \\
\bottomrule
\end{tabular*}
\end{table}
\par\vspace{12pt}
\begin{table}[H]
\centering
\caption{Average percentage reduction in \textbf{P95 request latency} with Time-Asymmetry.}
\label{tab:p95}
\begin{tabular*}{\linewidth}{@{\extracolsep{\fill}}lrrrr@{}}
\toprule
 & \multicolumn{2}{c}{\textbf{Burst arrivals}} & \multicolumn{2}{c}{\textbf{Continuous arrivals}}\\
\cmidrule(lr){2-3}\cmidrule(l){4-5}
\textbf{Baseline scheduler} & Overall & $n=100{,}000$ & Overall & $M=4{,}299{,}600$\\
\midrule
FCFS & \change{33.863} & \change{49.120} & \change{5.480} & \change{0.239} \\
SJF & \change{16.109} & \change{20.594} & \change{2.142} & \change{0.199} \\
Sorted-F & \change{9.918} & \change{22.886} & \change{1.847} & \change{0.215} \\
SVF & \change{0.627} & \change{1.581} & \change{0.618} & \change{0.000} \\
AOG & \change{9.157} & \change{10.345} & \change{0.762} & \change{0.597} \\
\bottomrule
\end{tabular*}
\end{table}
\par\vspace{12pt}
\begin{table}[H]
\centering
\caption{Average percentage reduction in \textbf{P99 request latency} with Time-Asymmetry.}
\label{tab:p99}
\begin{tabular*}{\linewidth}{@{\extracolsep{\fill}}lrrrr@{}}
\toprule
 & \multicolumn{2}{c}{\textbf{Burst arrivals}} & \multicolumn{2}{c}{\textbf{Continuous arrivals}}\\
\cmidrule(lr){2-3}\cmidrule(l){4-5}
\textbf{Baseline scheduler} & Overall & $n=100{,}000$ & Overall & $M=4{,}299{,}600$\\
\midrule
FCFS & \change{11.290} & \change{21.669} & \change{1.876} & \change{0.015} \\
SJF & \change{10.101} & \change{14.693} & \change{3.427} & \change{0.582} \\
Sorted-F & \change{2.069} & \change{8.941} & \change{3.060} & \change{0.572} \\
SVF & \change{1.836} & \change{4.644} & \change{0.342} & \change{0.000} \\
AOG & \change{9.616} & \change{11.668} & \change{8.701} & \change{5.156} \\
\bottomrule
\end{tabular*}
\end{table}
\clearpage
\renewcommand{\arraystretch}{1.08}
\begin{table}[H]
\centering
\caption{Average percentage increase in \textbf{request throughput} with Time-Asymmetry.}
\label{tab:rate}
\begin{tabular*}{\linewidth}{@{\extracolsep{\fill}}lrrrr@{}}
\toprule
 & \multicolumn{2}{c}{\textbf{Burst arrivals}} & \multicolumn{2}{c}{\textbf{Continuous arrivals}}\\
\cmidrule(lr){2-3}\cmidrule(l){4-5}
\textbf{Baseline scheduler} & Overall & $n=100{,}000$ & Overall & $M=4{,}299{,}600$\\
\midrule
FCFS & \change{-3.129} & \change{-2.896} & \change{-0.857} & \change{-0.510} \\
SJF & \change{7.703} & \change{15.849} & \change{-0.255} & \change{-0.258} \\
Sorted-F & \change{2.252} & \change{6.353} & \change{-0.341} & \change{-0.258} \\
SVF & \change{4.375} & \change{9.985} & \change{-0.425} & \change{-0.510} \\
AOG & \change{14.304} & \change{19.885} & \change{26.348} & \change{26.747} \\
\bottomrule
\end{tabular*}
\end{table}
\par\medskip
\noindent As can be seen, Time-Asymmetry matched or beat every baseline scheduler on average in terms of mean, P95, and P99 request latency, with SVF being its closest contender in latency performance. The performance gap between Time-Asymmetry and SVF was most pronounced for burst request throughput, in which Time-Asymmetry outperformed SVF by 4.375\% on average and 9.985\% at $n=100{,}000$. Time-Asymmetry lost to FCFS in throughput by a smaller margin, but with FCFS's tradeoff being that it exhibited by far the poorest overall latency performance among the evaluated schedulers. Furthermore, Time-Asymmetry beat every non-FCFS baseline in burst throughput, while its average losses in continuous throughput remained below 1\%.
\par\medskip
\noindent Finally, we show that Time-Asymmetry stays close to the optimal scheduler's performance. In Appendix~\ref{app:opt-latency-bounds}, we prove lower bounds for the optimal scheduler's mean, P95, and P99 request latencies and upper bounds for its request throughput. Dividing each scheduler's latency by the corresponding lower bound gives an upper bound on the ratio of its latency to OPT's latency. Similarly, dividing its throughput by the corresponding upper bound gives a lower bound on the ratio of its throughput to OPT's throughput. We report the resulting ratios in Table~\ref{tab:opt} below, averaged across the same experimental runs used to produce Tables~\ref{tab:mean}--\ref{tab:rate}.
\par\medskip
\begin{table}[H]
\centering
\caption{\textbf{All six schedulers relative to OPT.} Lower latency ratios and higher throughput ratios are better. The best value in each column appears in \textbf{bold}.}
\label{tab:opt}
\small
\setlength{\tabcolsep}{2.2pt}
\begin{tabular*}{\linewidth}{@{\extracolsep{\fill}}lrrrrrrrr@{}}
\toprule
 & \multicolumn{2}{c}{\textbf{Mean latency}} & \multicolumn{2}{c}{\textbf{P95 latency}} & \multicolumn{2}{c}{\textbf{P99 latency}} & \multicolumn{2}{c}{\textbf{Throughput}}\\
\cmidrule(lr){2-3}\cmidrule(lr){4-5}\cmidrule(lr){6-7}\cmidrule(l){8-9}
\textbf{Scheduler} & Burst & Continuous & Burst & Continuous & Burst & Continuous & Burst & Continuous\\
\midrule
Time-Asymmetry & \best{$1.0158\times$} & \best{$1.0239\times$} & \best{$1.1133\times$} & \best{$1.0258\times$} & \best{$1.1303\times$} & \best{$1.0354\times$} & $0.8600\times$ & $0.9733\times$ \\
FCFS & $3.6649\times$ & $1.2970\times$ & $1.7978\times$ & $1.1675\times$ & $1.2874\times$ & $1.0858\times$ & \best{$0.8863\times$} & \best{$0.9817\times$} \\
SJF & $1.3168\times$ & $1.0475\times$ & $1.3473\times$ & $1.0569\times$ & $1.2727\times$ & $1.1193\times$ & $0.8136\times$ & $0.9758\times$ \\
Sorted-F & $1.3911\times$ & $1.0456\times$ & $1.2567\times$ & $1.0512\times$ & $1.1545\times$ & $1.0975\times$ & $0.8445\times$ & $0.9767\times$ \\
SVF & $1.0225\times$ & $1.0270\times$ & $1.1203\times$ & $1.0357\times$ & $1.1538\times$ & $1.0400\times$ & $0.8300\times$ & $0.9775\times$ \\
AOG & $1.1189\times$ & $1.1475\times$ & $1.2501\times$ & $1.0340\times$ & $1.2860\times$ & $1.4304\times$ & $0.7776\times$ & $0.8258\times$ \\
\bottomrule
\end{tabular*}
\end{table}
\par\medskip
\noindent Time-Asymmetry had the lowest mean absolute deviation from $1\times$ at 6.390\%, with a maximum deviation of 14.000\% across the eight columns of Table~\ref{tab:opt}, demonstrating that it tends to stay close to the optimal scheduler across all performance metrics evaluated.
\par\endgroup

\paragraph{Computational overhead.}
In addition to being theoretically polynomial-time, Time-Asymmetry was computationally
practical across our simulations. Across all traces and memory capacities, the
median time to schedule an entire burst on a single CPU thread of an AMD Ryzen
AI 7 350 was 1.28~ms for 1,000 requests and 127.96~ms for 100,000 requests.
For continuous arrivals at $\rho=0.98$, the median scheduling time was
1.20~$\mu$s per timestep with new arrivals.

\subsection{Adversarial Tests}
Theorem~\ref{thm:simple-burst} tells us that simple schedulers can be forced to perform roughly twice as
badly as the optimal scheduler under an adversarial burst workload.

We construct adversarial burst workloads directly from the proof of
Theorem~\ref{thm:simple-burst} (Appendix~\ref{app:simple-burst}).
Specifically, all requests have identical prompt lengths $s_i=1$ and
output lengths $o_i=L$. We fix $m=4$ and sweep across
$L\in\{32,64,128,256,512\}$, setting the GPU memory capacity $M=Pvm$
and burst size $n=Pvm^2$, where $P=L+1$ and $v=\frac{L(L+3)}{2}$.

Because all requests are identical, their ordering is immaterial,
allowing us to isolate the impact of Time-Asymmetry's request admission policy.

The results of this adversarial burst workload, swept across $L$, are
summarized in Fig.~\ref{fig:adversarial-burst} below.

\begin{figure}[H]
\centering
\includegraphics[width=\linewidth]{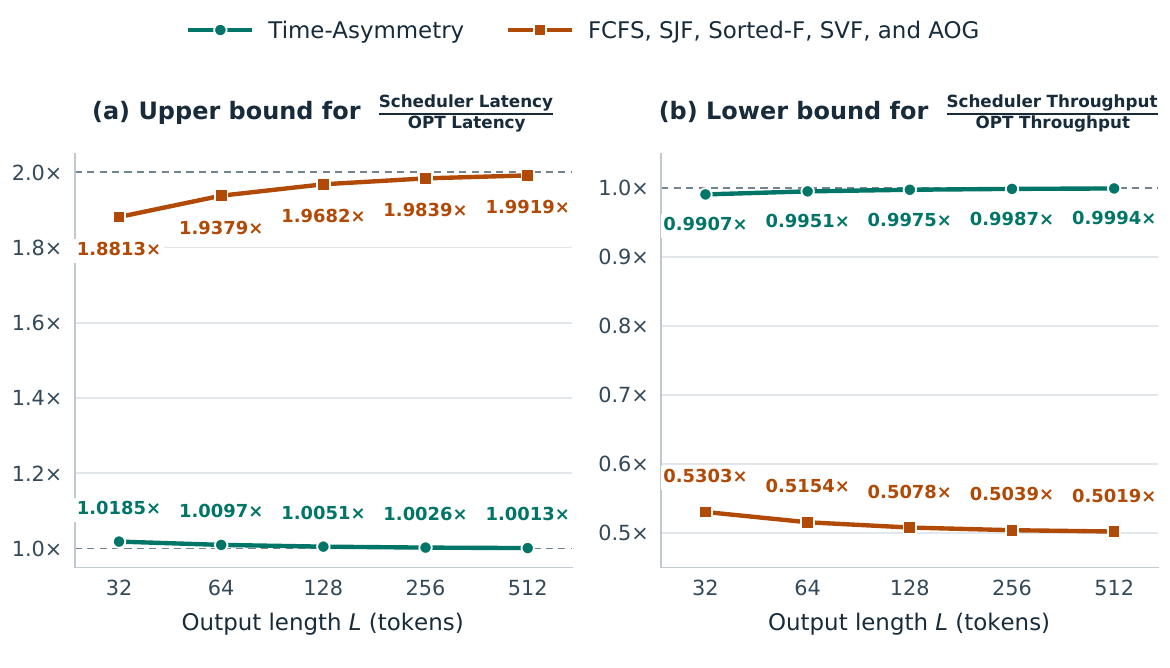}
\caption{\textbf{Adversarial burst arrivals.} The five baseline schedulers
achieve the same mean request latency and throughput for each output
length $L$ and therefore share a single curve in each panel.}
\label{fig:adversarial-burst}
\end{figure}

As can be seen, Time-Asymmetry maintains its near-optimal performance on
this adversarial workload even as every other scheduler approaches $2\times$
the latency and $\frac{1}{2}\times$ the throughput of the optimal scheduler.
Interestingly,
Theorem~\ref{thm:simple-burst}, from which we constructed this adversarial
workload, only formally applies to \emph{simple schedulers}, which AOG is
not. However, because AOG reserves each request's peak memory usage upon
admission, it produces the same schedule as the simple schedulers on this
particular workload and thus suffers the same performance degradation.

Furthermore, FCFS's modest empirical advantage in the throughput evaluations
of Section~\ref{sec:non-adversarial-tests} may lead one to believe that it
approaches the optimal scheduler's throughput in general. However, this experiment
demonstrates that FCFS is susceptible to adversarial request workloads, as
it does not share Time-Asymmetry's guarantee in
Theorem~\ref{thm:burst-optimality}~(iii).

\clearpage
\section{Formalizing Non-Clairvoyant Burst Schedulers}
\label{app:nonclairvoyant-burst}

Consider a burst workload of $n$ requests. We define \emph{non-clairvoyant burst schedulers} iteratively:

\paragraph{Request prompts $\mathbf x$.}
Let $x_i$ be the sequence of prompt tokens for request $i$.
Write $\mathbf x=(x_1,\ldots,x_n)$ in request order.

\paragraph{Generated output tokens $\mathbf y_t$.}
At the start of timestep $t$, let $y_{i,t}$ be the sequence of output tokens
that request $i$ has already generated. Write $\mathbf y_t=(y_{1,t},\ldots,y_{n,t})$.

\paragraph{Completion indicators $\mathbf c_t$.}
At the start of timestep $t$, let $c_{i,t}=\mathbf 1\{C_i\leq t\}$ indicate
whether request $i$ has completed, with $C_i=\infty$ if it never finishes.
Write $\mathbf c_t=(c_{1,t},\ldots,c_{n,t})$.

\paragraph{Remaining output tokens $\mathbf y_t^{\mathrm{rem}}$.}
At the start of timestep $t$, let $y_{i,t}^{\mathrm{rem}}$ be the sequence of
output tokens that request $i$ has yet to generate. This sequence is empty if
the request has completed. Write $\mathbf y_t^{\mathrm{rem}}=(y_{1,t}^{\mathrm{rem}},\ldots,y_{n,t}^{\mathrm{rem}})$.
Thus $\mathbf y_0^{\mathrm{rem}}$ contains the complete outputs, including those
of requests the scheduler might never finish.

\paragraph{Scheduling decision $D_t$.}
At the start of timestep $t$, the scheduler selects a set $D_t$ of unfinished requests.
Each selected request generates one output token during that timestep.

\paragraph{Knowledge state $\mathcal I_t$.}
Let $\mathcal I_t$ record any information available to the scheduler
at the start of timestep $t$, including all past decisions, random seeds used for
decision randomization, system characteristics such as $M$, trained request
output length prediction models, data gathered from observing other serving
instances, and whether Mercury is in retrograde.

\paragraph{Burst scheduler.}
A \emph{burst scheduler} is a function $f$ that determines the scheduling
decision at the start of each timestep $t$ according to
\[
 D_t=f(t,\mathbf x,\mathbf y_t,\mathbf c_t,\mathcal I_t).
\]

\paragraph{Non-clairvoyant burst scheduler.}
Fix an LLM and decoding configuration.
A burst scheduler is \emph{non-clairvoyant} if, at the start of every timestep $t$,
the joint distribution of $(\mathbf x,\mathbf y_t,\mathbf c_t,\mathbf y_t^{\mathrm{rem}},\mathcal I_t)$ satisfies
\[
 \mathbf y_t^{\mathrm{rem}}\mathrel{\perp\!\!\!\perp}\mathcal I_t\mid(\mathbf x,\mathbf y_t,\mathbf c_t).
\]
In other words, given the requests' prompts, their already-generated tokens, and the completion
status of each request, the scheduler's other accumulated knowledge should not affect
the LLM's future output distribution. Recall that in standard autoregressive LLM
inference, given a fixed LLM and decoding configuration, the distribution of
$\mathbf y_t^{\mathrm{rem}}$ depends only on $(\mathbf x,\mathbf y_t,\mathbf c_t)$~\citep{shi2026limits,zheng2026uncertainty}.
Violating the above condition therefore requires access to privileged information
about the future.

Non-clairvoyance is thus analogous to a property of pure states in quantum mechanics---given the wave function of a system in a pure state, no additional information obtained from
external systems can change the probability distribution of the outcome of a given measurement~\citep{watrous2011purifications}.

\clearpage
\section{An Intermediate Lemma for Non-Clairvoyant Burst Schedulers}
\label{app:nonclairvoyant-simulation}

Throughout the following proofs, both $A$ and OPT may preempt requests
freely. By the memory constraint in Section~\ref{sec:serving-model}, each
decision must satisfy
\[
 \sum_{i\in D_t}\bigl(s_i+|y_{i,t}|+1\bigr)\le M,
\]
even on runs where some requests never finish. Here $|y_{i,t}|+1$ is the
position of the next token of request $i$.

Appendix~\ref{app:nonclairvoyant-burst} restricts what the scheduler knows
at the start of each timestep. Fixing its entire sequence of knowledge states
in advance could reveal future tokens, since later states can record earlier
decisions made in response to those tokens. We show that we can instead fix
a sequence of independent random draws when analyzing the scheduler.

\begin{lemma}[Simulating the scheduling decisions]\label{lem:nonclairvoyant-simulation}
Fix a non-clairvoyant burst scheduler as defined in Appendix~\ref{app:nonclairvoyant-burst}.
Write $D_{<t}=(D_0,\ldots,D_{t-1})$.
There exists a function $g$ such that generating decisions according to
\[
 D_t=g(t,\mathbf x,\mathbf y_t,\mathbf c_t,D_{<t},\xi_t),
\]
where $\boldsymbol\xi$ is a sequence of IID uniform draws $\xi_t$ on $[0,1]$
independent of $(\mathbf x,\mathbf y_0^{\mathrm{rem}})$, preserves the joint
distribution of the prompts, complete outputs and entire sequence of scheduling decisions.
\end{lemma}

\begin{proof}
Fix a timestep $t$. We first determine the conditional distribution of the
original scheduler's next decision given the complete burst and all past decisions.
At $t=0$ the decision history is empty.

\medskip\noindent\textbf{Separating generated and remaining tokens.}
For request $i$, count the sets in $D_{<t}$ that contain $i$. Since each
selection generates one token, this count tells us where to split its complete
output into $y_{i,t}$ and $y_{i,t}^{\mathrm{rem}}$. The latter is empty exactly
when $c_{i,t}=1$. Conversely, concatenating these two sequences recovers the
complete output. Thus, for every set $d$ of requests, on histories of positive
probability,
\[
 \Pr(D_t=d\mid\mathbf x,\mathbf y_0^{\mathrm{rem}},D_{<t})
 =
 \Pr(D_t=d\mid\mathbf x,\mathbf y_t,\mathbf c_t,D_{<t},\mathbf y_t^{\mathrm{rem}}).
\]

\medskip\noindent\textbf{Removing the remaining tokens.}
Given $(\mathbf x,\mathbf y_t,\mathbf c_t)$, the pair $(D_{<t},D_t)$ is a
function of $\mathcal I_t$. Indeed, $\mathcal I_t$ records all past decisions,
and $f$ determines the current one. By Appendix~\ref{app:nonclairvoyant-burst},
\[
 (D_{<t},D_t)\mathrel{\perp\!\!\!\perp}\mathbf y_t^{\mathrm{rem}}
 \mid(\mathbf x,\mathbf y_t,\mathbf c_t).
\]
Consequently, learning the remaining tokens changes neither the probability
of a given decision history nor that of the same history followed by $d$.
Dividing the latter probability by the former gives
\[
 \Pr(D_t=d\mid\mathbf x,\mathbf y_0^{\mathrm{rem}},D_{<t})
 =
 \Pr(D_t=d\mid\mathbf x,\mathbf y_t,\mathbf c_t,D_{<t}).
\]

\medskip\noindent\textbf{Generating the decisions.}
Draw $(\mathbf x,\mathbf y_0^{\mathrm{rem}})$ from its original joint law
and draw $\boldsymbol\xi$ independently. For each observed
$(t,\mathbf x,\mathbf y_t,\mathbf c_t,D_{<t})$, partition $[0,1]$ into
intervals indexed by the possible decisions $d$, using the probabilities
on the right as their lengths. Let $g$ select the decision whose interval
contains $\xi_t$. On histories of probability zero we can set $g$ to return
the empty set.

Given the complete burst, all past simulated decisions depend only on draws
before $t$. Hence $\xi_t$ remains uniform given the burst and those decisions.
The last equality shows that the simulation has the correct conditional
distribution for the next decision. Induction gives the original joint law
of the burst and every finite decision history. These laws determine the
law of the entire sequence, including the event that a request never finishes.
\end{proof}

\clearpage
\section{Proof of Theorem~\ref{thm:nonclairvoyant-iid}}\label{app:nonclairvoyant-iid}

\begin{proof}
We will show that starting a larger request before a smaller one incurs
a cost even if the scheduler can preempt the larger request immediately
after its first token. Under the variance assumption, every non-clairvoyant
scheduler incurs this cost on a positive fraction of all pairs with
probability approaching one.

Fix $n$ and $M$ before drawing the IID requests. Choose fixed bounds
$|X|\le S$ and $O\le L$, and write $D=L(S+L)$, so $2\le v_i\le D$.
For every realization,
\[
 \frac2M\le\alpha\le\frac{S+L}{M},\qquad
 \min\{n,\lfloor M/(S+1)\rfloor\}\le B\le M/2.
\]
Thus $\alpha\to0$ forces $M\to\infty$, and $n/B\to\infty$ then forces
$M/n\to0$. We may take $M>S+L$ and $n\ge2$ throughout.

\medskip\noindent\textbf{Counting the cost of starting the larger request first.}
Fix a realized burst. Order requests by the timestep of their first token,
breaking ties by index and appending requests that never start in index order.
Write $i\prec j$ if $i$ precedes $j$. Define
\[
 W=\sum_i v_i+\sum_{i<j}\min\{v_i,v_j\},
 \qquad Z=\#\{(i,j):i\prec j,\ v_i>v_j\}.
\]
We claim that
\begin{equation}\label{eq:iid-cost}
 Mn\bar T^A\ge W+Z.
\end{equation}
This is immediate if any request never finishes. Otherwise, let $U_i(t)$
be the volume generated by request $i$ in the first $t$ timesteps. By the
time request $j$ finishes, the total volume generated across all requests
is at most $MC_j$. Summing over $j$ and using $U_i(C_i)=v_i$ gives
\[
 Mn\bar T^A=M\sum_j C_j
 \ge \sum_j\sum_i U_i(C_j)
 =\sum_i v_i+\sum_{i\prec j}\bigl(U_i(C_j)+U_j(C_i)\bigr).
\]
For each pair $i\prec j$, the two terms in parentheses count the volume
generated by the pair through the timestep when the first of them finishes.
This includes all of the first finisher's volume, hence at least
$\min\{v_i,v_j\}$. If $v_i>v_j$, there are two cases.
If $i$ finishes first, its volume alone is at least $v_j+1$ by integrality.
If $j$ finishes first or they tie, the pair pays for all of $j$ and at least
the first token of $i$. Thus each pair counted in $Z$ contributes at least
one additional unit, proving the claim.

\medskip\noindent\textbf{The cost achievable by OPT.}
Order the requests by increasing volume, breaking ties by index, and let
$V_i^-$ be the sum of volumes preceding $i$ in this order. At each timestep,
scan the unfinished requests in order, selecting their next tokens until
the first that does not fit. Decode the selected tokens. This is feasible
under the free preemption allowed to OPT, and the first unfinished request
always advances.

While $i$ is unfinished, a timestep that does not advance $i$ must use
more than $M-P$ slots on preceding requests. Indeed, the scan stopped at
or before $i$ with too little space for a token requiring at most $P$ slots.
There are therefore at most $V_i^-/(M-P)$ such timesteps, and $i$ advances
exactly $o_i$ times. Summing the resulting latency bounds counts the smaller
volume of each pair once in $\sum_i V_i^-$. Hence
\begin{equation}\label{eq:iid-opt}
 Mn\bar T^{\mathrm{OPT}}
 \le \frac{\sum_i V_i^-}{1-\alpha}+MnL
 \le W\left(\frac{1}{1-\alpha}+\frac{ML}{n-1}\right),
\end{equation}
where $W\ge 2\binom n2=n(n-1)$. The factor multiplying $W$ tends to one
uniformly over the realized requests. Since $W\le Dn^2$, it now suffices
to show that $Z$ counts a positive fraction of all pairs with probability
approaching one.

\medskip\noindent\textbf{Prompts with two possible output lengths.}
By $\Pr(\operatorname{Var}(O\mid X)>0)>0$, a positive fraction of the prompt
distribution admits at least two output lengths. There are only finitely
many choices of prompt length $s$ and output lengths $a<b$. For some fixed
choice and some $\eta>0$, the set
\[
 E=\{x:|x|=s,\ \Pr(O=a\mid X=x)\ge\eta,\ \Pr(O=b\mid X=x)\ge\eta\}
\]
has probability $q=\Pr(X\in E)>0$. Indeed, taking the union over those
triples and $\eta=1,1/2,1/3,\ldots$ covers every prompt of positive
conditional variance. For requests with prompts in $E$, length $b$ always
gives strictly larger volume than length $a$.

\medskip\noindent\textbf{What the scheduler knows at a first start.}
Use Lemma~\ref{lem:nonclairvoyant-simulation} and fix the prompts $\mathbf x$
and the independent draws $\boldsymbol\xi$. The complete outputs are still
independent, each with its own conditional law given its prompt. For the
analysis, reveal complete outputs one at a time in the order $\prec$
of first starts, with unstarted requests last. The
simulated scheduler itself observes only the tokens generated so far and
the completion indicators, in addition to the prompts and its decision history.

We can identify the next request in this order before revealing its output.
Until a new request starts, every generated token comes from an earlier
reveal. For unstarted requests the generated sequences are empty and the
completion indicators are zero. We can therefore reconstruct the inputs to
$g$ at each step up to the next start. Simultaneous starts are selected
together before their first tokens are observed, so their order is fixed
by index. Whether no further start ever occurs is likewise determined by
the earlier reveals and the fixed draws, in which case the remaining order
is by index. Thus each choice of index depends only on earlier reveals.
By independence, after each reveal the remaining outputs retain their
independent conditional laws given the prompts.

\medskip\noindent\textbf{Many larger requests start first.}
Set $r=\lfloor qn/4\rfloor$. By Hoeffding's inequality over the IID prompts,
at least $2r$ requests have prompts in $E$ except with probability at most
$e^{-q^2n/2}$. Fix such prompts and $\boldsymbol\xi$. Among just these
requests in order $\prec$, take the first $r$ and the next $r$.
We count length-$b$ outputs in the first group and length-$a$ outputs
in the second.

At each of these $2r$ reveals, the conditional probability of the length
being counted is at least $\eta$, regardless of the earlier reveals.
To see why this suffices even for adaptive ordering, use a fresh independent
uniform draw on $[0,1]$ for each such reveal. Place the outputs of the
desired length first when partitioning the interval according to the
selected request's conditional output probabilities. Each draw below $\eta$
then guarantees a counted output. The number of such draws in each group
is binomial with parameters $r,\eta$. By Hoeffding's inequality and a union
bound, both counts are at least $\eta r/2$ except with conditional
probability at most $2e^{-\eta^2 r/2}$.

Every counted request in the first group forms a pair in $Z$ with every
counted request in the second. For sufficiently large $n$, $r\ge qn/8$.
Since $W\le Dn^2$, on the resulting event
\[
 \frac{Z}{W}\ge \frac{(\eta r/2)^2}{Dn^2}
 \ge \frac{\eta^2q^2}{256D}.
\]
Set $C=\eta^2q^2/(512D)>0$. Combining $Z/W\ge 2C$ with~\eqref{eq:iid-cost} and~\eqref{eq:iid-opt} gives
\[
 \frac{\bar T^A}{\bar T^{\mathrm{OPT}}}
 \ge \frac{1+2C}{1/(1-\alpha)+ML/(n-1)}
 \ge 1+C
\]
for all sufficiently large workloads in the stated regime. Averaging over
$\mathbf x$ and $\boldsymbol\xi$ and applying
Lemma~\ref{lem:nonclairvoyant-simulation}, the probability of failure for
the original scheduler is at most $e^{-q^2n/2}+2e^{-\eta^2 r/2}$. This
tends to zero independently of the choice of $A$.
\end{proof}

\clearpage
\section{Proof of Theorem~\ref{thm:nonclairvoyant}}\label{app:nonclairvoyant}

The two parts use different LLMs. In both, all prompts are identical, and
the only random choice at certain output positions is whether to end the
request. We first explain how to count these choices when a scheduler
adaptively decides which requests advance.

\medskip\noindent\textbf{Sampling in the order of generation.}
Fix a non-clairvoyant scheduler $A$ and use
Lemma~\ref{lem:nonclairvoyant-simulation}. Fix the independent draws
$\boldsymbol\xi$ in the simulation. This leaves the joint law of the
complete outputs unchanged. For both constructions we can assign an
independent Bernoulli draw in advance to each request at each position
where it might make a random choice. Success generates the end-of-sequence
token $\mathrm{EOS}$. A draw is inspected only if the request reaches
that position.

At the start of timestep $t$, the simulation evaluates
$g(t,\mathbf x,\mathbf y_t,\mathbf c_t,D_{<t},\xi_t)$ before inspecting
any draws for that timestep. Given the history so far, all uninspected
draws still have their original independent laws. Indeed, this holds
initially, and the history determines which draws to inspect next.
Revealing those draws leaves the others independent. This induction
also applies when a request is preempted and later resumed.

We can therefore sample in the order of generation. In part (i) we use
one list of independent Bernoulli draws for all random positions. In
part (ii) we use a separate independent list for each such position.
All lists are independent of $\boldsymbol\xi$. At each random position we
take the next unused draw from the appropriate list, breaking simultaneous
ties by request index.

In each part, for fixed $\boldsymbol\xi$, assigning draws in advance and
sampling in generation order give the same law for every finite history
of decisions and observed tokens. Thus the probability
that an observed prefix ever violates a bound on its number of successes
is the same under either procedure. Since the number of draws used can
depend on their outcomes, we bound this probability by checking \emph{every}
prefix of each list. In the original simulation we then apply a union bound
with a separate estimate for the complete output lengths, including those
of unfinished requests.

\subsection{Proof of Part (i)}\label{app:nonclairvoyant-mean}

\begin{proof}
Fix $\varepsilon>0$. We construct requests for which every token before
a fixed cap has the same chance of ending the request. The scheduler knows
that a request reaching the cap will finish there, so we count those
completions separately. OPT, in contrast, can serve the shortest requests first.

\medskip\noindent\textbf{LLM and decoding configuration.}
Choose an integer $K\ge2$ to be fixed below in terms of $\varepsilon$.
Let the prompt length be $s=K^3$ and the output cap be $L=K^2$.
With probability $1/K$ of ending at each position before the cap, taking
$L$ much larger than $K$ makes reaching the cap rare. Taking $s$ much larger
than $L$ makes the memory cost per token nearly constant.

Use an autoregressive Transformer with context window at least $s+L$
and a separate affine output layer. For any final hidden state $h$,
set the weight matrix in the logits $Wh+b$ to zero. Give an ordinary
token $\mathtt a$ bias $\log(K-1)$ and every other token, including
$\mathrm{EOS}$, bias zero.

At positions $k<L$, mask all tokens except $\mathtt a$ and $\mathrm{EOS}$.
For every prefix, the softmax probability of ending the request is
\[
 p=\Pr(\mathrm{EOS}\mid\text{prefix})=\frac{1}{1+e^{\log(K-1)}}=\frac1K.
\]
Sample independently across requests and positions. Force $\mathrm{EOS}$
at $L$ if the request reaches that position. Stop at the first $\mathrm{EOS}$
and count it in the length. Each complete output is therefore $o_i-1$
copies of $\mathtt a$ followed by $\mathrm{EOS}$, with independent lengths
satisfying
\[
 \Pr(o_i>k)=(1-p)^k\qquad(0\le k<L).
\]

\medskip\noindent\textbf{Burst workloads.}
For $\mathcal W_m$ take $n=n_m=m^2$ copies of the prompt consisting of $s$
tokens $\mathtt a$, all arriving at timestep zero, and set $M=M_m=m(s+L)$.
Every realization has $o_i\le L$ and $\alpha_m\le 1/m$. Since a first
token uses $s+1$ slots, $B_m\le M/(s+1)$ and
$n/B_m\ge m(s+1)/(s+L)\to\infty$.

\begin{samepage}
\medskip\noindent\textbf{How many requests can $A$ finish?}
Use the sampling argument at the start of Appendix~\ref{app:nonclairvoyant}
with one list of $nL$ independent
Bernoulli$(p)$ draws, enough for all positions before the cap.
Let $S_r$ count successes in its first $r$ draws. For any $\delta>0$,
Hoeffding's inequality over the list and a union bound give
\begin{equation}\label{eq:mean-prefix}
 \Pr\!\left(\exists\,1\le r\le nL:\ S_r>pr+\delta n\right)
 \le \sum_{r=1}^{nL}e^{-2\delta^2 n^2/r}
 \le nL e^{-2\delta^2 n/L}.
\end{equation}
\end{samepage}

This bound is independent of the fixed $\boldsymbol\xi$ and hence holds
after averaging over those draws. Also let $N_k$ count the requests with
$o_i>k$. By Hoeffding's inequality over the independent complete outputs,
\begin{equation}\label{eq:mean-lengths}
 \Pr\!\left(\exists\,0\le k<L:\ N_k>n((1-p)^k+\delta)\right)
 \le L e^{-2\delta^2 n}.
\end{equation}
Set $q=(1-p)^{L-1}$, the probability of reaching the cap, and take
$0<2\delta<1-q$. Outside the two exceptional events, $S_r\le pr+\delta n$
for every observed prefix and $N_k\le n((1-p)^k+\delta)$ for every $k<L$.

In the first $t$ timesteps at most $tM/(s+1)$ tokens can be generated.
Each completion before the cap uses one successful draw, so there are
at most $ptM/(s+1)+\delta n$ such completions by then. The number that
finish at the cap is at most $N_{L-1}\le n(q+\delta)$. Thus at the start
of timestep $t$ the unfinished count is at least
$[n(1-q-2\delta)-ptM/(s+1)]_+$, where $[z]_+=\max\{z,0\}$.

Summing the unfinished counts gives total latency, infinite if any request
never finishes. The sum of the decreasing lower bound dominates its integral.
Using $n=m^2$ and $M=m(s+L)$ gives
\[
 \frac{\bar T_m^A}{m}
 \ge\frac1{nm}\int_0^\infty
 \left[n(1-q-2\delta)-\frac{ptM}{s+1}\right]_+\,dt
 =\frac{(s+1)(1-q-2\delta)^2}{2p(s+L)}.
\]

\medskip\noindent\textbf{What OPT can achieve on this burst.}
Partition memory into $m$ parts of $s+L$ slots, each sufficient to decode
any one request. In nondecreasing order of output length, assign each
request to the part with the least decoding time already assigned.
Each part serves its assigned requests in order without idling.

A request starts no later than the sum of all preceding lengths divided
by $m$, since the smallest assigned time is at most the average.
Summing these bounds charges each unordered pair its shorter length
divided by $m$. A pair is counted in $\binom{N_k}{2}$ for exactly
$\min\{o_i,o_j\}$ values of $k$. Adding each request's own decoding time
and using $n=m^2$, we get
\[
 \frac{\bar T_m^{\mathrm{OPT}}}{m}
 \le\frac Lm+\frac{1}{nm^2}\sum_{k=0}^{L-1}\binom{N_k}{2}
 \le\frac Lm+\frac12\sum_{k=0}^{L-1}\big((1-p)^k+\delta\big)^2.
\]

\medskip\noindent\textbf{Obtaining the factor of two.}
For fixed $K$, the ratio of our lower bound for $A$ to our upper bound
for OPT tends, as $m\to\infty$ and $\delta\downarrow0$, to
\[
 \frac{(s+1)(1-q)^2}{p(s+L)\sum_{k=0}^{L-1}(1-p)^{2k}}
 \ge (2-p)\frac{s+1}{s+L}(1-q)^2,
\]
using the infinite geometric sum $1/[p(2-p)]$. The right side tends to
$2$ as $K\to\infty$, since $p=1/K$, $L/s=1/K$ and
$q\le e^{-(K^2-1)/K}$. First fix $K$ so that
$(2-p)(s+1)(1-q)^2/(s+L)$ exceeds
$2-\varepsilon$. Then fix $\delta>0$ sufficiently small that the ratio
still exceeds $2-\varepsilon$ for all sufficiently large $m$.

The LLM and decoding configuration are now fixed. By~\eqref{eq:mean-prefix},
\eqref{eq:mean-lengths}, and Lemma~\ref{lem:nonclairvoyant-simulation}, for every original
scheduler $A$ the probability of a ratio below $2-\varepsilon$ is at most
$nL e^{-2\delta^2 n/L}+L e^{-2\delta^2 n}$. This tends to zero uniformly
over $A$.
\end{proof}

\clearpage
\subsection{Proof of Part (ii)}\label{app:nonclairvoyant-percentiles}

\begin{proof}
Fix $R>1$ and a target percentile level $p\in(0,1)$.
We give a single construction that works simultaneously for
every percentile level in any fixed interval $[p_0,p_1]$ with
$0<p_0<p_1<1$. For the given $p$, take $p_0=p/2$ and $p_1=(1+p)/2$.

Requests have a small chance of ending at each of a series of positions.
The positions double, so each attempt to finish a request requires a new
block of tokens costing at least half the volume generated so far. OPT
knows which requests will succeed. The key is to count the volume spent
on all attempts by $A$, including unsuccessful ones.

\medskip\noindent\textbf{LLM and decoding configuration.}
Set $\theta=1/(4R)$ and fix an integer $J$ large enough that
$(1-\theta)^J<1-p_1$. Use the positions and cap
\[
 d_0=0,\qquad d_j=2^{j-1}\quad(1\le j\le J),\qquad
 D=\lceil 2R+1\rceil d_J.
\]
Use an autoregressive Transformer with context window at least $D+1$
and a separate affine output layer. In the next-token logits $Wh+b$
set $W=0$, $b_{\mathrm{EOS}}=\log\theta$,
$b_{\mathtt a}=\log(1-\theta)$ for an ordinary token $\mathtt a$,
and all other biases to zero.

At each position $d_j$ with $1\le j\le J$, mask all tokens except
$\mathrm{EOS}$ and $\mathtt a$. For every prefix reaching that position,
the softmax assigns probability
\[
 \Pr(\mathrm{EOS}\mid\text{prefix})
 =\frac{e^{\log\theta}}{e^{\log\theta}+e^{\log(1-\theta)}}=\theta.
\]
Sample independently across requests and positions. Force $\mathtt a$
at all other positions before $D$ and $\mathrm{EOS}$ at $D$. Stopping at
the first $\mathrm{EOS}$ and counting it gives independent lengths with
\[
 \Pr(o_i=d_j)=(1-\theta)^{j-1}\theta\quad(1\le j\le J),
 \qquad \Pr(o_i=D)=(1-\theta)^J.
\]

\medskip\noindent\textbf{Burst workloads.}
For $\mathcal W_m$ take $n=n_m=m^2$ requests with the same one-token
prompt $\mathtt a$ arriving at timestep zero and set $M=M_m=m(D+1)$.
The cap $D$ is fixed as $m$ grows. Every realization satisfies
$\alpha_m\le1/m$ and $n/B_m\ge 2m/(D+1)$ because every first token uses
two slots.

\medskip\noindent\textbf{Successes and attempts.}
In the first $t$ timesteps, let $a_j(t)$ count requests that generate
token $d_j$ and let $c_j(t)$ count those that finish at that position.
Use the sampling argument at the start of Appendix~\ref{app:nonclairvoyant}
with one list of $n$ independent Bernoulli$(\theta)$ draws per position
$d_j$. Each request uses at most one draw from each list.
Thus $c_j(t)$ counts successes in the first $a_j(t)$ draws of list $j$.

Set $\delta=n^{-1/4}$ and $\beta=\Pr(o_i\le d_J)=1-(1-\theta)^J>p_1$.
We will use the following two inequalities simultaneously.
\begin{equation}\label{eq:percentile-counts}
 c_j(t)\le\theta a_j(t)+\delta n\quad(1\le j\le J,\ t\ge0),
 \qquad \#\{i:o_i\le d_J\}\ge\lceil p_1n\rceil.
\end{equation}
For each prefix of length $r\ge1$, the probability of more than
$\theta r+\delta n$ successes is at most $e^{-2\delta^2n^2/r}\le e^{-2\sqrt n}$
by Hoeffding's inequality. A union bound over the $Jn$ nonempty prefixes
bounds the probability that the first inequality fails by $Jn e^{-2\sqrt n}$,
both for fixed $\boldsymbol\xi$ and after averaging over $\boldsymbol\xi$.
For the second inequality, Hoeffding's inequality over the independent
complete outputs bounds the failure probability by $e^{-2n(\beta-p_1)^2}$.
Assume both inequalities hold.

\medskip\noindent\textbf{The volume needed for $k$ completions.}
Let $w(d)=d(d+3)/2$ be the volume of the first $d$ output tokens and set
$w_j=w(d_j)$ for $0\le j\le J$. Since $w(d)/d$ increases for $d>0$ and
$d_j\ge2d_{j-1}$, we have $w_j-w_{j-1}\ge w_j/2$, also true for $j=1$
since $w_0=0$. Every attempt at $d_j$ incurs this block of volume.
By the first inequality in~\eqref{eq:percentile-counts} and $\theta=1/(4R)$,
the total volume of these attempts is at least
\[
 (w_j-w_{j-1})a_j(t)\ge \tfrac12 w_j a_j(t)
 \ge 2R w_j(c_j(t)-\delta n).
\]
For each request finishing at the cap, the final block alone costs
$w(D)-w_J\ge2R w_J$ because $D\ge(2R+1)d_J$.
Let $c_D(t)$ count these completions in the first $t$ timesteps.

\begin{samepage}
Each of the $a_j(t)$ attempts uses the entire block of tokens from
$d_{j-1}+1$ through $d_j$, whether or not the request finishes there.
The $c_D(t)$ cap completions also use the block from $d_J+1$ through $D$.
These blocks are disjoint within each request. Omitting any partially
generated blocks and writing $S=\sum_{j=1}^J w_j$, we obtain
\[
 \begin{aligned}
 Mt&\ge \sum_{j=1}^J (w_j-w_{j-1})a_j(t)+(w(D)-w_J)c_D(t)\\
   &\ge 2R\left(\sum_{j=1}^J w_j c_j(t)+w_Jc_D(t)-\delta n S\right).
 \end{aligned}
\]

\end{samepage}

\begin{samepage}
Let $V_k$ be the sum of the $k$ smallest realized volumes, where
$\lceil p_0 n\rceil\le k\le\lceil p_1 n\rceil$.
The expression $\sum_j w_j c_j(t)+w_Jc_D(t)$ counts the volumes of
completed requests with each length-$D$ request valued at $w_J$.
By the second inequality in~\eqref{eq:percentile-counts}, at least
$\lceil p_1n\rceil\ge k$ requests already have volume at most $w_J$.
Thus the adjustment leaves the sum of the $k$ smallest volumes unchanged.
Hence whenever at least $k$ requests have finished, the expression is
at least $V_k$, and
\[
 Mt\ge 2R(V_k-\delta n S).
\]
\end{samepage}

\medskip\noindent\textbf{Comparison with OPT.}
For $p\in[p_0,p_1]$, take $k=\lceil pn\rceil$. OPT can serve the $k$
smallest requests by volume first and then serve the others. At each
timestep scan the unfinished requests among these $k$ in index order,
selecting their next tokens until the first that does not fit.
Decode the selected tokens, allowing free preemption. A scan that stops
early uses more than $M-P$ slots, so at most $V_k/(M-P)$ such timesteps
occur for $m>1$. Every other timestep advances all unfinished requests
among the $k$, including the last to finish. That request has at most
$D$ tokens. Thus $T_{m,p}^{\mathrm{OPT}}\le V_k/(M-P)+D$.

If $A$ never finishes $k$ requests, its percentile latency is infinite.
Otherwise apply the volume bound at $t=T_{m,p}^A$. Since $V_k\ge2p_0n$,
for all sufficiently large $m$,
\[
 \frac{T_{m,p}^A}{T_{m,p}^{\mathrm{OPT}}}
 \ge\frac{2R(V_k-\delta nS)}{M\bigl(V_k/(M-P)+D\bigr)}
 \ge\frac{2R(1-\delta S/(2p_0))}
 {1/(1-\alpha_m)+MD/(2p_0n)} .
\]
The last expression tends to $2R$ because $S,D$ are fixed,
$\delta\to0$, $\alpha_m\le1/m$ and $M/n=(D+1)/m$. It therefore exceeds
$R$ simultaneously for all $p\in[p_0,p_1]$ for sufficiently large $m$.
The ratio can therefore fall below $R$ for some $p\in[p_0,p_1]$ only if
one of the inequalities in~\eqref{eq:percentile-counts} fails. By a union
bound and Lemma~\ref{lem:nonclairvoyant-simulation}, the probability of
this shortfall for the original scheduler is at most
$Jn e^{-2\sqrt n}+e^{-2n(\beta-p_1)^2}$, which tends to zero uniformly over $A$.
\end{proof}

\clearpage
\section{Proof of Theorem~\ref{thm:simple-burst}}\label{app:simple-burst}

\begin{proof}
Fix an integer $L\geq1$ and $p\in(0,1]$. We construct one burst
for each positive integer $m$.

\medskip\noindent\textbf{Constructing the adversarial burst.}
Every request has one prompt token and $L$ output tokens. Thus each
request has peak memory usage $P=L+1$ and volume $v=L(L+3)/2$. Set
\[
 M=Pvm,\qquad n=Pvm^2.
\]
Then $\alpha=1/(vm)$ and $n/B\geq 2m$, since every first token requires
two memory slots. Write $c_L=LP/v=2-4/(L+3)$.

\medskip\noindent\textbf{Two schedules for the same burst.}
When memory is empty, $r$ requests can start together and decode without
interruption exactly when $rP\leq M$, since they reach peak memory usage
together on their final timestep. Since every simple scheduler $A$ admits requests at the same
timestep until the next request fails to fit or the queue empties, it starts
$M/P=vm$ requests together, regardless of queue order. Any further request
starting before they finish would still be decoding when their final
tokens fill memory. Thus the next group starts exactly $L$ timesteps
later, and this repeats until the queue is empty. The $Pm$ groups of
$vm$ requests finish at times $L,2L,\ldots,PmL$.

Instead, consider a staggered schedule that starts $Pm$ requests per
timestep from timestep $0$ through $vm-1$, each decoding until completion.
At any timestep, at most $Pm$ requests generate their $j$th output token
for each $j=1,\ldots,L$, so memory use is at most
$Pm\sum_{j=1}^L(1+j)=Pmv=M$. The $vm$ groups of $Pm$ requests finish at
times $L,L+1,\ldots,L+vm-1$. This feasible schedule gives an upper bound
on each optimal latency.

\medskip\noindent\textbf{(i) Mean latency.}
Averaging the completion times gives $\bar T^A=L(Pm+1)/2$ and
$\bar T^{\mathrm{OPT}}\leq L+(vm-1)/2$. Hence
\[
 \frac{\bar T^A}{\bar T^{\mathrm{OPT}}}
 \geq \frac{L(Pm+1)}{vm+2L-1}
 \xrightarrow[m\to\infty]{} c_L.
\]

\medskip\noindent\textbf{(ii) Percentile latency.}
For any $q\in[p,1]$, set $k=\lceil qn\rceil$. The $k$th completion times
of the two schedules give
\[
 T_q^A=L\left\lceil\frac{k}{vm}\right\rceil,\qquad
 T_q^{\mathrm{OPT}}\leq L-1+\left\lceil\frac{k}{Pm}\right\rceil.
\]
Since $k\geq pn=pPvm^2$,
\[
 \frac{T_q^A}{T_q^{\mathrm{OPT}}}
 \geq \frac{Lk/(vm)}{L+k/(Pm)}
 =\frac{c_L}{1+LPm/k}
 \geq \frac{c_L}{1+L/(pvm)}
 \xrightarrow[m\to\infty]{} c_L.
\]
The last bound holds simultaneously for every $q\in[p,1]$, including $q=p$.

\medskip\noindent\textbf{(iii) Request throughput.}
Maximizing throughput is equivalent to minimizing the time to complete the
burst. Taking $q=1$ in part~(ii) and using $k=n$ gives
\[
 \frac{\Lambda^A}{\Lambda^{\mathrm{OPT}}}
 =\frac{T_1^{\mathrm{OPT}}}{T_1^A}
 \leq\frac{1+L/(vm)}{c_L}
 \xrightarrow[m\to\infty]{} \frac{1}{c_L}.
\]

As $m\to\infty$ with $L$ fixed, $\alpha=1/(vm)\to0$ and $n/B\geq2m\to\infty$.
On these same bursts, both latency ratios have limit inferior at least
$c_L$ and the throughput ratio has limit superior at most $1/c_L$
for every simple scheduler.
\end{proof}

\clearpage
\section{Proof of Theorem~\ref{thm:svf-tightness}}\label{app:svf-tightness}

\begin{proof}
We adapt the proof of \citet[Lemma~G.2]{kong2026}, sharpening the
waiting-time bound under the assumption of bounded output lengths.
Fix an integer $L\geq1$ and $p\in(0,1]$, and suppose $o_i\leq L$ for all $i$.
Write $c_L=2-4/(L+3)$. Since $\alpha=P/M\to0$, we may assume $P<M$.

\medskip\noindent\textbf{Bounding the wait under SVF.}
Number the requests in nondecreasing order of volume, breaking ties by
request index. At each timestep, SVF applies the simple admission rule of
Section~\ref{sec:serving-model} in this fixed order until the queue empties
or its first request fails to fit. Let $b_i$ be the start time of request
$i$. At each timestep $t<b_i$, let $S_t$ be the set of requests decoding
after admissions at $t$. Every request in $S_t$ precedes $i$, and the
request at the front of the queue failed to fit.

The peaks of the requests in $S_t$ must sum to more than $M-P$.
Otherwise, even if all these requests and the first waiting request
simultaneously occupied their peak memory, they would use at most
$(M-P)+P=M$ slots. SVF would therefore have admitted that request.
Summing over the waiting timesteps of $i$, each earlier request $j$
contributes its peak $p_j$ at most $o_j$ times. Thus
\[
 (M-P)b_i\leq \sum_{t=0}^{b_i-1}\sum_{j\in S_t}p_j
 \leq \sum_{j<i}p_j o_j .
\]
Since $s_j\geq1$ and $o_j\leq L$,
\[
 \frac{p_j o_j}{v_j}
 =1+\frac{o_j-1}{2s_j+o_j+1}
 \leq 1+\frac{o_j-1}{o_j+3}
 =2-\frac{4}{o_j+3}
 \leq c_L .
\]
Writing $V_i=\sum_{j=1}^i v_j$ and $V_0=0$, we obtain
\begin{equation}\label{eq:svf-completion}
 C_i^{\mathrm{SVF}}=b_i+o_i\leq c_L V_{i-1}/(M-P)+L.
\end{equation}

\medskip\noindent\textbf{Lower bounds for OPT.}
By the $k$th completion, any schedule must have processed at least $V_k$
units of volume, since $V_k$ is the sum of the $k$ smallest volumes.
At most $M$ units of volume can be processed per timestep. At most $B$
requests can finish per timestep, since every final token uses at least
as much memory as its first token. Even with free preemption, the $k$th
completion therefore takes at least $\max\{V_k/M,k/B\}$ timesteps.

\medskip\noindent\textbf{(i) Mean latency.}
Averaging each lower bound gives
$\bar T^{\mathrm{OPT}}\geq\sum_{i=1}^n V_i/(nM)$ and
$\bar T^{\mathrm{OPT}}\geq(n+1)/(2B)$. Combining these bounds with the
average of~\eqref{eq:svf-completion} gives
\[
 \frac{\bar T^{\mathrm{SVF}}}{\bar T^{\mathrm{OPT}}}
 \leq \frac{c_L\sum_{i=1}^n V_{i-1}}{n(M-P)\bar T^{\mathrm{OPT}}}
       +\frac{L}{\bar T^{\mathrm{OPT}}}
 \leq \frac{c_L}{1-\alpha}+\frac{2LB}{n+1}.
\]

\medskip\noindent\textbf{(ii) Percentile latency.}
For any $q\in[p,1]$, set $k=\lceil qn\rceil$. By~\eqref{eq:svf-completion}, each of the first $k$
requests in SVF order finishes by time $c_L V_{k-1}/(M-P)+L$, regardless
of their completion order. Using $T_q^{\mathrm{OPT}}\geq\max\{V_k/M,k/B\}$
and $k\geq pn$, we obtain
\[
 \frac{T_q^{\mathrm{SVF}}}{T_q^{\mathrm{OPT}}}
 \leq \frac{c_L V_{k-1}}{(M-P)T_q^{\mathrm{OPT}}}
       +\frac{L}{T_q^{\mathrm{OPT}}}
 \leq \frac{c_L}{1-\alpha}+\frac{LB}{pn}.
\]
As $\alpha\to0$ and $n/B\to\infty$, both latency bounds tend to $c_L$,
with the percentile bound uniform over $q\in[p,1]$.

\medskip\noindent\textbf{(iii) Request throughput.}
Applying part~(ii) with $p=q=1$ and taking reciprocals gives
\[
 \frac{\Lambda^{\mathrm{SVF}}}{\Lambda^{\mathrm{OPT}}}
 =\frac{T_1^{\mathrm{OPT}}}{T_1^{\mathrm{SVF}}}
 \geq \left(\frac{c_L}{1-\alpha}+\frac{LB}{n}\right)^{-1}.
\]
The right-hand side tends to $1/c_L$, proving the third bound.

\medskip\noindent\textbf{Tightness for each fixed $L$.}
Use the construction in Appendix~\ref{app:simple-burst} with this $L$.
As $m\to\infty$,
the two latency lower bounds for every simple scheduler tend to $c_L$,
and the throughput upper bound tends to $1/c_L$. Thus no simple scheduler
can improve any of the three asymptotic guarantees for this $L$.
\end{proof}

\clearpage
\section{Strong NP-Hardness of Exact Optimal Scheduling}\label{app:burst-hardness}

\begin{theorem}[Strong NP-Hardness of Exact Optimal Scheduling]\label{thm:burst-hardness}
In the burst arrival setting, finding an exact optimal schedule is
strongly NP-hard for any of the following performance metrics:

\noindent\textbf{(i)} Mean request latency.

\noindent\textbf{(ii)} Percentile request latency for a given fixed rational
$p\in(0,1]$.

\noindent\textbf{(iii)} Request throughput.

Moreover, all three results hold even when the family of workloads is
restricted to burst workloads with bounded output lengths, $\alpha\to0$,
and $n/B\to\infty$.
\end{theorem}

\begin{proof}
We adapt the reduction from \textsc{3-Partition} in the proof of
\citet[Theorem~2, Appendix~EC.2]{wang2025variable}. Given $3m$ positive integers
$x_i$ with $\sum_i x_i=mT$ and $T/4<x_i<T/2$, the question is whether they
can be partitioned into $m$ triples of sum $T$. This problem remains NP-complete
when $T$ is polynomially bounded in $m$~\citep[Problem SP15]{garey1979computers}.

\medskip\noindent\textbf{Constructing the burst.}
To make individual requests small relative to memory, we increase the maximum
number of requests that can finish per timestep from three to $q=m+3$.
For each $x_i$, create a request with $s_i=T+x_i$ prompt tokens. Add
$m(q-3)$ requests with $T$ prompt tokens each. Set $n=mq$ and $M=q(T+1)+T$.
All requests arrive at timestep zero and generate one output token each,
so preemption has no effect. Each request uses $s_i+1$ memory slots for
one timestep, and the total memory demand is $n(T+1)+mT=mM$.

\medskip\noindent\textbf{Completing the burst by time $m$.}
At most $q$ requests can finish per timestep since $(q+1)(T+1)=M+1$.
A partition lets us finish all $n$ requests in $m$ timesteps by scheduling
each triple with $q-3$ of the added requests in one timestep. Conversely,
finishing by time $m$ requires exactly $q$ completions in each of the first
$m$ timesteps. Each batch must use exactly $M$ slots since total demand is
$mM$. After accounting for $q(T+1)$ slots per batch, the $x_i$ in each
batch must sum to $T$. The bounds $T/4<x_i<T/2$ force exactly three such
entries per batch, yielding a partition.

\medskip\noindent\textbf{(i) Mean request latency.}
The $j$th earliest completion time is at least $\lceil j/q\rceil$.
Since all requests arrive together,
\[
 \bar T\geq\frac{1}{n}\sum_{j=1}^n\left\lceil\frac{j}{q}\right\rceil
 =\frac{q}{n}\sum_{t=1}^m t=\frac{m+1}{2}.
\]
Equality holds exactly when $q$ requests finish in each of the first
$m$ timesteps. Thus the minimum mean latency is $(m+1)/2$ if and only
if a partition exists.

\medskip\noindent\textbf{(ii) Percentile request latency.}
Fix a rational $p\in(0,1]$. Enlarge the burst to $N=\lfloor n/p\rfloor$
requests by adding $N-n$ copies of a request with the largest prompt.
Since $n-1\leq n-p<pN\leq n$, the percentile rank is $\lceil pN\rceil=n$.
If a partition exists, finish the original burst by time $m$ and serve
the copies afterwards. Conversely, suppose at least $n$ requests finish
by time $m$. Keep any $n$ of them. Replace each copy among them by a
distinct omitted request from the original burst, using the copy's
timestep. There are exactly enough omitted requests, and none uses
more memory than the copy it replaces. Thus the original burst can
finish by time $m$, so a partition exists.

\medskip\noindent\textbf{(iii) Request throughput.}
For the original burst, $\Lambda=n/T_1$, where $T_1$ is the last completion
time. Hence $\Lambda\geq q$ exactly when $T_1\leq n/q=m$, which is possible
if and only if a partition exists.

\medskip\noindent\textbf{Strong NP-hardness and workload restrictions.}
For each metric, a polynomial-time algorithm that finds an exact optimal
schedule would decide \textsc{3-Partition} in polynomial time. We need
only compute the completion times $C_i=t_{i,1}+1$ from the returned
schedule and check the corresponding threshold. Since $p$ is fixed
and rational, $N$ is computable in polynomial time and $N=O(n)$.
Both constructions have polynomially many requests and polynomially
bounded numerical parameters, proving strong NP-hardness.
In either burst, write $n'$ for its size. All output lengths are one,
the largest prompt is unchanged, and $B\leq q$. Thus, as $m\to\infty$,
\[
 \alpha<\frac{3T/2+1}{q(T+1)+T}<\frac{3}{2q}\to0,
 \qquad \frac{n'}{B}\geq\frac{n}{q}=m\to\infty.\qedhere
\]
\end{proof}

\clearpage
\section{Proof of Theorem~\ref{thm:burst-optimality}}\label{app:burst-optimality}

\begin{proof}
All requests arrive at timestep zero, so latency equals completion time.
Since $\alpha=P/M\to0$, we may assume $P<M$. Number the requests in the
volume order specified in Step~2 of Appendix~\ref{app:time-asymmetry-algorithm} and let $V_i=\sum_{j=1}^i v_j$, with $V_0=0$.

\medskip\noindent\textbf{Lower bound for OPT.}
Let $C_{(i)}$ be the $i$th earliest completion time in any feasible schedule.
By that time, at least $V_i$ units of volume must have been processed,
since $V_i$ is the sum of the $i$ smallest volumes. Even with preemption,
at most $M$ units of volume can be processed per timestep. At most $B$
requests can complete per timestep, since each request $j$ uses at least
$s_j+1$ memory slots to generate its final token. Thus
\begin{equation}\label{eq:burst-rank}
 C_{(i)}\geq\max\{V_i/M,\lceil i/B\rceil\}.
\end{equation}
Averaging each bound over $i$ gives
\[
  \bar T^{\mathrm{OPT}}\geq \frac{1}{nM}\sum_{i=1}^n V_i,
  \qquad
  \bar T^{\mathrm{OPT}}\geq\frac{1}{n}\sum_{i=1}^n\frac{i}{B}
  =\frac{n+1}{2B}.
\]

\noindent\textbf{Time-Asymmetry within one sublist.}
If all requests can start together in Step~1, each finishes at time
$o_i\leq L$, so~\eqref{eq:burst-completion} holds immediately. Otherwise, consider a sublist from Step~2. Write $r_i$ for
the start of request $i$ in the reverse schedule, counting from zero in
the order in which Step~3 processes timesteps. Let $r_*$ be the last
start and $h$ the duration of this schedule.

Every reverse timestep before $r_*$ uses at least $M-P$ memory slots.
Indeed, Step~3 advances to the next timestep only when the next request
cannot fit, and that request needs at most $P$ slots. Once admitted, each
request's memory usage only decreases, so the reverse schedule is feasible.
Reversing its columns preserves the memory occupancy of each column and
restores the required increasing memory usage of each request.

Let $W$ be the sublist's total volume and $q$ its threshold from Step~2.
The first $r_*$ timesteps consume at least $(M-P)r_*$ units of volume.
Every output length in this sublist is at most $q$, so
\[
  h\leq r_*+q\leq \frac{W}{M-P}+q.
\]
Now fix request $i$ in this sublist and let $W_i$ be the total volume
of requests $j<i$ in the same sublist. Step~3 processes the sublist
in reverse order, so all requests in it with index $j\geq i$ start by
$r_i$ and finish by $r_i+L$. From $r_i+L$ until just before $r_*$,
only requests with $j<i$ can occupy memory. Hence
\[
  (M-P)\max\{0,r_*-r_i-L\}\leq W_i.
\]
In Step~4, the first reverse timestep of request $i$ becomes its last
forward timestep. Its completion time within the forward schedule is therefore
\[
  h-r_i\leq r_*+L-r_i\leq \frac{W_i}{M-P}+2L.
\]

\noindent\textbf{Combining the sublists.}
Each new sublist begins with an output length exceeding the previous
threshold. The thresholds are therefore strictly increasing powers of
two. Those preceding the current sublist sum to less than $q$, and
$q<2L$ because its first output length is at most $L$.
The earlier sublists have total volume $V_{i-1}-W_i$. Adding their
duration bounds to the completion bound within the current sublist gives
an upper bound of $V_{i-1}/(M-P)+4L$ on request $i$'s completion time
after Step~5.

Step~6 never delays a request, since its old start remains feasible. As
shown in the burst case of Appendix~\ref{app:time-asymmetry-runtime},
every request starts as planned. Thus
\begin{equation}\label{eq:burst-completion}
 C_i^{\mathrm{Time\text{-}Asymmetry}}\leq\frac{V_{i-1}}{M-P}+4L.
\end{equation}

\medskip\noindent\textbf{(i) Mean latency optimality.}
Averaging~\eqref{eq:burst-completion} and using the mean latency bounds derived from~\eqref{eq:burst-rank} gives,
as $\alpha\to0$ and $n/B\to\infty$ with $L$ fixed,
\[
  1\leq \frac{\bar T^{\mathrm{Time\text{-}Asymmetry}}}{\bar T^{\mathrm{OPT}}}
  \leq \frac{\sum_{i=1}^n V_{i-1}}{n(M-P)\bar T^{\mathrm{OPT}}}
         +\frac{4L}{\bar T^{\mathrm{OPT}}}
  \leq \frac{1}{1-\alpha}+\frac{8LB}{n+1}\longrightarrow 1.
\]

\medskip\noindent\textbf{(ii) Percentile latency optimality.}
Fix $p_0\in(0,1]$, $p\in[p_0,1]$, and let $k=\lceil pn\rceil$.
For every $i\leq k$, we have $V_{i-1}\leq V_{k-1}$. By~\eqref{eq:burst-completion}, the
first $k$ requests in volume order have finished by time
$V_{k-1}/(M-P)+4L$, regardless of their completion order. Hence
\[
 T_p^{\mathrm{Time\text{-}Asymmetry}}\leq \frac{V_{k-1}}{M-P}+4L.
\]

Applying~\eqref{eq:burst-rank} with $i=k$ gives $T_p^{\mathrm{OPT}}\geq\max\{V_k/M,k/B\}$.
By feasibility of the
Time-Asymmetry schedule and $k\geq p_0n$,
\[
 1\leq \frac{T_p^{\mathrm{Time\text{-}Asymmetry}}}{T_p^{\mathrm{OPT}}}
 \leq \frac{V_{k-1}}{V_k}\frac{M}{M-P}+\frac{4LB}{k}
 \leq \frac{1}{1-\alpha}+\frac{4LB}{p_0n}.
\]
The last bound is independent of $p$ and tends to $1$ as $\alpha\to0$
and $n/B\to\infty$. Taking the supremum over $p\in[p_0,1]$ therefore
proves part~(ii).

\medskip\noindent\textbf{(iii) Throughput optimality.}
The $100$th percentile latency is the time to complete the entire burst.
Taking $p=1$ and inverting the latency ratio gives
\[
 \frac{\Lambda^{\mathrm{Time\text{-}Asymmetry}}}{\Lambda^{\mathrm{OPT}}}
 =\frac{T_1^{\mathrm{OPT}}}{T_1^{\mathrm{Time\text{-}Asymmetry}}}
 \longrightarrow 1.
\]
\end{proof}

\clearpage
\section{Optimality at \texorpdfstring{$\rho \geq 1$}{ρ ≥ 1}}\label{app:continuous-capacity}

\begin{theorem}\label{thm:continuous-capacity}
In the continuous arrival setting, if $\rho\geq1$, then for every scheduler $A$,
\[
  \bar T^A=\bar T^{\mathrm{OPT}}=\infty.
\]
\end{theorem}

\begin{proof}
Fix $M$ and suppose $\rho\geq1$. Let $Q_t$ count the requests that arrived
before $t$ and remain unfinished just before arrivals at timestep $t$.
We first show that $\mathbb E[Q_t]\to\infty$, then count how much
the first $n$ arrivals contribute to this backlog over time.

A request with $p_i>M$ can never generate its final token. If
$\Pr(p_i>M)>0$, counting just these requests gives
$\mathbb E[Q_t]\geq\lambda t\Pr(p_i>M)\to\infty$.
The first request alone then has infinite expected latency, since a
request that never completes has infinite latency. We take the optimal
mean latency to be infinite when no feasible schedule exists.
We may therefore assume $p_i\leq M$ almost surely. Each request then
uses at most $M$ slots for at most $M$ decoding steps, so $v_i\leq M^2$.

Let $X_u$ be the total volume of requests arriving at timestep $u$ and
let $S_t=\sum_{u=0}^{t-1}X_u$. The $X_u$ are IID with mean
$\lambda\mathbb E[v_i]=\rho M$.

Even with preemption, at most $Mt$ units of volume can be processed in
the first $t$ timesteps. All remaining volume belongs to the $Q_t$
unfinished requests, each of which has at most $M^2$ units left. Thus
\[
  M^2 Q_t\geq \max\{S_t-Mt,0\}.
\]

\noindent\textbf{When $\rho>1$,} taking expectations gives
\[
  \mathbb E[Q_t]\geq\frac{\mathbb E[S_t]-Mt}{M^2}
  =\frac{(\rho-1)t}{M}.
\]

\noindent\textbf{When $\rho=1$,} the mean of $S_t$ is exactly $Mt$.
The variance $\sigma^2$ of $X_u$ is finite since $X_u\leq M^2N_u$ and
$N_u$ is Poisson. It is positive since both zero arrivals and a positive
number of arrivals have positive probability. By the central limit theorem,
for a standard normal random variable $Z$,
\[
  \Pr(S_t-Mt\geq\sigma\sqrt t)\longrightarrow\Pr(Z\geq1)>0.
\]
Consequently, for some constant $c>0$ and all sufficiently large $t$,
\[
  \mathbb E[Q_t]\geq\frac{\sigma\sqrt t}{M^2}
  \Pr(S_t-Mt\geq\sigma\sqrt t)\geq c\sqrt t.
\]

\noindent\textbf{From unfinished requests to latency.}
Let $R_t=\sum_{u=0}^{t-1}N_u$ count arrivals before timestep $t$.
At most $(R_t-n)_+:=\max\{R_t-n,0\}$ of the requests in $Q_t$ fall
outside the first $n$ arrivals. For $1\leq t\leq n/(2\lambda)$,
$R_t$ is Poisson with mean and variance $\lambda t\leq n/2$. Hence
\[
 \mathbb E[(R_t-n)_+]\leq
 \frac{\mathbb E[(R_t-\lambda t)^2]}{n-\lambda t}
 =\frac{\lambda t}{n-\lambda t}\leq 1,
\]
where the first inequality follows from $R_t-\lambda t\geq n-\lambda t$
whenever $R_t>n$.

Each request counted in $Q_t$ satisfies $0<t-a_i<T_i^A$, so it contributes
to at most $T_i^A$ such counts. Consequently,
\[
 \mathbb E\!\left[\frac1n\sum_{i=1}^n T_i^A\right]
 \geq\frac1n\sum_{t=1}^{\lfloor n/(2\lambda)\rfloor}
 \bigl(\mathbb E[Q_t]-1\bigr).
\]
The right-hand side diverges in both cases, since $\mathbb E[Q_t]\to\infty$
and the number of terms grows proportionally to $n$. This lower bound holds for
every scheduler, including those with knowledge of the entire arrival
stream. Hence $\bar T^A=\bar T^{\mathrm{OPT}}=\infty$.
\end{proof}

\clearpage
\section{Proof of Theorem~\ref{thm:continuous-optimality}}\label{app:continuous-optimality}

\begin{proof}
Fix a continuous arrival model for each integer memory capacity $M$.
The arrival rate $\lambda>0$ and the request length distribution may vary
with $M$. For parts~(i) and~(ii), fix $r\in(0,1)$ and suppose $\rho\leq r$.
All step numbers refer to Appendix~\ref{app:time-asymmetry-algorithm}.
The bounds apply to the infimum of mean latency, the minimum percentile
latency, and the supremum of sustainable rates over feasible schedules.
They do not require a single schedule to optimize all three metrics.

\medskip\noindent\textbf{(i) Mean latency optimality.}
Every request needs at least $o_i$ timesteps to complete, even under OPT.
Time-Asymmetry runs each request to completion once it starts. We will show
that its mean waiting time decays exponentially in $M$. The main issue is
that a brief period of high memory demand can delay later requests.

Round the fixed bound $P$ up to an integer if necessary, so each request occupies at most $P$ slots
per timestep and runs for at most $P$ timesteps. Throughout the proof
$C,c>0$ denote constants that may change from line to line but depend
only on $P$ and $r$. All bounds hold for sufficiently large $M$.

\medskip\noindent\textbf{The wait of a typical arrival.}
Fix a timestep $t$. Add one extra request at $t$ with an independent
length pair drawn from the same distribution, inserting it uniformly
among the requests arriving at $t$. Let $W$ be its wait until admission,
possibly infinite. In the original system, let $w_m$ be the expected
wait of a uniformly chosen arrival at $t$ conditional on $N_t=m\geq1$.
Given $m-1$ original arrivals, the resulting $m$ length pairs have their
usual IID distribution and the extra request is a uniform member.
Since $m\Pr(N_t=m)=\lambda\Pr(N_t=m-1)$, the original system satisfies
\begin{equation}\label{eq:typical-arrival}
  \mathbb E\!\left[\sum_{i:\,a_i=t}(T_i^{\mathrm{Time\text{-}Asymmetry}}-o_i)\right]
  =\sum_{m\geq1}m\Pr(N_t=m)w_m
  =\lambda\,\mathbb E[W].
\end{equation}
We now work in the system with the extra request and include it in the
arrival counts $N_u$. Our bound on $\mathbb E[W]$ will be uniform in $t$.

\medskip\noindent\textbf{When can a delay begin?}
Let $g=\lfloor\sqrt{MP}\rfloor$. At timestep $u$, imagine starting
every request that has arrived through $u$ at its arrival time, ignoring
the memory constraint. Call $u$ \emph{exceptional} if the resulting
occupancy exceeds $M-g$ at any timestep $u,\ldots,u+P-1$. Denote this
event by $E_u$. Only arrivals from the last $P$ timesteps, including
$u$, can affect $E_u$.

Fix $0\leq d<P$. Excluding the extra request, let $X$ be this hypothetical
occupancy at $u+d$. A request generating token $k$ at $u+d$ must have
arrived at $u+d-k+1$. Summing over the possible arrival times gives
\[
 \mathbb E[X]
 =\lambda\sum_{k=d+1}^{\min(P,u+d+1)}
    \mathbb E[(s_i+k)\mathbf 1_{\{o_i\geq k\}}]
 \leq\lambda\mathbb E[v_i]=\rho M\leq rM.
\]
At $d=0$ and $u\geq P-1$ the sum includes every possible output token,
giving the stated interpretation of $\rho$.

For a single arrival timestep, let $x\in[0,P]$ be one request's
contribution to $X$. Conditioning on the Poisson count, the exponential
moment of that timestep's total contribution is
$\sum_{m\geq0}e^{-\lambda}\lambda^m(\mathbb E[e^{\eta x/P}])^m/m!
=\exp(\lambda(\mathbb E[e^{\eta x/P}]-1))$.
By independence across timesteps and convexity,
\[
 e^{\eta x/P}-1\leq \frac{x}{P}(e^\eta-1),
 \qquad
 \log\mathbb E[e^{\eta X/P}]\leq (e^\eta-1)rM/P .
\]
Choose $\eta>0$ small enough that $r(e^\eta-1)<\eta(1+r)/2$,
which is possible since $r<1$. The extra request contributes at most
$P$ slots and $M-g-P\geq(1+r)M/2$ for large $M$. Markov's inequality
applied to $e^{\eta X/P}$ and a union bound over the $P$ offsets give
\begin{equation}\label{eq:exceptional-probability}
 \Pr(E_u)\leq P\exp\!\left[-\frac{M}{P}
 \left(\frac{\eta(1+r)}2-r(e^\eta-1)\right)\right]\leq Ce^{-cM}.
\end{equation}

\medskip\noindent\textbf{Which arrivals can be delayed?}
Let $d_u=P(1+N_u)$ for each timestep $u$. Whenever $E_u$ occurs,
mark the $d_u$ timesteps beginning at $u$. Let $J$ be the union of these intervals. If the
requests arriving at $u$ cannot all start together on an empty GPU,
then $E_u$ occurs. Their entire plan lies in $J$. Indeed, Step~3
processes at least one token at every reverse timestep until the
sublist finishes, so Steps~3--5 take at most $PN_u$ timesteps in the
plan, and Step~6 only moves requests earlier.

Recall how Step~8 tracks memory during the admission scan at $u$.
For $w\geq u$, $A(w)$ is the occupancy at $w$ from requests already
admitted. $F(w)$ is the occupancy at $w$ if requests had started at
their planned times $e_i$, counting all $e_i<u$ and those $e_i=u$
visited so far. Let $P_u$ be the largest peak among requests with
$e_i\leq u$ (zero if none), so $g_u=\lfloor\sqrt{MP_u}\rfloor\leq g$.

Throughout every scan, even in $J$, we have $A(w)-F(w)\leq g_u$ for
all $w\geq u$. Both profiles are initially empty. If $e_i<u$,
the first rule skips request $i$ whenever admitting it would violate
this inequality. If $e_i=u$, Step~8 adds the request's planned
occupancy to $F$ before testing capacity. Admission adds the same
occupancy to $A$, restoring the previous difference. Otherwise the
difference can only decrease. Between scans $g_u$ never decreases,
and all planned starts at the previous timestep are counted in $F$,
even if admissions stopped early.

Now suppose $u\notin J$. All new requests have $e_i=u$.
No earlier group that required Steps~2--6 contributes to $F(w)$ for
$w\geq u$, since its planned decoding has ended. All other groups
planned to start on arrival. Thus $F(w)$ is at most the hypothetical
occupancy used to define $E_u$. Since $E_u$ did not occur,
$F(w)\leq M-g$ throughout the scan for $u\leq w<u+P$.

Consider a candidate $i$ that reaches the capacity test at $u$.
For $w=u+k-1$ with $1\leq k\leq o_i$, write $F_{\rm before}(w)$
for the planned occupancy immediately before considering $i$.
If $e_i=u$, then
\[
 A(w)+s_i+k\leq F_{\rm before}(w)+g_u+s_i+k=F(w)+g_u.
\]
If $e_i<u$, passing the first admission rule directly gives
$A(w)+s_i+k\leq F(w)+g_u$.
Since $g_u\leq g$ and $F(w)\leq M-g$, the capacity test cannot stop
the scan. Only requests with $e_i<u$ can be skipped, so all new requests
start immediately.

\medskip\noindent\textbf{How long can a delay persist?}
Outside $J$, older requests may still be waiting. A request can wait
from arrival $a_i$ until its planned start $e_i$ and still start on time.
Call it \emph{late} if it starts after $e_i$. In addition to $J$,
mark every timestep at which a late request decodes.

At any unmarked timestep $u$, the waiting queue is empty after admissions.
Indeed, every waiting request is eligible ($e_i\leq u$), since the plans
of all earlier groups that required Steps~2--6 have ended.
No late request decodes at $u$, including any admitted during this scan.
Thus every request contributing to $A(w)$ for $w\geq u$ started on time
and is included in $F(w)$. Since $A(w)\leq F(w)$ and $p_i\leq P_u\leq g_u$,
even a candidate with $e_i<u$ passes the first test. The capacity test
cannot stop the scan outside $J$, so every waiting request starts.

Let $I$ consist of $k$ consecutive marked timesteps beginning at zero
or immediately after an unmarked timestep. If the interval of $d_u$ timesteps
marked by an exceptional $u$ intersects $I$, then $u\in I$. Otherwise
the interval would cover the preceding unmarked timestep.
Every late request decoding in $I$ also arrived in $I$, since at the
preceding unmarked timestep it could neither be waiting nor decoding.
All such requests arrived in $J$, since arrivals outside $J$ start
immediately. At a nonexceptional timestep at most $M$ requests arrive,
as even their first tokens fit together. Each late request marks at
most $P$ timesteps. It follows that
\begin{equation}\label{eq:marked-interval}
 k\leq\sum_{u\in I}Y_u,\qquad
 Y_u:=\mathbf 1_{E_u}\bigl[d_u+PMd_u+PN_u\bigr].
\end{equation}
For each exceptional $u$, $d_u$ counts the interval itself. The term
$PMd_u$ bounds late decoding from arrivals at nonexceptional timesteps
in that interval, and $PN_u$ bounds late decoding from arrivals at $u$.
Overcounting only increases the bound.

\medskip\noindent\textbf{Bounding the length of a marked interval.}
Set $\theta=M^{-2}$. Since $P$ is fixed,
$2\theta P Y_u\leq C(1+N_u)/M$. Also $\lambda\leq M$, since
$\lambda\mathbb E[v_i]\leq rM$ and $v_i\geq1$. Even with the extra
request, $\mathbb E[e^{zN_u}]\leq\exp(z+\lambda(e^z-1))$ for $z\geq0$.
Taking $z=C/M$ shows that $\mathbb E[e^{2\theta P Y_u}]$ is bounded
uniformly in $u,t,M$. Since $Y_u=0$ outside $E_u$, Cauchy--Schwarz and~\eqref{eq:exceptional-probability} give
\[
 \mathbb E[e^{\theta P Y_u}]
 \leq 1+\sqrt{\Pr(E_u)\mathbb E[e^{2\theta P Y_u}]}
 \leq 1+Ce^{-cM}\leq e^{\theta P/2}.
\]
For a fixed interval $I$ of length $k$, partition its timesteps into
$P$ classes $I_0,\ldots,I_{P-1}$ by their remainders modulo $P$.
Within each class the $Y_u$ are independent because they depend on
disjoint groups of arrivals. Applying H\"older's inequality across
classes gives
\[
 \mathbb E\!\left[e^{\theta\sum_{u\in I}Y_u}\right]
 \leq\prod_{j=0}^{P-1}
 \left(\prod_{u\in I_j}\mathbb E[e^{\theta P Y_u}]\right)^{1/P}
 \leq e^{\theta k/2}.
\]
By Markov's inequality, the probability that $\sum_{u\in I}Y_u\geq k$
is at most $e^{-\theta k/2}$. This event requires an exceptional timestep in $I$,
so a union bound using~\eqref{eq:exceptional-probability} gives a second bound of $Ck e^{-cM}$.

\medskip\noindent\textbf{From waiting time to latency.}
If $W\geq j$, then $t,\ldots,t+j-1$ are all marked. Extend this interval
to the left until it begins at zero or just after an unmarked timestep.
For each possible length $k\geq j$ there is only one such interval $I$
ending at $t+j-1$, and~\eqref{eq:marked-interval} requires $\sum_{u\in I}Y_u\geq k$.
For each fixed $I$, we bound $\Pr(\sum_{u\in I}Y_u\geq k)$ by the geometric
mean of the two probability bounds. A union bound over the possible lengths gives
\[
\begin{aligned}
 \mathbb E[W]
 &=\sum_{j\geq1}\Pr(W\geq j)
 \leq\sum_{j\geq1}\sum_{k\geq j}
      \sqrt{Ck e^{-cM}}\,e^{-\theta k/4}\\
 &\leq C e^{-cM/2}\sum_{k\geq1} k^2 e^{-\theta k/4}
 \leq C' M^6 e^{-cM/2}.
\end{aligned}
\]
The last inequality follows from
$\sum_{k\geq1}k^2x^k=x(1+x)/(1-x)^3$ with $x=e^{-1/(4M^2)}$.
The exponential dominates the polynomial, so $\mathbb E[W]\leq Ce^{-cM}$
uniformly in $t$. For fixed $M$, the same tail bound gives
$\sup_t\mathbb E[W^2]<\infty$. Indeed,
$\mathbb E[W^2]=\sum_{j\ge1}(2j-1)\Pr(W\ge j)$, and multiplying each
term of the double sum by $2j-1$ still leaves a convergent series.

\medskip\noindent\textbf{The first $n$ requests.}
Let $R_t=\sum_{u=0}^{t-1}N_u$ count arrivals before timestep $t$.
The first $n$ requests include arrivals at $t$ only if $R_t<n$.
Counting the entire batch in that case gives
\begin{equation}\label{eq:first-n-batch}
 \mathbb E\!\left[\sum_{\substack{i\le n\\a_i=t}}
 (T_i^{\mathrm{Time\text{-}Asymmetry}}-o_i)\right]
 \leq \lambda\,\mathbb E[W\mathbf 1_{\{R_t<n\}}].
\end{equation}
The left side refers to the original system and the right side to the
system with the extra request. Identity~\eqref{eq:typical-arrival} still holds with
$\mathbf 1_{\{R_t<n\}}$ inside both expectations, since inserting a request at
$t$ leaves $R_t$ unchanged.

For $t<2n/\lambda$, the right-hand side of~\eqref{eq:first-n-batch}
is at most $\lambda Ce^{-cM}$.
For $t\geq 2n/\lambda$, $R_t$ is Poisson with mean $\lambda t\geq 2n$.
Markov's inequality gives
\[
 \Pr(R_t<n)\leq 2^n\mathbb E[2^{-R_t}]
 =2^n e^{-\lambda t/2}\leq e^{-(1-\log 2)\lambda t/2}.
\]
By Cauchy--Schwarz, $\mathbb E[W\mathbf 1_{\{R_t<n\}}]$
is at most $\sqrt{\mathbb E[W^2]\Pr(R_t<n)}$. Since $\sup_t\mathbb E[W^2]<\infty$,
the sum of the right-hand sides of~\eqref{eq:first-n-batch} over $t\geq 2n/\lambda$
tends to zero as $n\to\infty$ for fixed $M$ and $\lambda$.

Write $A$ for Time-Asymmetry. Summing~\eqref{eq:first-n-batch} over $t$,
dividing by $n$, and taking the limsup gives, after absorbing the factor of two into $C$,
\begin{equation}\label{eq:average-wait}
 \limsup_{n\to\infty}\mathbb E\!\left[
 \frac{1}{n}\sum_{i=1}^n(T_i^A-o_i)\right]\leq Ce^{-cM}=:\delta_M,
\end{equation}
where the expectation is over the arrival counts and request lengths.

This finite bound implies that every request completes almost surely.
Otherwise some request would have infinite expected wait, making the
average expected wait infinite for every prefix containing it.
For comparison with OPT, consider the offline rule that follows
Time-Asymmetry on every stream where it completes all requests and
otherwise serves requests one at a time in arrival order. This rule is
feasible for $M\geq P$ and differs from Time-Asymmetry only on a null set.
It therefore has the same mean latency and the same expected fractions
of requests meeting any latency threshold.

Since every scheduler has $T_i\geq o_i$, we obtain
\[
 1\leq\frac{\bar T^{\mathrm{Time\text{-}Asymmetry}}}{\bar T^{\mathrm{OPT}}}
 \leq \frac{\mathbb E[o_i]+Ce^{-cM}}{\mathbb E[o_i]}
 \leq 1+Ce^{-cM},
\]
since $\mathbb E[o_i]\geq1$. This proves part~(i).

\medskip\noindent\textbf{(ii) Percentile latency optimality.}
Waiting times are nonnegative integers, so~\eqref{eq:average-wait} also
bounds the long-run expected fraction of requests that wait by $\delta_M$.

The comparison rule in part~(i) gives $T_p^{\mathrm{OPT}}\leq T_p^A$
for every $p\in(0,1)$. These percentiles are finite since the long-run
expected fraction of requests with latency exceeding $d$ is at most
$\bar T^A/d$ by Markov's inequality.

For a scheduler $S$ and a positive integer $d$, write
\begin{equation}\label{eq:latency-cdf}
 F_M^S(d):=\liminf_{n\to\infty}\mathbb E\!\left[
 \frac1n\sum_{i=1}^n\mathbf 1_{\{T_i^S\leq d\}}\right].
\end{equation}
Let $G_M(d)=\Pr(o_i\leq d)$ under the
request length distribution at capacity $M$. Every scheduler $S$ has
$T_i^S\geq o_i$, so $F_M^S(d)\leq G_M(d)$. For Time-Asymmetry,
\[
 \mathbf 1_{\{T_i^A\leq d\}}
 \geq \mathbf 1_{\{o_i\leq d\}}-(T_i^A-o_i).
\]
Average over the first $n$ requests and take expectations. Taking the
limit inferior and using~\eqref{eq:average-wait} to bound the limsup of
the expected average wait gives
\[
 G_M(d)-\delta_M\leq F_M^A(d)\leq G_M(d).
\]

\medskip\noindent\textbf{Which percentiles can differ?}
Fix $p\in(0,1)$ and let $d$ be the smallest positive integer with
$G_M(d)\geq p$. Since $o_i\leq P$, we have $d\leq P$.
No scheduler can attain a $100p$th percentile latency below $d$.
If $p\leq G_M(d)-\delta_M$, then $F_M^A(d)\geq p$, so
$T_p^A=T_p^{\mathrm{OPT}}=d$. Thus any percentile level at which
Time-Asymmetry is suboptimal must lie in
\[
 \mathcal E_M:=\bigcup_{j=1}^{P}\bigl(G_M(j)-\delta_M,\,G_M(j)\bigr].
\]

The total length of $\mathcal E_M$ is at most $P\delta_M$. For every sufficiently
large integer $K$, the levels $p$ where $T_p^A\ne T_p^{\mathrm{OPT}}$
for infinitely many capacities lie in $\bigcup_{M\geq K}\mathcal E_M$, whose total length is at most
\[
 \sum_{M=K}^{\infty}PCe^{-cM}=\frac{PCe^{-cK}}{1-e^{-c}}.
\]
This tends to zero as $K\to\infty$. Hence the levels where equality
fails infinitely often form a set of Lebesgue measure zero, proving the claim.

\medskip\noindent\textbf{(iii) Throughput optimality.}
For each memory capacity $M$, let $\mu_M=\mathbb E[v_i]$ be the
expected volume of a single request under the request length distribution
at that capacity. Since $1\leq v_i\leq P^2$, we have $0<\mu_M<\infty$.
By Theorem~\ref{thm:continuous-capacity},
\[
 \Lambda^{\mathrm{OPT}}\leq\frac{M}{\mu_M}.
\]

Now fix any $r\in(0,1)$ and take $\lambda=rM/\mu_M$, so that $\rho=r$.
The mean waiting time bound~\eqref{eq:average-wait} gives, for all sufficiently large $M$,
\[
 \bar T^{\mathrm{Time\text{-}Asymmetry}}
 \leq \mathbb E[o_i]+Ce^{-cM}\leq P+Ce^{-cM}<\infty,
\]
where the expectation is over a single request's output length and
$C,c>0$ depend only on $P$ and $r$. Thus Time-Asymmetry sustains this
arrival rate.

At every rate Time-Asymmetry sustains, its finite mean latency implies
that all requests complete almost surely, as in part~(i). The same
offline comparison rule thus sustains every such rate. Consequently,
\[
 r\frac{M}{\mu_M}
 \leq \Lambda^{\mathrm{Time\text{-}Asymmetry}}
 \leq \Lambda^{\mathrm{OPT}}
 \leq \frac{M}{\mu_M}.
\]
It follows that
\[
 r\leq
 \frac{\Lambda^{\mathrm{Time\text{-}Asymmetry}}}
      {\Lambda^{\mathrm{OPT}}}
 \leq 1
\]
for all sufficiently large $M$. Since $r$ can be chosen arbitrarily
close to $1$, the ratio tends to $1$.
\end{proof}

\clearpage
\section{Bounds on Optimal Scheduler Performance}
\label{app:opt-latency-bounds}

For finite workloads, index the $n\geq1$ evaluated requests by $i=1,\ldots,n$,
with $s_i+o_i\leq M$ for every $i$. The $100p$th percentile is the
$\lceil pn\rceil$th smallest latency. We use the burst throughput definition of
Section~\ref{sec:simple-schedulers} and the continuous throughput and long-run
percentile definitions of Section~\ref{sec:optimality}.

\subsection{Burst Serving}
\label{app:burst-opt-latency-proof}

\begin{theorem}
\label{thm:burst-opt-latency-bound}
In the burst arrival setting of Section~\ref{sec:serving-model}, let
$(\ell_t)_{t\geq0}$ be any nonnegative, nonincreasing sequence that is zero
for all sufficiently large $t$. Then
\[
\bar T^{\mathrm{OPT}}\geq\frac{1}{n}\left\lceil
\begin{aligned}
&\sum_{i=1}^{n}\min_{b\in\mathbb Z_{\geq0}}\Big\{b+o_i\\
&\qquad+\sum_{k=1}^{o_i}(s_i+k)\ell_{b+k-1}\Big\}
-M\sum_{t\geq0}\ell_t
\end{aligned}
\right\rceil.
\]
\end{theorem}

\begin{proof}
Fix such a sequence $(\ell_t)$ and any feasible schedule for the burst.
By the definition of completion time, $C_i=t_{i,o_i}+1$.
The ordering of request $i$'s output tokens implies $C_i\geq o_i$ and
\[
t_{i,k}\leq C_i-o_i+k-1,\qquad k=1,\ldots,o_i.
\]
Let $b_i'=C_i-o_i\geq0$ be the start time if request $i$ decoded
consecutively up to $C_i$. Since the weights are nonincreasing,
\[
\sum_{k=1}^{o_i}(s_i+k)\ell_{b_i'+k-1}
\leq\sum_{k=1}^{o_i}(s_i+k)\ell_{t_{i,k}}.
\]
Thus, evaluating the objective for request $i$ at $b=b_i'$ gives
\[
\min_{b\in\mathbb Z_{\geq0}}
\left\{b+o_i+\sum_{k=1}^{o_i}(s_i+k)\ell_{b+k-1}\right\}
\leq C_i+\sum_{k=1}^{o_i}(s_i+k)\ell_{t_{i,k}}.
\]
The minimum exists because the objective equals $b+o_i$ for all
sufficiently large $b$.

Let $U_t$ be the memory needed to generate all output tokens scheduled
at timestep $t$. By the memory requirement for each token and feasibility,
\[
U_t:=\sum_{i,k:\,t_{i,k}=t}(s_i+k)\leq M.
\]
Summing the preceding request inequalities and subtracting the weighted
memory capacity gives
\begin{align*}
&\sum_{i=1}^{n}\min_{b\in\mathbb Z_{\geq0}}
\left\{b+o_i+\sum_{k=1}^{o_i}(s_i+k)\ell_{b+k-1}\right\}
-M\sum_{t\geq0}\ell_t\\
&\qquad\leq\sum_{i=1}^{n}C_i+
\sum_{t\geq0}\ell_t(U_t-M)
\leq\sum_{i=1}^{n}C_i.
\end{align*}
All sums involving the weights are finite. Since $a_i=0$ for a burst,
$T_i=C_i$. The total latency is an integer, so rounding the left-hand
side upward preserves the inequality. Applying it to OPT and dividing
by $n$ proves the claim.
\end{proof}

\clearpage
\noindent In Appendix~\ref{sec:non-adversarial-tests}, $\widehat T^A$ and $\widehat T^{\mathrm{OPT}}$
denote average latencies on the same finite set of requests in each run.
For bursts, we take the largest lower bound from
Theorem~\ref{thm:burst-opt-latency-bound} over the weight sequences tested.
These include the all-zero sequence, which gives the positive lower bound
$\frac1n\sum_{i=1}^n o_i$. For continuous arrivals, we use the finite-sample
bound in Theorem~\ref{thm:continuous-opt-latency-bound}.

\begin{theorem}
\label{thm:burst-opt-percentile-bound}
In the burst arrival setting, let $p\in(0,1]$ and $k=\lceil pn\rceil$.
For each positive integer $d$, let $V_k(d)$ be the sum of the $k$ smallest
volumes among requests with $o_i\leq d$. Set $V_k(d)=\infty$ if fewer than
$k$ such requests exist. Then the minimum achievable $100p$th percentile
request latency satisfies
\[
 T_p^{\mathrm{OPT}}\geq
 \min\{d\in\mathbb Z_{>0}:V_k(d)\leq Md\}.
\]
\end{theorem}

\begin{proof}
Fix any feasible schedule for the burst and let $d$ be its $k$th smallest
request latency. Since $a_i=0$ for every request $i$, at least $k$ requests
have completed by time $d$. Let $S$ be any set of $k$ such requests.
For every $i\in S$,
\[
 0\leq t_{i,1}<\cdots<t_{i,o_i}=C_i-1\leq d-1.
\]
Thus $o_i\leq d$, and all output tokens of the requests in $S$ are
generated during timesteps $0,\ldots,d-1$. By the definition of $V_k(d)$
and feasibility,
\[
 V_k(d)\leq\sum_{i\in S}v_i
 =\sum_{t=0}^{d-1}\sum_{i\in S}\sum_{j:\,t_{i,j}=t}(s_i+j)
 \leq Md.
\]
Thus $d$ satisfies the condition in the minimum. Applying this observation
to a schedule that minimizes the $100p$th percentile request latency proves
the claim.
\end{proof}

\begin{theorem}
\label{thm:burst-opt-throughput-bound}
In the burst arrival setting, the maximum achievable request throughput
satisfies
\[
 \Lambda^{\mathrm{OPT}}\leq
 \frac{n}{\displaystyle\max\left\{\max_{1\leq i\leq n}o_i,\,
 \left\lceil\frac{1}{M}\sum_{i=1}^n v_i\right\rceil\right\}}.
\]
\end{theorem}

\begin{proof}
Taking $p=1$ in Theorem~\ref{thm:burst-opt-percentile-bound} gives $k=n$.
Then $V_n(d)\leq Md$ holds exactly when $d\geq\max_i o_i$ and
$Md\geq\sum_{i=1}^n v_i$. The smallest such integer $d$ is the denominator
above. Since the $100$th percentile request latency is the time taken to
complete the entire burst, $\Lambda^{\mathrm{OPT}}=n/T_1^{\mathrm{OPT}}$,
which proves the claim.
\end{proof}

\subsection{Continuous Serving}
\label{app:continuous-opt-latency-proof}

We take the arrival rate to be positive. With $F_M^A(d)$ as defined in~\eqref{eq:latency-cdf}, we take $T_p^A=\infty$ if no
positive integer $d$ satisfies $F_M^A(d)\geq p$. If no rule assigns a feasible schedule
to each realization of the workload, we take the infimum over such rules to
be $\infty$ and set $\Lambda^{\mathrm{OPT}}=0$.
We interpret $M/\infty$ as zero.

\begin{theorem}
\label{thm:continuous-opt-latency-bound}
In the continuous arrival setting of Section~\ref{sec:serving-model},
the long-run average request latency defined in Section~\ref{sec:optimality} satisfies
\[
\bar T^{\mathrm{OPT}}\geq\mathbb E[o_1].
\]
For any finite collection of $n$ evaluated requests, let $\bar T_n^{\mathrm{OPT}}$
denote the minimum average latency over all feasible schedules for those requests.
Then
\[
\bar T_n^{\mathrm{OPT}}\geq\frac{1}{n}\sum_{i=1}^{n}o_i.
\]
\end{theorem}

\begin{proof}
For every request $i$ that completes, the schedule satisfies
$a_i\leq t_{i,1}<\cdots<t_{i,o_i}$ at integer timesteps. Consequently,
\[
C_i=t_{i,o_i}+1\geq a_i+o_i,
\qquad T_i=C_i-a_i\geq o_i.
\]
The inequality also holds if request $i$ never completes, since its latency
is then infinite. For any scheduling rule $A$ and the first $n$ arriving
requests, taking expectations over the arrival counts, IID request lengths
and any randomness in the scheduler gives
\[
\mathbb E\!\left[\frac{1}{n}\sum_{i=1}^{n}T_i^A\right]
\geq\frac{1}{n}\sum_{i=1}^{n}\mathbb E[o_i]
=\mathbb E[o_1].
\]
Taking the limsup as $n\to\infty$ gives $\bar T^A\geq\mathbb E[o_1]$.
Taking the infimum over $A$ proves the first bound.
Summing the same requestwise inequality over any $n$ evaluated requests
and dividing by $n$ gives the second bound for every feasible schedule,
including one that minimizes average latency.
\end{proof}

\begin{theorem}
\label{thm:continuous-opt-percentile-bound}
In the continuous arrival setting, let $p\in(0,1)$. Then the long-run
$100p$th percentile request latency satisfies
\[
 T_p^{\mathrm{OPT}}\geq
 \min\{d\in\mathbb Z_{>0}:\Pr(o_1\leq d)\geq p\},
\]
where the probability is over the request length distribution.
For any finite collection of $n$ evaluated requests, let
$T_{n,p}^{\mathrm{OPT}}$ denote the minimum $100p$th percentile request
latency over all feasible schedules for those requests. Write
$o_{(1)}\leq\cdots\leq o_{(n)}$ for their output lengths in increasing
order. Then
\[
 T_{n,p}^{\mathrm{OPT}}\geq o_{(\lceil pn\rceil)}.
\]
\end{theorem}

\begin{proof}
As in the proof of Theorem~\ref{thm:continuous-opt-latency-bound},
$T_i^A\geq o_i$ for every request $i$ and scheduling rule $A$.
Thus, for every positive integer $d$, any request with latency at most
$d$ has output length at most $d$. Averaging the corresponding indicators
over the first $n$ requests and taking expectations gives
\[
 \mathbb E\!\left[\frac{1}{n}\sum_{i=1}^n
 \mathbf 1_{\{T_i^A\leq d\}}\right]
 \leq\frac{1}{n}\sum_{i=1}^n\Pr(o_i\leq d)=\Pr(o_1\leq d).
\]
Taking the limit inferior as $n\to\infty$ gives
$F_M^A(d)\leq\Pr(o_1\leq d)$. Consequently, every $d$ for which
$F_M^A(d)\geq p$ also satisfies $\Pr(o_1\leq d)\geq p$.
Taking the infimum over $A$ proves the first bound.

For the finite collection, at least $\lceil pn\rceil$ requests have latency
at most $T_{n,p}^{\mathrm{OPT}}$ in a schedule minimizing the percentile
latency. At least that many therefore have output length at most
$T_{n,p}^{\mathrm{OPT}}$, proving the second bound.
\end{proof}

\begin{theorem}
\label{thm:continuous-opt-throughput-bound}
In the continuous arrival setting, the maximum sustainable request throughput
satisfies
\[
 \Lambda^{\mathrm{OPT}}\leq\frac{M}{\mathbb E[v_i]},
\]
where the expectation is over a single request's prompt and output lengths.
\end{theorem}

\begin{proof}
Fix $M$ and the request length distribution as in
Section~\ref{sec:optimality}.
At any positive arrival rate $\lambda\geq M/\mathbb E[v_i]$, the memory
load satisfies $\rho=\lambda\mathbb E[v_i]/M\geq1$.
By Theorem~\ref{thm:continuous-capacity}, every scheduler then has infinite
long-run average request latency. Thus no scheduler can sustain such a rate.
Taking the supremum over sustainable rates and then over schedulers gives
the bound.
\end{proof}

\clearpage
\section{A Counterexample to Theorem 4 of Chen et al. (2025)}
\label{app:chen-counterexample}

\citet{chen2025adaptively} studied the problem of scheduling a burst of LLM
requests whose output lengths are unknown but lie within a known interval.
They proposed a scheduling algorithm called $A_{\min}$ and claimed that,
as GPU memory capacity $M\to\infty$, no scheduler operating under the same
information constraints can achieve a better worst-case latency ratio
relative to their clairvoyant benchmark (Theorem~4).

However, their theorem does not specify how the burst size $n$ scales
with $M$. For fixed $n$ and bounded request lengths, all requests
eventually fit in GPU memory simultaneously, making the scheduling
problem trivial. We demonstrate that their theorem can fail when $n$ also grows.

\paragraph{Model and benchmark.}
We use the rules and benchmark of \citet[Sections~2--3, arXiv v2]{chen2025adaptively}.
All $n$ requests arrive at timestep zero with prompt length $s$ and unknown
output lengths in a known interval $[1,u]$. Request indices reveal nothing
about output lengths. Each active request generates one token per timestep,
using $s+k$ memory slots for token $k$. A scheduler may cancel any active
request at any timestep. The request returns to the queue and must restart
from scratch with its original output length.

$A_{\min}$ prioritizes waiting requests with the smallest known lower bounds
on their output lengths. It cancels active requests only to prevent memory
overflow, stopping as soon as those remaining fit \citep[Algorithm~2]{chen2025adaptively}.

Their benchmark, Hindsight Shortest First (H-SF), knows the lengths and admits as many of the
shortest waiting requests as can run to completion alongside the active
requests without exceeding $M$ \citep[Section~3.1 and Algorithm~3]{chen2025adaptively}.
A shortest-first prefix is feasible whenever any set of the same size is
feasible, since substituting a shorter request cannot increase memory usage
at any timestep. For a fixed output length vector $\mathbf o$, write $\mathrm{TEL}_A(\mathbf o)$ for the
sum of completion times under scheduler $A$ and $\mathrm{TEL}_H(\mathbf o)$ for the
same sum under H-SF. Their competitive ratio for a system indexed by $m$ is
\begin{equation}\label{eq:chen-cr}
\mathrm{CR}_m(A)=\sup_{\mathbf o\in\{1,\ldots,u\}^n}
\frac{\mathbb E[\mathrm{TEL}_A(\mathbf o)]}{\mathrm{TEL}_H(\mathbf o)},
\end{equation}
where the expectation is over the scheduler's random choices. Theorem~4
of \citet{chen2025adaptively} asserts that
$\mathrm{CR}_m(A)\geq\mathrm{CR}_m(A_{\min})$ asymptotically for every
such scheduler $A$.

\begin{theorem}\label{thm:chen-counterexample}
Fix $s=u=65{,}536$. Let $M=ms$ and $n=m^2$, with $m$ growing through
positive multiples of $s$. There exists a scheduler $A$ using only the
given interval and observed progress such that
\[
\mathrm{CR}_m(A)\leq 20\quad\text{for every }m,
\qquad
\liminf_{m\to\infty}\mathrm{CR}_m(A_{\min})\geq 32.
\]
\end{theorem}

Thus $\mathrm{CR}_m(A)<\mathrm{CR}_m(A_{\min})$ for all sufficiently large
$m$, contradicting the claimed inequality. Both ratios take the worst case
over the same set of output length vectors.

\begin{proof}
At most $m$ requests can decode in any timestep, since each uses at least
$s$ memory slots. Conversely, any $b=m/2$ requests fit together even at
their peaks, since $b(s+u)=M$.

\medskip\noindent\textbf{Lower bound for $A_{\min}$.}
Before admitting new requests, $A_{\min}$ checks whether the active requests
can continue for one more timestep. They need at most $m$ additional slots.
Each cancellation frees at least $s$ slots, so $A_{\min}$ cancels at most
$m/s$ requests per timestep.

To find a hard burst, independently assign each request output length $u$
with probability $q=1/256$ and length $1$ otherwise. Call the former
requests long. Expectations below include these random assignments unless
we condition on $\mathbf o$.

Let $F_t$ count the distinct requests that have begun decoding in the
first $t$ timesteps. Whether a request has begun by then is independent
of its own length, since the scheduler sees no information distinguishing
its length before its first attempt. Thus the expected number of long
requests tried is $q\,\mathbb E[F_t]$. Each such request has finished,
is still active, or has been canceled at least once. At most $mt/u$ long
requests can have finished, since each requires $u$ decoding steps. Hence
\[
q\,\mathbb E[F_t]\leq \frac{mt}{u}+m+\frac{mt}{s}.
\]
At the start of timestep $t$, the $n-F_t$ requests that have never started
are all unfinished. Using the bound on $\mathbb E[F_t]$, summing over $t$,
and bounding the decreasing summand below by its integral gives
\[
\begin{aligned}
\mathbb E[\mathrm{TEL}_{A_{\min}}]
&\geq \sum_{t=0}^{\infty}
\max\left\{0,n-\frac m q-\frac{mt}{q}\left(\frac1u+\frac1s\right)\right\}\\
&\geq \frac{q(n-m/q)^2}{2m(1/u+1/s)}
=64\frac{n^2}{m}\left(1-\frac{256m}{n}\right)^2 .
\end{aligned}
\]

Among the maximum-cardinality choices in Algorithm~3, H-SF takes the
shortest requests as specified in \citet[Section~3.1]{chen2025adaptively}.
Order requests by nondecreasing output length, breaking ties by start
time and then by index. While a request waits, at least $b$ of its
predecessors are processing, since otherwise the next waiting request
would fit even at peak usage. Each request therefore waits
at most the total output length of its predecessors divided by $b$.
Each pair contributes its shorter length to the sum over predecessors,
so $\mathrm{TEL}_H\leq\sum_i o_i+\frac1b\sum_{i<j}\min(o_i,o_j)$.
Since $\mathbb E[o_i]=1+(u-1)q<257$ and
$\mathbb E[\min(o_i,o_j)]=1+(u-1)q^2<2$ for $i\ne j$,
we have $\mathbb E[\mathrm{TEL}_H]\leq 257n+2n^2/m$.
For each fixed length vector $\mathbf o$, definition~\eqref{eq:chen-cr} gives
$\mathbb E[\mathrm{TEL}_{A_{\min}}\mid\mathbf o]\leq
\mathrm{CR}_m(A_{\min})\,\mathrm{TEL}_H(\mathbf o)$.
Averaging over the random length assignments gives
\[
\mathrm{CR}_m(A_{\min})\geq
\frac{\mathbb E[\mathrm{TEL}_{A_{\min}}]}{\mathbb E[\mathrm{TEL}_H]}
\geq\frac{64(1-256m/n)^2}{2+257m/n}.
\]
This lower bound tends to 32 for $n=m^2$. The same calculation holds
for any $n\geq 256m$, so the bound also tends to 32 if we first let $n$
grow for fixed $m$, as in \citet[Section~4.1, p.~16]{chen2025adaptively}.

\medskip\noindent\textbf{A competing scheduler.}
The proof of \citet[Appendix~EC.4, p.~42]{chen2025adaptively} dismisses
early cancellation because it wastes work. However, freeing memory early
can let many short requests finish sooner.

In round $r=0,1,\ldots,\log_2 u$, scheduler $A$ divides the $N_r$ unfinished
requests into $\lceil N_r/b\rceil$ groups of at most $b$ each. It processes
one group at a time until all requests in that group finish or $2^r$
timesteps elapse, whichever comes first. It cancels any remaining requests
in the group and restarts them from scratch in the next round.

For any $\mathbf o\in\{1,\ldots,u\}^n$, request $i$ finishes in round
$r_i=\lceil\log_2 o_i\rceil$. Its completion time satisfies
\[
C_i\leq\sum_{r=0}^{r_i}2^r\left\lceil\frac{N_r}{b}\right\rceil
\leq 4o_i+\frac4b\sum_j\min(o_i,o_j).
\]
Indeed, rounding up the number of groups adds at most
$\sum_{r=0}^{r_i}2^r\leq 4o_i$. Request $j$ contributes to $N_r$ only
through round $r_j$, so its contribution to the unrounded sum is at most
$\sum_{r=0}^{\min(r_i,r_j)}2^r/b\leq 4\min(o_i,o_j)/b$.

Clearly $\mathrm{TEL}_H\geq\sum_i o_i$. Since H-SF generates at most $m$
tokens per timestep, its $k$th completion time is at least the total length
of its first $k$ completed requests divided by $m$. Summing over $k$
counts each length once and the earlier finisher's length once per pair.
Thus $m\,\mathrm{TEL}_H\geq\sum_i o_i+\sum_{i<j}\min(o_i,o_j)
\geq\frac12\sum_{i,j}\min(o_i,o_j)$. Consequently,
\[
\mathrm{TEL}_A\leq 4\sum_i o_i+\frac4b\sum_{i,j}\min(o_i,o_j)
\leq \left(4+\frac{8m}{b}\right)\mathrm{TEL}_H=20\mathrm{TEL}_H .
\]
Since this holds for every $\mathbf o$, \eqref{eq:chen-cr} gives $\mathrm{CR}_m(A)\leq20$.
Thus the competitive-ratio inequality in \citet[Theorem~4]{chen2025adaptively}
fails along $n=m^2$, which suffices to refute a guarantee allowing $n$ to
grow arbitrarily with $M$.
\end{proof}

\end{document}